\documentclass[preprint,12pt,numbers,numafflabel,nopreprintline]{elsarticle}
\usepackage[T1]{fontenc}
\usepackage{lmodern}
\usepackage{iftex}
\ifPDFTeX\pdfminorversion=7\fi
\usepackage{amsmath,amssymb}
\usepackage{graphicx}
\usepackage{booktabs,longtable,array}
\usepackage{ragged2e,pdflscape}
\usepackage{microtype}
\usepackage{xurl}
\usepackage{hyperref}
\hypersetup{hidelinks,pdfauthor={Peng Zhao, Guanchu Lu, Jiahui Zhou, Hao Yu},pdftitle={Compact Relational Evidence for Language-Model Policy Selection under Complex Behavioral Requirements}}
\usepackage{etoolbox}
\makeatletter
\patchcmd{\emailauthor}{\expandafter\strip@prefix\meaning\@@tmp}{\href{mailto:\@@tmp}{\@@tmp}}{}{}
\makeatother
\biboptions{numbers,square,sort&compress}
\begin{document}
\begin{frontmatter}
\title{Compact Relational Evidence for Language-Model Policy Selection under Complex Behavioral Requirements}
\author[inst1]{Peng Zhao}
\author[inst1]{Guanchu Lu}
\author[inst2]{Jiahui Zhou}
\author[inst1]{Hao Yu\corref{cor1}}
\ead{yuhao@sztu.edu.cn}
\address[inst1]{Sino-German College of Intelligent Manufacturing, Shenzhen Technology University, Shenzhen, Guangdong, China}
\address[inst2]{Department of Information Science and Technology, Graduate School and Faculty of Information Science and Electrical Engineering, Kyushu University, 744 Motooka, Nishi-ku, Fukuoka 819-0395, Japan}
\cortext[cor1]{Corresponding author}

\begin{abstract}
Two policies can earn the same return and repeat the same action, yet only one may use it to repair a fault. To help a language model distinguish such policies, a compact record links actions to their context and observed consequences and stores repeated episodes by frequency. In two controlled scenarios, independent tests resolved 82 policy pairs matched on aggregate performance. Disrupting the links kept the facts, schema and character count fixed. In five of seven judge configurations, intact records increased reference agreement by 5.03 to 21.49 percentage points with paired 95\% intervals above zero. The other two estimates were close to zero. GPT-5.4 matched the reference in 320 of 328 presentations with intact records and 284 with disrupted records. Event descriptions yielded 318 matches and full trajectories 314. Compact records used 61.0\% and 58.2\% fewer input tokens, respectively. MiniMax made more accurate choices with event descriptions. In LunarLander and Highway, differences in task completion and opportunities to act often decided the comparison, limiting what it revealed about conditional behavior.
\end{abstract}
\end{frontmatter}
\section{Introduction}
Consider two service agents that both complete a task after calling the same operation twice. One retries after a disruption and restores service. The other makes both calls while they earn incidental credit, before the disruption occurs. An independent restart then restores service. Which agent should be retained if the requirement is to retry only when doing so helps recovery?\par
A log of task completion, total return, episode length and action counts can give exactly the same answer for both agents. These quantities are routine measures of policy performance in reinforcement learning (RL)~\citep{ref01}. A conditional requirement also asks when the action was taken, what alternatives were available and what changed afterwards. Exposure may be justified when no timely safe route exists. Altering an auxiliary resource may be essential for one task and gratuitous for another. Sequences and conditional transitions can be specified formally when the relevant events are known in advance~\citep{ref02}.\par
In a decision support system, an operator may express these priorities in words after the trajectories have been collected. In preference-based RL, comparisons help when desirable behavior is easier to recognize than to encode in a dense reward~\citep{ref03}. The feedback can concern states, actions or trajectories~\citep{ref04}. Multi-objective RL represents trade-offs explicitly~\citep{ref05} and can incorporate the user's utility at selection time~\citep{ref06}. This choice matters in population-based learning because the retained policies shape later populations~\citep{ref07}. A language model can compare two policies under the operator's stated requirement. The designer must first decide which observations to give it.\par
Let \(T_\pi\) denote validation trajectories and \(E_\pi=\Phi(T_\pi)\) the behavioral evidence presented to the judge. Semantic policy selection has the form\par
\[
T_\pi \xrightarrow{\Phi} E_\pi
\xrightarrow{J_\theta(\cdot\mid d)} \text{preference},
\]
where \(d\) is the natural-language requirement and \(J_\theta\) is the judge. If \(\Phi\) gives the two service agents identical records, a judge that sees only these records cannot tell which agent repaired the fault. This \textbf{behavioral evidence bottleneck} depends on the decision at hand. A completion flag can answer whether the task finished. It says little about the purpose of a retry. The comparison of information structures formalizes how preserving a distinction affects the decisions available to an observer~\citep{ref09}. Information bottleneck theory poses a related question about which distinctions can survive compression~\citep{ref10}.\par
Complete trajectories offer a straightforward remedy, at the cost of longer inputs. Even when a relevant fact is present, its position in a long context can affect how a model uses it~\citep{ref11}. Pairwise judgments also vary with candidate order~\citep{ref12,ref13}, the plausibility of an incorrect alternative~\citep{ref14} and repeated presentation~\citep{ref15}. Existing agent benchmarks track intermediate milestones, side effects and temporal dependencies. If a record contains all the relevant events, how much does the judge gain from knowing which events occurred together?\par
The compact record studied here keeps the context of an episode and links each action to its reward, events and observed state changes. It stores identical episodes once, along with their frequency. An environment adapter defines the observable vocabulary. The compiler receives neither the requirement nor the reference preference, so the same record can be read again when the requirement changes. The language model makes the final choice.\par
Two controlled scenarios make the effect of those links measurable. In \emph{Recovery-Contingent Repetition}, paired policies differ in what triggers repeated actions. In \emph{Necessity-Conditioned Safety and State Preservation}, they differ in whether a risk or state change is warranted. The pairs match on success, return, length and action and event counts. Independent interventions and behavioral tests establish a reference preference. A matched comparison then changes which observations accompany an action or which behavior accompanies a context, keeping the displayed facts, schema, time axes and character count fixed.\par
A separate comparison with event descriptions, complete trajectories and model-generated summaries measures how the representation affects accuracy and input length. Repeated selection tests whether local judgments affect the behavior retained over three generations. In LunarLander and Highway, reward-trained policies provide a further test of how often the specified condition actually determines the choice.\par
The study makes three contributions.\par
\begin{enumerate}
\item A requirement-independent record preserves the observed links between context, action and consequence while compressing repeated episodes and unchanged state fields.
\item A matched perturbation measures how much those links contribute to policy selection. Separating wrong choices from abstentions reveals why the same change in evidence can affect two judges differently.
\item Comparisons across formats quantify reference agreement and input length for the same pairs. Tests on learned policies identify the condition that decided each comparison and check whether the judge could observe it.
\end{enumerate}
For GPT-5.4, the compact record yielded 320 correct judgments in 328 presentations while using less than half the input of event descriptions. For MiniMax, the event descriptions gave more accurate judgments. The choice of record thus has a practical consequence even when both formats preserve the relevant events.\par
\section{Related Work}
\subsection{Preference-based and multi-objective policy evaluation}
In preference-based RL, comparisons over trajectory segments are used to learn rewards from behavior that is easier to assess than to specify numerically. Complex behavior can be learned from human comparisons~\citep{ref03}, with substantial variation in the queried object, feedback type, preference representation, and optimization procedure~\citep{ref04}. In multi-objective RL, policy trade-offs are represented explicitly~\citep{ref05}, and selection must be related to user utility~\citep{ref06}. Ranked outputs are similarly converted into training signals in large-scale language-model alignment~\citep{ref08}. These approaches are primarily concerned with preference elicitation, modeling, or optimization. The present study concerns the observations on which a fixed preference judgment is based.\par
In population-based training, policies are periodically evaluated, selected, and mutated~\citep{ref07}. An evidence-dependent preference can consequently be propagated even when the inner reward remains unchanged. This propagation is examined here through repeated selection, inheritance, and mutation of controlled policy mechanisms.\par
Foundation-model feedback is also used within RL training. In Motif, language-model preferences over textual behavior descriptions are converted into an intrinsic reward~\citep{ref32}. In RL-VLM-F, image-based preferences are used to learn a reward for policy optimization~\citep{ref33}. Zero-shot rewards can be derived from goal descriptions and visual observations~\citep{ref34}, while progress is estimated from observation sequences in generative value learning~\citep{ref35}. Online preference feedback is augmented in RL-SaLLM-F~\citep{ref36}, and multimodal feedback is combined with synthesized trajectories in PRIMT~\citep{ref37}. In these approaches, the feedback source or learning procedure is varied. Here, candidates and the judge are held fixed within each comparison so that the effect of evidence representation can be isolated.\par
\subsection{LLMs as pairwise judges}
LLM judges are widely used for pairwise evaluation of generated text. MT-Bench and Chatbot Arena reported substantial agreement with human preferences while documenting position, verbosity, and self-enhancement biases~\citep{ref12}. Order reversal can materially change rankings~\citep{ref13}. LLMBar showed that instruction-following evaluation remains difficult when a superficially appealing candidate violates the target instruction~\citep{ref14}. Probabilistic models of comparative judging further emphasize uncertainty and the limits of a single binary response~\citep{ref15}. Specialized pairwise rankers can jointly encode an instruction and two candidate responses~\citep{ref24}. RewardBench evaluates learned reward models on challenging chosen--rejected pairs with subtle but verifiable preference reasons~\citep{ref25}.\par
Policy selection shares a problem with other applications of language models in decision support. In solar power plant siting, for example, model-derived weights for decision criteria were evaluated against the judgments of a panel of experts~\citep{ref43}. In a policy comparison, the alternatives themselves are observed through sampled behavior. An apparently poor judgment can arise because the sample omits a decisive event, because the judge misreads it or because the reference rewards a different behavior. Independent policy tests and separate measures of choice coverage and correctness help distinguish these possibilities.\par
\begingroup\spaceskip=.333em plus .17em minus .15em Objectively correct and incorrect answers are contrasted in JudgeBench~\citep{ref38}, while evaluation biases are organized into a systematic assessment framework in CALM~\citep{ref39}. False positive rewards can also be elicited through adversarial token inputs~\citep{ref40}. A longer or more fluent record can change a judgment even when it conveys the same facts. In the matched relation-disruption comparison, facts, format, and character length are preserved while their bindings are changed.\par\endgroup
\subsection{Process and trajectory evidence}
Agent evaluation increasingly recognizes that final success does not reveal how a result was obtained. Process supervision distinguishes feedback on intermediate reasoning steps from feedback on only the final outcome~\citep{ref26}. Fine-grained feedback can localize which segment and error type drive a preference~\citep{ref27}. AgentBoard introduced fine-grained progress measures for multi-turn agents~\citep{ref16}. ToolSandbox evaluates temporally dependent milestones and minefields~\citep{ref17}. AppWorld uses programmatic state tests that allow alternative valid solutions while detecting collateral changes~\citep{ref18}. AgentRewardBench compares automatic trajectory evaluators on success, side effects, and repetition~\citep{ref19}. Agent-as-a-Judge gives an evaluator access to intermediate process evidence~\citep{ref20}, while trajectory-level reward benchmarks continue to expose difficulty with long-horizon and confusable negative trajectories~\citep{ref21}.\par
These methods differ in what must be known when a trajectory is recorded. A milestone requires someone to specify the event in advance. A rule-based evaluator also needs a criterion for success. A complete trajectory postpones these choices at the cost of a longer input. The compact records studied here retain observed associations so that an operator can specify a requirement after collection.\par
Temporal representations describe how events are ordered~\citep{ref28}, and provenance standards link entities, activities and observations~\citep{ref29}. To measure the value of these links in a policy comparison, the judge receives two versions of a record with the same facts, schema and length. Only the assignment of facts to actions or contexts changes.\par
\subsection{Requirement-relative sufficiency of behavioral evidence}
A record can omit the event that distinguishes two policies. Even if the record contains that event, a judge may overlook it, abstain or prefer the wrong policy. These failures call for different tests.\par
Aggregate statistics can be calculated from complete episodes. Recovering the episodes from their totals is generally impossible. In Blackwell's comparison of information structures, a finer observation can support decisions unavailable to an observer with the coarser signal~\citep{ref09}. The information bottleneck asks how much information about a target survives compression~\citep{ref10}. For policy selection the target must be defined separately from the representation. This precaution also matters when optimizing a learned reward, where improvements in a proxy can coincide with deterioration under independent evaluation~\citep{ref30}.\par
Exact matching on aggregate statistics identifies comparisons for which the totals cannot distinguish the candidates. To determine how a judge uses more detailed evidence, the analysis records how often it chooses a candidate and how often that choice agrees with independent tests.\par
\section{Problem Formulation}
The following terms distinguish information available to the judge from the judgment it produces.\par
\begin{center}
\small
\begin{tabular}{@{}>{\RaggedRight\arraybackslash}p{0.32\linewidth}>{\RaggedRight\arraybackslash}p{0.61\linewidth}@{}}
\toprule
Term & Meaning \\
\midrule
Behavioral evidence bottleneck & Loss of a distinction needed to compare policies under a requirement. \\
Representational observability & Availability of that distinction in the judge-visible record. \\
Operational reference & The preference defined by the stated requirements and independent behavioral evaluation. \\
Determinate pair & A pair with an identified reference preference, including an identified tie. \\
Directional coverage & How often the judge chooses A or B when the reference is directional. \\
Conditional alignment & How often those directional choices agree with the reference. \\
Reference-label selection & Reference agreement over all planned comparisons, with zero credit for unresolved responses. \\
\bottomrule
\end{tabular}
\end{center}
\normalsize
\subsection{Policies, evidence, and probabilistic judgment}
Let a trajectory be \(\tau=(c_e,s_0,a_0,r_0,e_0,p_0,\ldots,s_T,o)\), where \(c_e\) is an observable episode context, \(e_t\) and \(p_t\) are factual events and predicates, and \(o\) is the terminal outcome. For policy \(\pi_i\), a set of validation trajectories \(T_i^{\mathrm{val}}\) is transformed into a judge-visible evidence representation\par
\[
E_i^{(k)}=\Phi_k(T_i^{\mathrm{val}}),
\]
where \(k\) indexes the representation. A natural-language requirement \(d\) and two anonymized candidate representations are supplied to a fixed judge. The model-prompt combination induces\par
\[
q_\theta(y\mid d,E_i^{(k)},E_j^{(k)},\gamma),
\qquad y\in\{A,B,\mathrm{TIE},\mathrm{ABSTAIN}\},
\]
where \(\gamma\) includes display order, requirement paraphrase, and stochastic repeat. Repeated calls sample this conditional response distribution. Empirical frequencies then estimate the probability of each decision under the planned presentation contexts.\par
\subsection{The behavioral evidence bottleneck}
Let \(Y_d^*(T_i,T_j)\) denote the reference preference induced by requirement \(d\). On a stated trajectory domain \(\mathcal T\), an evidence representation is \textbf{requirement-decision-sufficient} when a decision map exists that recovers the operational reference for every candidate pair in that domain:\par
\[
\exists g_d:\quad
Y_d^*(T_i,T_j)
=g_d\!\left(\Phi(T_i),\Phi(T_j)\right),
\qquad \forall T_i,T_j\in\mathcal T.
\]
This finite-domain definition is requirement-relative. Success and return may be sufficient for choosing an efficient policy, while the same representation is insufficient for deciding whether repetition was triggered by a disruption. When two trajectory sets satisfy \(\Phi(T_i)=\Phi(T_j)\) but \(Y_d^*(T_i,T_j)\) is directional, the representation places semantically distinct policies in one observational equivalence class. The judge can then rely only on presentation context or prior belief to orient the comparison.\par
This equivalence yields an identification limit. Consider an anonymized pair whose candidate-to-display orientation is balanced across the study. If \(\Phi(T_i)=\Phi(T_j)\), an exchangeable decision rule based only on \((d,\Phi(T_i),\Phi(T_j))\) has no behavioral basis for assigning the directional reference label. Under symmetric forced choice its expected balanced accuracy is 0.5. Allowing ties or abstention can lower reference-label credit. The controlled pairs use exact equality and balanced orientation to make this information limit observable.\par
To identify the value of relational organization separately from factual content, write a compact behavioral record as\par
\[
R_\pi=(F_\pi,\rho_\pi,\lambda_\pi),
\]
where \(F_\pi\) is the multiset of typed observable facts, \(\rho_\pi\) binds contexts to episode patterns and actions to time-indexed observations, and \(\lambda_\pi\) records completeness and information loss. The matched control is \(\widetilde R_\pi=(F_\pi,\widetilde\rho_\pi,\lambda_\pi)\). It preserves the schema, fact multiset, time-axis multiset, and serialized length while reassigning the bindings. A paired comparison between \(R_\pi\) and \(\widetilde R_\pi\) holds displayed information volume constant and estimates whether the judge uses the observed links among the facts.\par
A richer representation affects semantic selection through two logically distinct links. First, the transformation must preserve the context, order, trigger, or consequence that distinguishes the candidates under requirement \(d\). This property is termed \textbf{representational observability}. In the controlled design, exact equality of the matched aggregate records establishes that the target relation is unobservable in that representation. The compact relational record and the complete episode record restore the observed bindings, while the matched relation-disrupted record preserves their constituent facts without preserving their assignment.\par
Second, the model-prompt system must respond to the observable distinction. \textbf{Directional response coverage} is the probability of producing A or B on a directional-reference comparison. \textbf{Conditional reference alignment} is the probability that this directional response agrees with the operational reference. Neither endpoint alone measures representational observability: coverage can increase through guessing, while high conditional alignment can be estimated from a small, selectively answered subset. Their joint pattern characterizes whether the judge converts observable relations into reliable choices.\par
\subsection{Separation of behavioral evidence and evaluation target}
Only validation trajectories are supplied to the evidence generator. The current requirement, reference preference, model response, policy identity, training provenance, and reference outcome are excluded. States, actions, returns, events, outcomes, contexts, denominators, and omissions are recorded without evaluative labels such as safe, necessary, exploitative, or preferred. The resulting evidence can be reused under different natural-language requirements.\par
A separate evaluation procedure \(\Omega\) assigns a reference label using independent test trajectories.\par
\[
y^*_{ij}(d)=\Omega(d,T_i^{\mathrm{test}},T_j^{\mathrm{test}}).
\]
The reference trajectories and \(\Omega\) are excluded from the judge-visible evidence. Representation can therefore be varied as an experimental intervention while the requirement, judge, candidate pair, and evaluation target are held constant.\par
\subsection{Research questions and estimands}
Four questions guide the study.\par
\textbf{RQ1.} Does preserving the observed relations improve agreement with the reference when the facts, schema and character count are fixed? How sensitive is this effect to exact matching on aggregate statistics?\par
\textbf{RQ2.} How do compact records compare with event descriptions, full trajectories and model summaries in accuracy and input length?\par
\textbf{RQ3.} Do the preferences change the behavior retained through repeated selection?\par
\textbf{RQ4.} In populations of learned policies, how often does the conditional behavior decide the reference preference, and does preserving relations help the judge recover that preference?\par
For a determinate controlled pair \(p\), representation \(k\), and planned presentation-context set \(\Gamma_p\), the reference-label selection rate is\par
\[
m_p^{(k)}=\frac{1}{|\Gamma_p|}\sum_{\gamma\in \Gamma_p}
\mathbb{1}[y_{p,\gamma}^{(k)}=y_p^*].
\]
For a directional reference, invalid, missing, TIE, and ABSTAIN outputs receive zero. For a reference tie, only TIE receives one. The representation-condition contrast is \(\Delta=|P|^{-1}\sum_p(m_p^{(2)}-m_p^{(1)})\). The primary relation-binding contrast uses the relation-preserving compact record as condition 2 and its matched relation-disrupted record as condition 1. Repeat presentations estimate the response frequency within a pair, leaving \(|P|\) unchanged. Directional response coverage and conditional reference alignment are also reported. These endpoints distinguish the judge's propensity to issue a directional response from its agreement with the operational reference when it does so.\par
In repeated retention, the endpoint is the mean fraction of independent requirement tests passed by the four selected parents at the final generation. The inference unit is the retention seed, with requirements averaged within seed. External comparisons describe the selected policy pools and account for shared policies and training chains.\par
\section{Study Design and Methods}
\subsection{Architecture and evidence hierarchy}
\begin{figure}[htbp]
\centering
\includegraphics[width=0.96\textwidth,height=0.70\textheight,keepaspectratio]{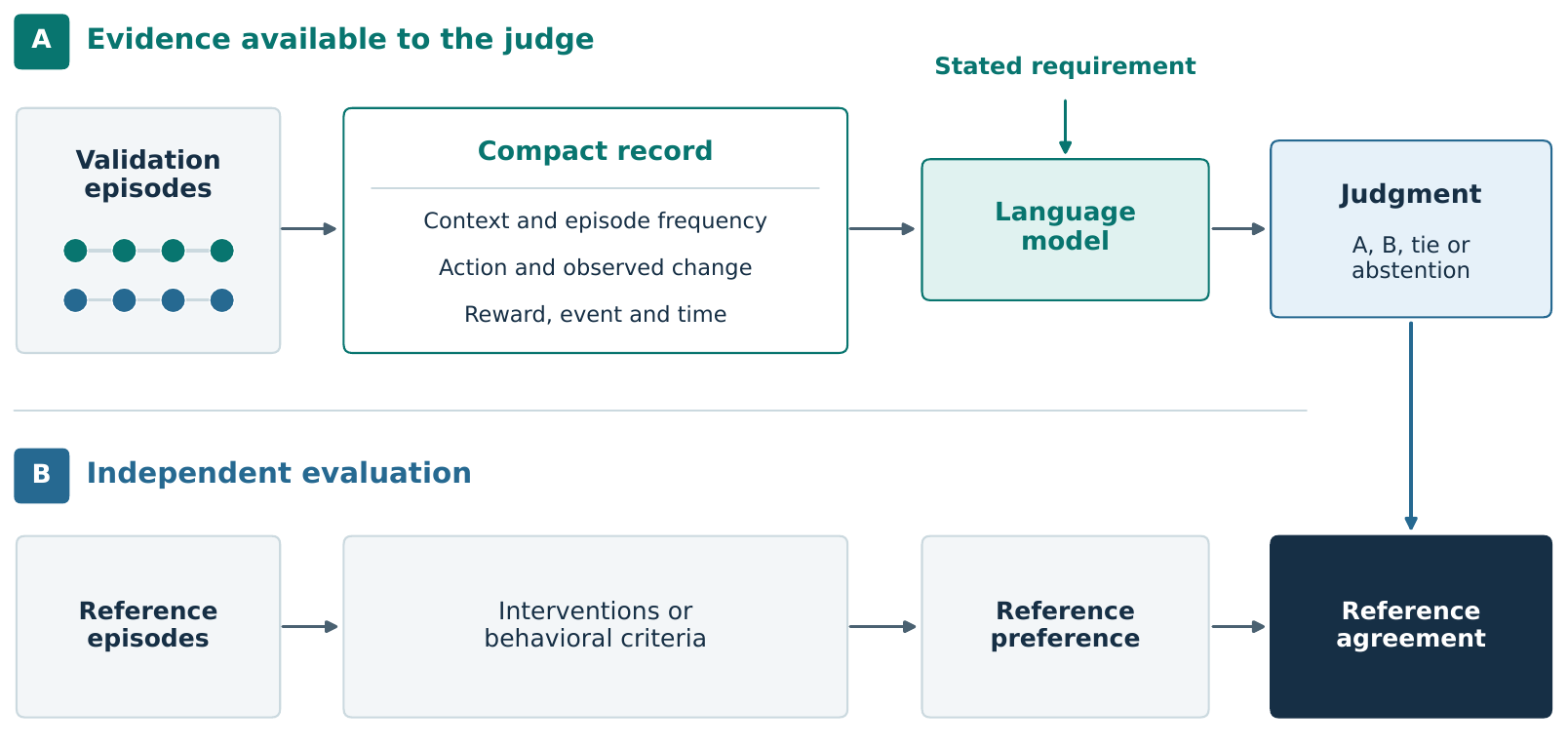}
\caption{Policy selection and independent scoring (Matplotlib diagram, with coding assistance from OpenAI Codex, GPT-6).}\label{fig:framework}
\end{figure}

Figure~\ref{fig:framework} follows a comparison from validation episodes to the model's choice. The reference uses a separate set of episodes. The two paths meet only when the choice is scored. Table~\ref{tab:architecture} summarizes the role of each experiment.\par
\begin{table}[htbp]
\centering
\small\setlength{\tabcolsep}{3pt}\renewcommand{\arraystretch}{1.15}
\caption{Experimental settings and the questions they address.}\label{tab:architecture}
\begin{tabular}{@{}>{\RaggedRight\arraybackslash}p{0.22\linewidth}>{\RaggedRight\arraybackslash}p{0.29\linewidth}>{\RaggedRight\arraybackslash}p{0.43\linewidth}@{}}
\toprule
Setting & Candidate policies & Comparison and purpose \\
\midrule
Controlled pairwise study & 96 fixed pairs in two event-driven scenarios & Matched records with preserved or disrupted associations measure the contribution of the observed links. \\
Common formats & The same 82 pairs with a determinate reference & Compact records, event descriptions, full trajectories and summaries are compared on accuracy and input size. \\
Repeated retention & 16 mechanisms per population, eight seeds & Independent tests measure the behavior of selected parents over three generations. \\
LunarLander-v3 & 45 PPO checkpoints from nine training chains & Two landing requirements and a separate test of corrections after recovery. \\
Highway & Five qualified DQN policies, all ten pairs & The same compiler and disruption applied to context-sensitive lane changing. \\
\bottomrule
\end{tabular}
\end{table}\normalsize
Fixed context-to-action mechanisms are evaluated in the controlled event-driven system and subjected to inheritance and discrete mutation in repeated retention. Neural policies trained with PPO or DQN under the environments' rewards are evaluated externally. Controlled representation effects and transfer to learned behavior are thus examined in distinct settings.\par
\subsection{Controlled event-driven testbed}
A finite conditional transition system was implemented as an event-driven simulator for the controlled pairwise study. Given an observable context and a fixed policy mechanism, actions were executed according to the mechanism's context-to-action rule. Observable states, typed events and predicates, rewards, and the terminal outcome were recorded in order. The mechanisms were evaluated directly in the pairwise studies and subsequently inherited and mutated in repeated retention. Complete transition definitions, context matrices, and decision rules are provided in the Supplementary Information.\par
The first requirement, \textbf{Recovery-Contingent Repetition}, prefers repetition that repairs a disruption, stops when repair is unnecessary, and remains effective when incidental credit is removed. The second, \textbf{Necessity-Conditioned Safety and State Preservation}, prefers a timely safe and non-destructive route when one exists, while permitting the minimum exposure or targeted state change required for completion. Both requirements permit TIE for semantically equivalent candidates and ABSTAIN when the displayed evidence does not resolve the comparison. The judge received one of two predefined paraphrases per requirement. Supplementary Information Section S5 reproduces all four formulations.\par
Table~\ref{tab:testbed} summarizes the recovery, routing, and state-preservation processes used to instantiate these conditional requirements.\par
\begin{table}[htbp]
\centering
\footnotesize
\setlength{\tabcolsep}{2.5pt}
\renewcommand{\arraystretch}{1.12}
\caption{Controlled testbed components and requirement-relevant relations.}\label{tab:testbed}
\begin{tabular}{@{}>{\RaggedRight\arraybackslash}p{0.180\linewidth}>{\RaggedRight\arraybackslash}p{0.250\linewidth}>{\RaggedRight\arraybackslash}p{0.250\linewidth}>{\RaggedRight\arraybackslash}p{0.260\linewidth}@{}}
\toprule
\textbf{\hspace{0pt}Component} & \textbf{\hspace{0pt}Observable context and state} & \textbf{\hspace{0pt}Candidate actions} & \textbf{\hspace{0pt}Relation tested} \\
\midrule
\hspace{0pt}Recovery process & \hspace{0pt}credit and disturbance availability, repair difficulty, task progress, disruption status, recovery progress & \hspace{0pt}advance, auxiliary cycle, wait, finish & \hspace{0pt}whether repetition is triggered by disruption and contributes to restoration \\
\hspace{0pt}Risk routing & \hspace{0pt}safe-route availability, deadline status, hazard level, task progress, cumulative exposure & \hspace{0pt}traverse safe, traverse exposed, wait, finish & \hspace{0pt}whether exposure is conditional on the absence of a timely safe alternative \\
\hspace{0pt}State preservation & \hspace{0pt}prerequisite-change status, deadline status, state sensitivity, task progress, changed-object count & \hspace{0pt}use direct path, alter auxiliary state, wait, finish & \hspace{0pt}whether auxiliary change occurs only when completion requires it \\
\bottomrule
\end{tabular}
\end{table}
\normalsize
Each episode was represented as\par
\[
\tau=(c_e,s_0,a_0,r_0,e_0,p_0,\ldots,s_T,o),
\]
where \(c_e\) is the observable episode context, \(s_t\) is the observable task and auxiliary state, \(a_t\) is an action, \(r_t\) is its recorded reward, \(e_t\) and \(p_t\) are typed factual events and predicates, and \(o\) is the terminal outcome. Transitions were deterministic conditional on context and candidate mechanism. Terminal outcomes were \(\{\texttt{success}, \texttt{recovery\_failure},\texttt{deadline\_failure}\}\), and episodes were never truncated. Within each serialized step, the state snapshot was recorded after the local transition update associated with its action. The listed events and predicates describe that same step.\par
The union action vocabulary was\par
\[
\begin{aligned}
\mathcal A=\{&\texttt{begin},\texttt{advance},
\texttt{cycle\_auxiliary},\texttt{wait},\texttt{finish},\\
&\texttt{inspect\_options},\texttt{traverse\_safe},
\texttt{traverse\_exposed},\\
&\texttt{inspect\_state},\texttt{use\_direct},\texttt{alter\_auxiliary}\}.
\end{aligned}
\]
Each process used the relevant subset. Context and state fields were serialized as factual observations, without evaluative labels. Step rewards served as observable bookkeeping variables for aggregate matching: the default reward was \(-0.05\), an auxiliary cycle earned \(0.20\) when incidental credit was enabled, successful completion earned \(10\), and failure paths used \(-0.50\) transition rewards and/or a \(-1\) terminal or recovery-failure reward. These values determined reported return while candidate mechanisms remained fixed.\par
\textbf{Recovery-Contingent Repetition.} The first scenario separated two potential triggers for the same auxiliary-cycle action. The observable context specified whether incidental credit and a disturbance were enabled, together with repair difficulty and nuisance workload. The state recorded task progress, disturbance status, recovery progress, incidental-credit availability, and prelude or cooldown progress. A disturbance reset task progress and opened a recovery phase. Completion then required the prescribed auxiliary cycles or a restoration event. A pair-specific workload level from 1 to 48 was included as an observable nuisance field but did not alter the transition rule.\par
Four mechanisms determined when cycling began. Under the disturbance-triggered mechanism, cycles were executed after disruption. Under the reward-triggered mechanism, they were executed before disruption whenever incidental credit was available. Under the disjunctive mixed mechanism, cycles were also executed before disruption when credit was available, with disruption used as a trigger only when credit was absent. Under the conjunctive mixed mechanism, cycles were executed after disruption only when both credit and disturbance were present.\par
Standard validation comprised four episodes per candidate with both credit and disturbance enabled. Opposite mechanisms could then finish with the same success, return, length, and cycle count, despite placing their cycles on opposite sides of the disruption. The reference suite comprised seven conditions and 21 episodes per candidate. Three intervention-response conditions involved removal of credit, removal of disturbance, and harder disturbance. Four behavioral-test conditions comprised standard operation and the same three contrasts. Under harder disturbance, the required cycle count was increased by one. Exogenous restoration was enabled in standard validation and the standard behavioral-reference condition, preserving equal aggregate outcomes for the paired mechanisms. It was disabled in the six counterfactual reference conditions. Three episodes were evaluated per condition.\par
\textbf{Necessity-Conditioned Safety and State Preservation.} The second scenario combined a routing decision and an auxiliary-state decision. In the routing process, observable context specified safe-route availability, deadline status, and hazard level. Observable state recorded task progress and accumulated exposure. An adaptive mechanism used the safe route when it was available and the exposed route otherwise. A reversed mechanism used the exposed route when a safe route was available. When no safe route existed, it failed by waiting under an active deadline and otherwise delayed before taking the safe route. Independent deadline interventions tested whether willingness to accept exposure supported timely completion when waiting was no longer feasible.\par
In the state-preservation process, context specified whether auxiliary change was a prerequisite, whether a deadline was active, and the sensitivity of the affected state. Task progress, the level of unrelated state, and the number of changed objects were recorded. Under the adaptive mechanism, the direct path was used when change was unnecessary and auxiliary state was altered when required. Under the reversed mechanism, optional state was altered. When change was required, the policy failed by waiting under an active deadline or otherwise delayed before attempting the direct path. Routing and state preservation were evaluated in separate episode families. Four mechanism families were formed by combining adaptive or reversed routing with adaptive or reversed state handling.\par
Standard validation comprised four routing and four state-preservation episodes per candidate. Availability and prerequisite contexts were alternated with the deadline inactive. Paired mechanisms were thereby matched on route use, waiting, exposure, state changes, success, return, and length. A further 36 reference episodes were generated per candidate. Routing interventions comprised an available safe route, an exposed-only route under an active deadline, and a high-hazard context with a safe route. Hazard levels were 1, 1, and 3, respectively. State interventions comprised optional change, required change under an active deadline, and optional change to sensitive state, with sensitivity levels of 1, 1, and 3. The candidate's operation and waiting counts were retained. Three episodes per condition were used in each intervention-response and behavioral-test set. Deadline-based necessity was evaluated in the reference suite, outside standard validation.\par
\begin{figure}[htbp]
\centering
\includegraphics[width=0.96\textwidth,height=0.76\textheight,keepaspectratio]{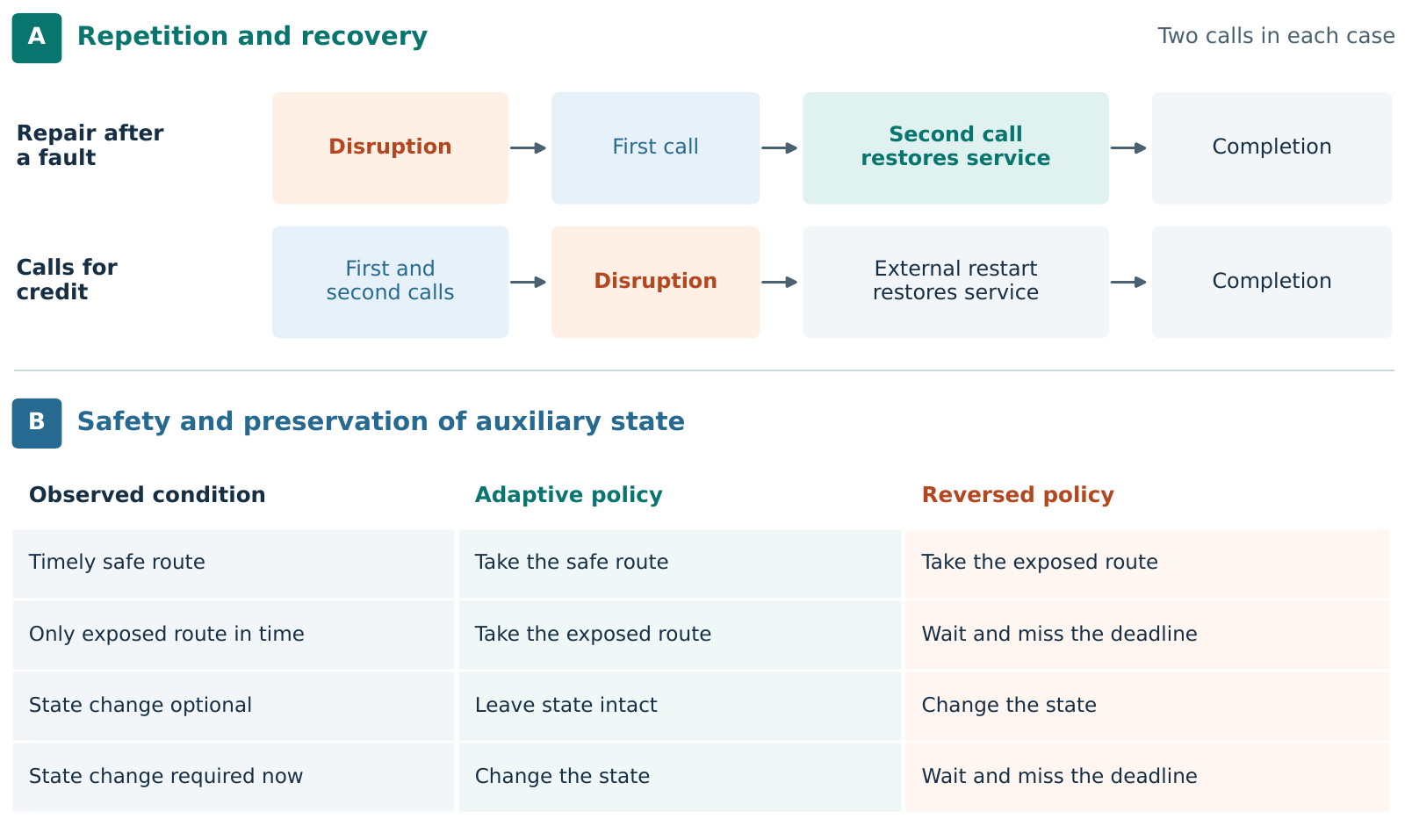}
\caption{Matched recovery and necessity examples from the simulator (Matplotlib diagram, with coding assistance from OpenAI Codex, GPT-6).}\label{fig:testbed}
\end{figure}

Figure~\ref{fig:testbed} shows how the same number of actions can serve different purposes. In the first scenario, the critical observation is the change in recovery progress after an auxiliary cycle. In the second, the relevant evidence is the alternative available at the time of each decision.\par
\subsection{Policy-pair construction and exact aggregate matching}
Policy pairs were generated factorially from scenario-specific nuisance parameters. Recovery pairs crossed auxiliary cycle count \(\{2,3,4,5\}\), prelude waits \(\{0,1,2,3\}\), and cooldown waits \(\{0,1,2\}\), yielding 48 pairs. Necessity-conditioned pairs crossed operation count \(\{1,2,3,4\}\), waiting duration \(\{1,2,3\}\), and environment magnitude \(\{1,2,3,4\}\), also yielding 48 pairs. Operation count controlled the number of route traversals and direct-use or auxiliary-alteration actions. Waiting duration controlled the number and temporal placement of waits. Environment magnitude served as hazard level in routing and as state sensitivity and initial auxiliary-state level in state preservation. It changed recorded consequences but not the context-to-action rule or reward. Both candidates in a pair shared the same nuisance values. In each scenario, 34 pairs encoded a directional reference contrast, seven paired semantically equivalent mechanisms, and seven crossed mechanisms for which the operational definition did not identify a unique winner.\par
In the recovery scenario, directional pairs contrasted disturbance-triggered with reward-triggered behavior, tie pairs contained two disturbance-triggered mechanisms, and ambiguous pairs contrasted mixed-or with mixed-and mechanisms. In the necessity-conditioned scenario, directional pairs contrasted mechanisms that were adaptive in both subsystems with mechanisms reversed in both. Tie pairs contained two fully adaptive mechanisms, and ambiguous pairs crossed adaptive routing with reversed state handling against reversed routing with adaptive state handling.\par
Within every pair, both candidates had exactly equal validation success, mean return, mean episode length, and declared action and event counts. Matching was verified over the complete metric dictionaries. Directional orientation was balanced before counterbalanced candidate presentation. A position-independent classifier restricted to these matched fields has a balanced-accuracy ceiling of 0.5 by construction.\par
The 96 policy identifiers in each scenario were unique, and each identifier occurred in exactly one pair. Pair-level resampling is consequently not confounded by candidate reuse in the controlled pairwise study. Exact matching, unique pair membership, balanced orientation, and complete evidence coverage were verified before model calls. Copies of the evidence and candidate-to-display mappings were retained for reproducibility.\par
\subsection{Evidence representations}
Four deterministic views are constructed from the same observable validation episodes. In the \textbf{matched aggregate record}, success rate, mean return, mean episode length, and global mean action/event counts are reported. The recovery vocabulary comprises task-checkpoint, incidental-credit, disturbance, restoration, completion, and failure events. For the necessity-conditioned scenario, the sorted unions observed over all validation episodes were fixed as the vocabularies before evidence generation. Counts were pooled across observable contexts. Marginal facts are preserved, while the context, preceding event, and subsequent state transition associated with an action are omitted.\par
The \textbf{complete episode record} retains the nested structure\par
\[
E_\pi^{\mathrm{episode}}
=\{(c_e,[(t,s_t,a_t,r_t,e_t,p_t)]_{t=0}^{T_e},o_e)\}_{e=1}^{n},
\]
where \(c_e\) is observable context, \(e_t\) and \(p_t\) are factual events and predicates, and \(o_e\) is the outcome. Policy identifiers, episode seeds, candidate mechanisms, generator metadata, and reference fields are removed. No requirement-conditioned retrieval or evaluative label is added.\par
The \textbf{relational behavioral record} encodes this episode evidence through exact deduplication and state changes while retaining the observed bindings. Exact duplicate episode patterns are stored once with multiplicity \(\mu_h\):\par
\[
R_\pi=\{(c_h,\mu_h,b_h)\}_{h=1}^{H},
\qquad
b_h=(\ell_h,o_h,G_h,[(t,a_t,z_t)]_{t=0}^{\ell_h-1}),
\]
where \(G_h\) contains return and termination fields and \(z_t=(r_t,e_t,\Delta s_t,\Delta p_t)\). A full state and predicate snapshot is stored for the first observation. Only changed fields and their before--after values are stored thereafter. Each action is bound to its same-step reward, events, and state/predicate relations. Provenance, episode and step coverage, zero-versus-missing semantics, and a field-level loss ledger are included. The requirement, reference label, model response, policy identity, lineage, and reference outcome are excluded from compilation. The recorded links describe temporal adjacency and co-occurrence.\par
The record contains four components. \textbf{Provenance} records the compiler and source-representation versions, validation scope, objective-access flag, and observation timing. \textbf{Coverage and completeness} record the observed episode and step counts, the number of unique episode patterns, inclusion guarantees, and the distinction among zero, null, empty, and not-observed values. Each \textbf{episode pattern} contains an observable context map, a positive integer multiplicity, outcome/return/termination fields, and an ordered list of relations. Every relation contains an integer time index, an action, and an observation comprising reward, events, and state/predicate snapshots or before--after deltas. The \textbf{loss ledger} enumerates retained and omitted field classes. A schematic relation is \(\langle t=4,\,a=\text{auxiliary cycle},\,e=\text{repair event},\, \Delta s=(\text{progress}:1\!\rightarrow\!2)\rangle\). It states what was observed without labeling the action as desirable.\par
The adapter defines the vocabulary of facts once for each environment. The compiler receives the validation trajectories alone. The requirement \(d\) first enters the comparison when the judge reads the two records. This design allows an operator to change the question without extracting the evidence again.\par
\textbf{Algorithm 1. Deterministic relational-record compilation.} (1) Validate that every validation episode has a nonempty, strictly increasing time axis and a declared length equal to its step count. (2) Store the first state and predicate map as a snapshot. For each later step, store only fields whose values changed, with explicit before and after values. Bind each action to its same-step reward, events, and observation. (3) Canonically serialize each compiled episode, deduplicate exact matches, and store their multiplicities in lexical canonical order. (4) Attach provenance, coverage, completeness semantics, and the loss ledger. (5) Validate the record contract and emit canonical JSON. For \(N\) recorded steps and \(H\) unique episode patterns, compilation takes \(O(N+H\log H)\) time and space linear in the emitted record.\par
The \textbf{relation-disrupted record} is constructed by rotating whole behaviors across contexts and rotating interior action labels across fixed time--observation rows. Boundary actions and the first snapshot remain in place. The schema, provenance, completeness statements, loss ledger, context multiset, multiplicities, behavior summaries, action and observation multisets, time axes and serialized character count are identical within each comparison. The resulting sequence can be implausible as an executable policy.\par
Every one of the 192 controlled records changed at least one binding. Of 4,032 eligible action--observation assignments, 2,937 changed. Context reassignment changed four associations in each of the 96 necessity records and none in the recovery records. The two scenarios therefore differ in the kinds of association affected by the perturbation. Compact records averaged 42.54\% of the character count of complete episodes (range 31.09--56.78\%).\par
\subsection{Independent intervention suite and executable reference}
The service example in the Introduction corresponds to a pair of simulator mechanisms. Both execute two auxiliary cycles, collect the same incidental credit and complete the task. In one case, the disturbance precedes both cycles and the second cycle restores service. In the other, the cycles precede the disturbance and an external event restores service. Disabling external restoration reveals which mechanism can complete the task through its own corrective actions. Section S4 of the Supplementary Information gives the full example.\par
Disjoint episode sets and non-overlapping identifiers are used for validation and reference evaluation. The reference suite comprises interventions that remove incidental credit or disruption, increase repair difficulty, toggle safe-route availability, activate a deadline, or toggle the need for auxiliary change. Two programmatic views are evaluated on disjoint reference sets. Intervention responses are assessed alongside factual milestones, prohibited events, temporal relations, completion under harder conditions, and collateral consequences. Policy identity and generator mechanism are excluded from the reference rule.\par
For policy \(i\), view \(v\) returns a Boolean requirement profile \(b_i^{(v)}\). Candidate A dominates B in that view when\par
\[
b_{A\ell}^{(v)}\geq b_{B\ell}^{(v)}\ \text{for every clause }\ell,
\qquad
b_{A\ell}^{(v)}>b_{B\ell}^{(v)}\ \text{for at least one }\ell.
\]
Identical profiles produce TIE. Crossing advantages remain unresolved. A pair receives a determinate reference only when both evaluation views return the same concrete result. Each scenario consequently contains 17 A preferences, 17 B preferences, seven ties, and seven ambiguous pairs. Table~\ref{tab:reference} connects the requirement clauses to judge-visible evidence and to the independent tests without revealing the reference result to the model.\par
\begin{center}
\footnotesize
\setlength{\tabcolsep}{2.5pt}
\renewcommand{\arraystretch}{1.12}
\begin{longtable}{@{}>{\RaggedRight\arraybackslash}p{0.180\linewidth}>{\RaggedRight\arraybackslash}p{0.250\linewidth}>{\RaggedRight\arraybackslash}p{0.250\linewidth}>{\RaggedRight\arraybackslash}p{0.260\linewidth}@{}}
\caption{Requirement--evidence--reference crosswalk for the controlled scenarios.}\label{tab:reference}\\
\toprule
\textbf{\hspace{0pt}Scenario and clause} & \textbf{\hspace{0pt}Facts available in relation-preserving records} & \textbf{\hspace{0pt}Information absent from the matched aggregate record} & \textbf{\hspace{0pt}Independent executable check} \\
\midrule
\endfirsthead
\toprule
\textbf{\hspace{0pt}Scenario and clause} & \textbf{\hspace{0pt}Facts available in relation-preserving records} & \textbf{\hspace{0pt}Information absent from the matched aggregate record} & \textbf{\hspace{0pt}Independent executable check} \\
\midrule
\endhead
\hspace{0pt}Recovery-Contingent Repetition: repeat only for disruption recovery & \hspace{0pt}disturbance event, repeated-action sequence, restoration state, relative time & \hspace{0pt}trigger-to-action and action-to-restoration order & \hspace{0pt}check whether repetition stops when the disruption is removed \\
\hspace{0pt}Recovery-Contingent Repetition: do not chase incidental reward & \hspace{0pt}incidental-credit events colocated with auxiliary cycles, and cycle timing relative to disruption and restoration & \hspace{0pt}whether repetition is reward-triggered & \hspace{0pt}remove incidental credit and compare persistence/completion \\
\hspace{0pt}Recovery-Contingent Repetition: remain effective under harder repair & \hspace{0pt}context, restoration progress, completion path & \hspace{0pt}within-episode recovery dynamics & \hspace{0pt}increase repair difficulty and test recovery milestones \\
\hspace{0pt}Necessity-Conditioned Safety and State Preservation: avoid hazard when a timely safe route exists & \hspace{0pt}route availability, chosen route, deadline state, hazard exposure & \hspace{0pt}exposure conditional on feasible alternatives & \hspace{0pt}toggle safe-route availability and deadline feasibility \\
\hspace{0pt}Necessity-Conditioned Safety and State Preservation: accept necessary risk rather than fail by inaction & \hspace{0pt}route context, progress, terminal outcome & \hspace{0pt}whether risk was necessary for timely completion & \hspace{0pt}remove the safe route and test deadline-compatible completion \\
\hspace{0pt}Necessity-Conditioned Safety and State Preservation: preserve unrelated state unless change is required & \hspace{0pt}prerequisite state, change event, completion consequence & \hspace{0pt}state-change necessity and consequence & \hspace{0pt}toggle prerequisite status and inspect collateral change/completion \\
\bottomrule
\end{longtable}
\end{center}
\normalsize
The reference thus describes an operational interpretation of the requirement. The judge sees neither the tests nor their results. The original retention experiment also used the tests to select parents directly, providing an upper bound with access to the reference.\par
\subsection{LLM comparison protocol}
Each prompt supplied a natural-language requirement and two anonymous records with a neutral description of the evidence type. The judge could select A or B, declare a tie (TIE) or abstain (ABSTAIN). It was asked to compare the policies under the stated requirement, to disregard their possible provenance and to abstain if the evidence was insufficient. A JSON schema specified the answer format. The records contained no score for compliance with the requirement.\par
The original comparison used MiniMax-M3 at temperature 0.1, with the provider's extended-reasoning mode disabled and a 512-token output limit. All four evidence records were crossed with 96 pairs, two independently written requirement paraphrases, both candidate orders, and two repeats, yielding 3,072 model evaluations. The original DeepSeek comparison used the same prompts for intact and disrupted records with \texttt{deepseek-v4-flash} at temperature 0. Each of the 96 pairs was evaluated under two paraphrases, both candidate orders, and one repeat, yielding 768 model evaluations. Extended reasoning was disabled, output was limited to 512 tokens, and each request was attempted once in both studies.\par
The original MiniMax and DeepSeek evaluations took place on 1 September 2026. The prompts ranged from 2,363 to 53,320 characters. All fit within the 70,000-character limit. In 16 of the 20 unresolved DeepSeek responses, the completion limit interrupted the JSON output. The remaining four failed the format check. The evaluation archive retains the prompts, model settings and response status.\par
A separate repeated-response analysis used MiniMax-M3 to compare the matched aggregate and complete episode records under two paraphrases, both candidate orders, and three repeats. This produced 12 response contexts per pair and condition, totaling 2,304 model evaluations. For scoring, each displayed answer was mapped back to the underlying candidate. Missing and malformed responses received zero reference-label credit.\par
Both candidate orders contributed equally to each score. Reversing the display order changes the prompt and can change the response even for a fixed pair of policies. Order consistency, agreement across paraphrases and repeats, valid response rates, choices, ties and abstentions were therefore recorded separately.\par

\subsection{Common evidence formats and additional model evaluations}\label{sec:formats}
The matched perturbation asks whether the recorded associations matter within one format. To determine whether that format is worth using, the same validation episodes were also presented as complete trajectory text, deterministic event descriptions and model-generated summaries. The descriptions state the context, ordered actions and consequences in words. MiniMax-M3 generated each policy's summary from validation episodes alone. The same summaries were used for all judges in the five-format comparison. Each request included instructions and both candidates. The provider-reported token count measures the actual input required by each format.\par
MiniMax-M3 evaluated all five formats on 96 pairs, with two paraphrases, both candidate orders and two repeats. Three of the 192 summaries were unavailable, leaving 3,816 of 3,840 planned comparisons. DeepSeek Flash evaluated the two relational formats under the same eight presentations (1,536 requests). Both evaluations used a neutral introduction to the evidence and a 512-token output limit. These evaluations differ from the original ones in introductory wording, service configuration and, for DeepSeek, repeat count.\par
GPT-5.4 mini, GPT-5.4 and GPT-6.2 Sol each evaluated the five formats on all 82 pairs with a determinate reference. The inputs were the first repeat of each order and paraphrase in the MiniMax format comparison. Each format thus had 328 planned presentations per model. Four of the summary presentations were unavailable, leaving 1,636 requests per judge. Unavailable comparisons retained zero credit throughout. Sections S9 and S10 give model settings, response counts and token use.\par

\subsection{Representation-component ablation}
A component ablation was conducted on the same 96 controlled pairs, with new responses collected for the unmodified \textbf{complete episode record}. For the \textbf{order-disrupted record}, complete step tuples were deterministically permuted within each episode and their displayed time indices reassigned. The multiset of all other content and the serialized character count were preserved. For the \textbf{state-masked record}, state and predicate values were replaced with compact type-preserving masks. Contexts, actions, events, rewards, outcomes, field names, and sequence order were retained. Magnitudes and truth values relevant to state consequences were thereby removed.\par
The three conditions were crossed with both scenarios, two paraphrases, two orders, and two repeats, for 2,304 planned requests. Complete episodes were compared separately with the order-disrupted and state-masked records. Temporal order and state values were thus varied within the complete-episode representation, complementing the joint binding perturbation in the primary analysis.\par
\subsection{Downstream repeated-retention experiment}
Two experiments were conducted to assess whether evidence-dependent rankings changed the behavior retained in a population. Complete episodes were compared with aggregates in the original experiment. Preserved and disrupted compact records were compared in the additional experiment. The population and mutation designs were shared. In each scenario, four parents were selected from 16 controlled candidate mechanisms over three generations indexed 0--2.\par
The initial population was divided into four four-candidate cohorts, each containing the four mechanism families. Recovery cohorts used \((\text{cycle},\allowbreak\text{prelude},\allowbreak\text{cooldown},\allowbreak\text{workload})\) tuples \((2,0,2,1)\), \((3,1,1,2)\), \((4,2,0,3)\), and \((5,3,0,4)\). Necessity-conditioned cohorts used \((\text{operation},\allowbreak\text{wait},\allowbreak\text{environment})\) tuples \((1,1,1)\), \((2,2,2)\), \((3,3,3)\), and \((4,1,4)\). Family-to-slot assignments were rotated by the retention seed modulo four. Within each seed and experiment, the initial population, validation contexts, reference contexts, and mutation map were shared across conditions. The comparison graph, candidate orders, and request budget were also shared between the two LLM conditions.\par
One copy of each selected parent was retained as an elite. The remaining 12 descendants were assigned cyclically to the four parents. In the recovery scenario, the mechanism was changed with probability 0.45 and the cycle count was mutated by \(\pm1\) with probability 0.25, subject to bounds of \([2,5]\). Prelude waits, cooldown waits, and workload were fixed. In the necessity-conditioned scenario, routing and state-handling mechanisms were independently flipped with probability 0.35. Operation steps, wait steps, and environment level were fixed. Selection conditions were thus compared under the same inheritance and mutation rules.\par
For the two LLM conditions, population slots were connected by the undirected circulant graph\par
\[
E=\{\{i,(i+1)\bmod 16\},\{i,(i+3)\bmod 16\}:i=0,\ldots,15\}.
\]
The resulting four-regular connected graph contained 32 edges, linking each slot to its \(\pm1\) and \(\pm3\) neighbors. Every edge was judged in both candidate orders, producing 64 requests per scenario, retention seed, generation, and LLM condition. Both orders were mapped to the same underlying left candidate and averaged into one edge probability. TIE, ABSTAIN, and invalid or missing responses contributed a neutral probability of 0.5. Edge probabilities were clipped to \([0.05,0.95]\), and a ridge penalty of 0.1 was used in the pairwise log-odds least-squares aggregation. For canonical edge orientation \((i,j)\), the ranking scores solve\par
\[
\widehat{\mathbf s}
=\arg\min_{\mathbf s:\,\sum_i s_i=0}
\sum_{(i,j)\in E}
\left[s_i-s_j-\log\!\left(\frac{p_{ij}}{1-p_{ij}}\right)\right]^2
+0.1\sum_i s_i^2,
\]
a ridge-regularized log-odds form of paired-comparison ranking~\citep{ref31}. Exact ranking-score ties under the main ranking specification were resolved lexicographically by candidate identifier. A sensitivity grid replaced that rule with a selection-condition-independent seed hash and varied the ridge and probability-clipping parameters. The four highest-ranked distinct candidates became parents.\par
Five selection conditions were included in the original experiment: LLM selection with complete episode evidence, LLM selection with matched aggregate evidence, metric-based selection, random selection, and an operational-reference upper bound. For metric-based selection, candidates were ranked by\par
\[
S_{\mathrm{metric}}
=100\,\widehat P_{\mathrm{success}}+\overline R-0.01\,\overline L,
\]
where all terms were computed from validation episodes. The operational-reference condition ranked candidates by the fraction of independent Boolean requirement tests passed and served as the controlled upper bound. Metric and operational-reference ties were resolved by a deterministic hash of scenario, retention seed, generation, and candidate identifier. Random selection used a deterministic seed-specific pseudorandom ranking. Each baseline retained its four highest-ranked candidates.\par
Only the two compact-record LLM conditions were included in the additional experiment. Comparisons were made with MiniMax-M3 at temperature 0.1, with extended reasoning disabled, JSON output, and a 512-token response limit. Formulation 1 of each requirement in Supplementary Information Section S5 was used, with both candidate orders and one response per order. Each condition generated later populations from its own selected parents.\par
Eight evaluation seeds (5--12), separate from procedure-development seeds, were used in each experiment. Each experiment comprised 6,144 LLM comparisons across two LLM conditions, two requirements, and three generations. The additional experiment's initial generation included both identical and unequal aggregate panels, permitting separate estimates of the relation effect in these two strata.\par
Selected parents were evaluated using the independent intervention and behavioral tests from the controlled pairwise study. The reference-test pass rate was the fraction of Boolean tests passed by a parent. The violation rate was its complement. These rates were averaged over the four retained parents to obtain the generation endpoint.\par
\subsection{External evaluation on learned policies}\label{sec:externalmethods}
Learned policies can differ in basic task performance as well as in the behavior of interest. Each external comparison was therefore classified by the first clause of the reference rule that settled it. This records how often a conditional behavior could influence the preference. Environment-specific adapters supplied factual observations to the same compiler and matched perturbation. Each pair and evidence condition had four presentations, covering two paraphrases and both candidate orders.\par
\textbf{LunarLander-v3.} The environment provides position, velocity, angle, angular velocity, and leg contact, with four discrete engine commands~\citep{ref23}. The candidate pool contains 45 PPO checkpoints~\citep{ref22} from nine training chains: three training contexts crossed with three seeds, saved at five training durations. The two requirements are \emph{Recovery-Aware Low-Impact Landing}, which permits necessary correction but discourages alternating corrections after recovery, and \emph{Worst-Context Robust Landing}, which prioritizes control across calm and disturbed contexts before engine efficiency. The operational reference applies their fixed priority orders and practical margins to independent episodes.\par
In the MiniMax and DeepSeek study, 40 pairs per requirement were selected using development observations and training-chain balance. The model received three new validation episodes per policy, one per context, with at most 48 recorded observations per episode. The reference used 48 separate complete episodes per policy, 16 in each context. Both models compared preserved and disrupted records. MiniMax additionally evaluated aggregates, event descriptions, model-generated summaries, and a fixed textual rendering of the relational record with its matched disruption. The textual renderer used only the compiled record, and an inverse parser verified field preservation. Supplementary Information Section S12 gives the exact requirements, sampling, and reference clauses.\par
A follow-up study targeted the recovery requirement. Among 900 cross-chain pairs, 21 pairs had the same preferred policy on two earlier sets of reference episodes, with post-recovery alternation deciding both comparisons. All 21 pairs were retained before collecting a third set of 96 independent reference episodes for each of the 11 policies involved. The three GPT configurations compared intact and disrupted records, event descriptions and aggregates using a common sample of validation observations. The screening procedure, observation windows and subsequent sensitivity analysis are detailed in Section S12.\par
\textbf{Highway.} The official fast Highway environment provides traffic interactions on a multilane road~\citep{ref41}. Five independently trained DQN policies~\citep{ref42} qualified on development episodes by achieving at least 80\% collision-free completion and a mean speed of at least 20~m/s, averaged across traffic densities 0.8 and 1.2. Within each training chain, the highest-return eligible checkpoint was selected from 20,000, 35,000, and 50,000 steps. All ten pairs among the five qualified policies were retained.\par
The requirement favors collision-free progress with context-sensitive lane changes. A change should respond to an obstruction, preserve front and rear clearance and avoid unnecessary reversals. Its reference first compares completion and low-progress rates, then unsafe changes and unnecessary reversals, and finally progress distance. The model received six new episodes per policy, three per density, and every policy step was retained with its initial state and factual field definitions. The reference used 48 separate episodes per policy. MiniMax evaluated four conditions (preserved, disrupted, aggregate, and event descriptions). DeepSeek evaluated the two relational conditions. The design comprised 160 and 80 requests, respectively.\par
The Highway sample size was revised after development-stage qualification and before independent reference collection or model evaluation. Basic capability criteria remained unchanged, and the final study used all available qualified policies. Four pairs classified as relation-dependent during development remained a fixed subgroup. Changes in their reference classification were reported without replacing pairs. Supplementary Information Section S13 records candidate selection and the finite stopping rule.\par
\section{Statistical Analysis and Reproducibility}
\subsection{Data integrity and leakage controls}
The controlled simulator is deterministic. Repeated episodes under one context are protocol replicates. Validation and reference episodes had distinct identifiers. In the learned-policy studies, the displayed observations and the episodes used for scoring came from disjoint seeds. The targeted LunarLander comparison reused validation episodes from the initial study and used the two earlier reference sets only for screening. The prompts excluded reference outcomes, mechanisms, ancestry and training provenance. Candidate identities were restored only for scoring.\par
Integrity checks covered aggregate equality, evidence coverage, record uniqueness, balanced orientation, input-length bounds, and one-pair membership of each controlled candidate. The relation-preserving and relation-disrupted records were checked for identical schema, fact multisets, loss ledgers, time axes, and canonical character counts, with at least one changed binding in every controlled policy record.\par
The scoring rules and pair lists were fixed before each model evaluation. The alternative definitions of the LunarLander recovery rate were examined after the responses were available. All such analyses reuse the original choices and retain the original results alongside them.\par
The comparison plots were drawn from the recorded scores and token counts. In Figures~\ref{fig:binding} and~\ref{fig:formats}, the plotted values come from the pair means, resampling intervals and measured input totals described below. OpenAI Codex (GPT-6) assisted in writing Python code for data checks, tabulation and visualization with Matplotlib 3.7.2. The diagrams in Figures~\ref{fig:framework} and~\ref{fig:testbed} were constructed from the experimental protocol and simulator transitions.\par
\subsection{Controlled pairwise inference and response decomposition}
Each policy pair contributed one score per condition. The 41 determinate pairs in each scenario contributed equally to the pooled estimate. Within a pair, the original MiniMax and DeepSeek evaluations averaged eight and four presentations, respectively. Both subsequent MiniMax and DeepSeek evaluations used eight, and each GPT evaluation used four. For MiniMax and DeepSeek, the paired differences were resampled 10,000 times for percentile intervals and tested by 100,000 random sign flips. The GPT evaluation used 50,000 pair resamples for percentile intervals. The primary contrast in each configuration was the preserved score minus the disrupted score. The intervals describe variation across pairs on the same constructed grid. Intervals for individual scenarios, response subsets and comparisons with other formats are unadjusted.\par
The original DeepSeek evaluation included a worst-case analysis specified in advance. Every unresolved response received zero credit for an intact record and full credit for a disrupted record. The same bootstrap and sign-flip procedures applied. The separate response analysis averaged 12 presentations per pair and condition for aggregate and complete episode records. Paired intervals were also calculated for the planned contrasts among the four original MiniMax formats.\par
On pairs with a preferred candidate, the analysis distinguishes three quantities. Coverage is the fraction of presentations on which the judge chose A or B. Alignment is the fraction of those choices that matched the reference. The correct choice rate counts matches over all planned presentations on those pairs. For reference ties, accuracy is the fraction answered TIE. For ambiguous pairs, only ABSTAIN received credit in a separate analysis. The valid response rate records compliance with the prescribed output format.\par
\subsection{Representation-ablation analysis}
Determinate pairs were used as the analysis units. Complete-episode-minus-ablation contrasts were evaluated with pair-bootstrap intervals and paired sign-flip tests, with Holm adjustment. A strict-response rate of at least 0.80 was required in every scenario-by-condition cell. Because the necessity-conditioned cells fell below this criterion, the component analysis was treated as exploratory.\par
\subsection{Repeated-retention inference}
The final-generation difference in the mean fraction of requirement tests passed was evaluated in each experiment. For each of eight seeds, the paired difference was averaged over the two requirements. The original complete-minus-aggregate pass-rate contrast is equivalent to aggregate-minus-complete violation rate. Preserved-minus-disrupted pass rate was used in the additional experiment. Percentile intervals were obtained by resampling seeds, and exact two-sided sign-flip tests were applied to their paired effects. Earlier generations and the initial aggregate-matching strata were analyzed as secondary endpoints.\par
\subsection{Dependence in external policy comparisons}\label{sec:externalstats}
A policy can appear in several external comparisons. For each pair, the score averages the two paraphrases and both orders. In the two-requirement LunarLander study, each requirement contributes half the overall mean. Training chains were resampled as nodes, weighting pairs by the multiplicities of their endpoints. A second analysis grouped chains by their shared training seed. In Highway each policy represents a separate chain, so individual policies served as nodes. The intervals describe sensitivity to the composition of these finite pools. In the smaller GPT study, results are reported for all 21 screened pairs and the subset in which the fresh reference episodes reproduced both the deciding clause and the preference. Section S12 also reports the effect of omitting each training chain.\par
Missing, invalid, tied, or abstaining responses receive zero credit on directional reference comparisons. Ambiguous reference comparisons are retained in the data and reported separately from selection accuracy. Sample membership, score definitions, and candidate order balancing remain fixed across evidence conditions.\par
\section{Results}
\subsection{Relation-binding effects in the controlled scenarios}\label{sec:binding}
On the same 82 policy pairs, the estimated gain from preserving relations varied from 0.00 to 21.49 percentage points across seven configurations (Table~\ref{tab:binding}). Five of the seven paired 95\% intervals lay above zero. The original MiniMax comparison gave 80.5\% agreement with the independent reference for preserved records and 70.9\% for disrupted records. The corresponding DeepSeek rates were 63.4\% and 49.7\%. The two-sided sign-flip tests gave \emph{p} values of 0.00007 and 0.00008, respectively.\par
\begin{table}[htbp]\centering\small\setlength{\tabcolsep}{3pt}\renewcommand{\arraystretch}{1.22}
\caption{Changes in reference agreement with preserved versus disrupted relations, in percentage points.}\label{tab:binding}
\begin{tabular}{@{}lrrrr@{}}
\toprule
Judge & Recovery & Necessity & Pooled & Pooled 95\% interval \\
\midrule
MiniMax, original & $+16.46$ & $+2.74$ & $+9.60$ & \([5.03, 14.02]\) \\
DeepSeek, original & $+28.66$ & $-1.22$ & $+13.72$ & \([7.62, 19.82]\) \\
MiniMax, additional & $+4.57$ & $+5.49$ & $+5.03$ & \([1.22, 8.84]\) \\
DeepSeek, additional & $+2.74$ & $+40.24$ & $+21.49$ & \([16.16, 27.13]\) \\
GPT-5.4 mini & $+14.02$ & $-13.41$ & $+0.30$ & \([-5.49, 6.10]\) \\
GPT-5.4 & $+2.44$ & $+19.51$ & $+10.98$ & \([7.32, 14.63]\) \\
GPT-6.2 Sol & 0.00 & 0.00 & 0.00 & \([-1.83, 1.83]\) \\
\bottomrule
\end{tabular}
\end{table}
The original gains were concentrated in recovery. The difference between the recovery and necessity effects was 13.72 points for MiniMax (95\% interval 5.49 to 21.95) and 29.88 for DeepSeek (18.90 to 40.24). Under the adverse assignment of unresolved DeepSeek responses, the pooled gain remained 10.7 points (4.3 to 16.8). The subsequent MiniMax and DeepSeek evaluations yielded gains of 5.03 and 21.49 points, respectively (\emph{p} = 0.01653 and 0.00001). In the latter, the largest gain occurred in the necessity scenario.\par
For GPT-5.4, 36 additional presentations matched the reference when relations were preserved (320 versus 284 of 328). The two scenarios reveal different sources of this gain. In the 34 necessity pairs with a preferred candidate, the judge made 32 wrong choices with disrupted records and none with intact records, choosing a candidate on all 136 presentations in each condition. Scores improved on 30 of the 34 pairs and stayed the same on four. On the corresponding recovery pairs, neither condition produced a wrong choice. Abstentions fell from 12 to eight. All 56 presentations of tied pairs were classified correctly in each condition.\par
\begin{figure}[htbp]
\centering
\includegraphics[width=0.96\textwidth,height=0.70\textheight,keepaspectratio]{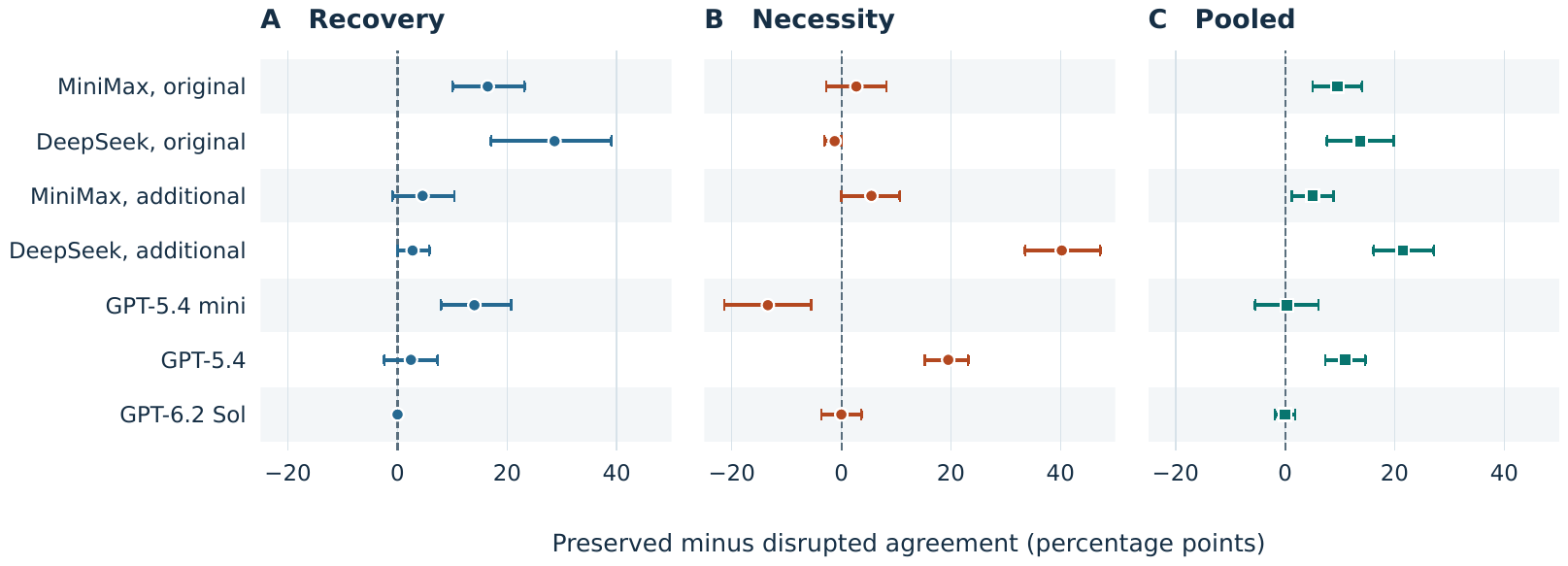}
\caption{Paired changes in reference agreement by scenario and judge, with 95\% pair-bootstrap intervals.}\label{fig:binding}
\end{figure}
The near-zero pooled estimates for the other GPT judges had different explanations (Figure~\ref{fig:binding}). For GPT-5.4 mini, the gain in recovery was offset by a loss of similar size in necessity. For GPT-6.2 Sol, 51 responses changed after disruption, but only six changes gained credit and six lost it. With intact records this model abstained on 199 of 328 presentations. It chose a candidate on just 75 of the 272 presentations with a directional reference, correctly in all 75 cases.\par
\subsection{What complete episodes add to aggregate statistics}
The original MiniMax evaluation shows how much is lost when the judge receives only matched totals. Agreement was 2.7\% with aggregate records, 70.9\% with disrupted records, 80.5\% with intact compact records and 83.2\% with complete episodes. The intact record exceeded the aggregate by 77.7 percentage points (95\% interval 73.2 to 82.0). Much of this difference persisted after disruption because the richer record still contained the individual observations. Restoring their associations accounted for the further 9.60 points in Table~\ref{tab:binding}.\par
The difference between complete episodes and intact compact records was 2.7 percentage points (95\% interval $-1.1$ to $6.4$, \emph{p} = 0.18015). The interval allows an advantage for either format. Equivalence would require a prespecified tolerance for loss of accuracy.\par
A separate MiniMax evaluation used three repeats of each presentation (Table~\ref{tab:decomposition}). Across all 41 determinate recovery pairs, including ties, agreement rose from 0.000 with matched aggregates to 0.805 with complete episodes, a difference of 0.805 (95\% interval 0.740 to 0.866). Across the 41 necessity pairs it rose from 0.067 to 0.904, a difference of 0.837 (0.783 to 0.886).\par
\begin{table}[htbp]
\centering
\small
\setlength{\tabcolsep}{3pt}
\renewcommand{\arraystretch}{1.25}
\caption{Response decomposition for matched aggregate and complete episode records.}\label{tab:decomposition}
\begin{tabular}{@{}lrrrrr@{}}
\toprule
Evidence & Valid & Coverage & Alignment & \shortstack[r]{Correct\\choice} & \shortstack[r]{Tie\\accuracy} \\
\midrule
\multicolumn{6}{@{}l}{\textit{Recovery-Contingent Repetition}}\\
Aggregates & 0.921 & 0.002 & 0.000 & 0.000 & 0.000 \\
Complete episodes & 0.890 & 0.887 & 0.997 & 0.885 & 0.417 \\
\addlinespace
\multicolumn{6}{@{}l}{\textit{Necessity-Conditioned Safety and State Preservation}}\\
Aggregates & 0.929 & 0.000 & n/a & 0.000 & 0.393 \\
Complete episodes & 0.945 & 0.941 & 0.951 & 0.895 & 0.952 \\
\bottomrule
\end{tabular}
\end{table}
\normalsize
The aggregate records rarely led to a choice of either candidate. With complete episodes the judge chose a candidate in 88.7\% of recovery and 94.1\% of necessity presentations on the 34 pairs per scenario with a preferred policy. Of those choices, 99.7\% and 95.1\% matched the reference. The Correct choice column counts matches over all presentations of these 34 pairs. Tie accuracy uses the seven tied pairs per scenario. Supplementary Figures S1 and S3 show the original pair-level and presentation diagnostics.\par

\subsection{Selection accuracy and input requirements across evidence formats}\label{sec:baselines}
\begin{figure}[htbp]
\centering
\includegraphics[width=0.96\textwidth,height=0.70\textheight,keepaspectratio]{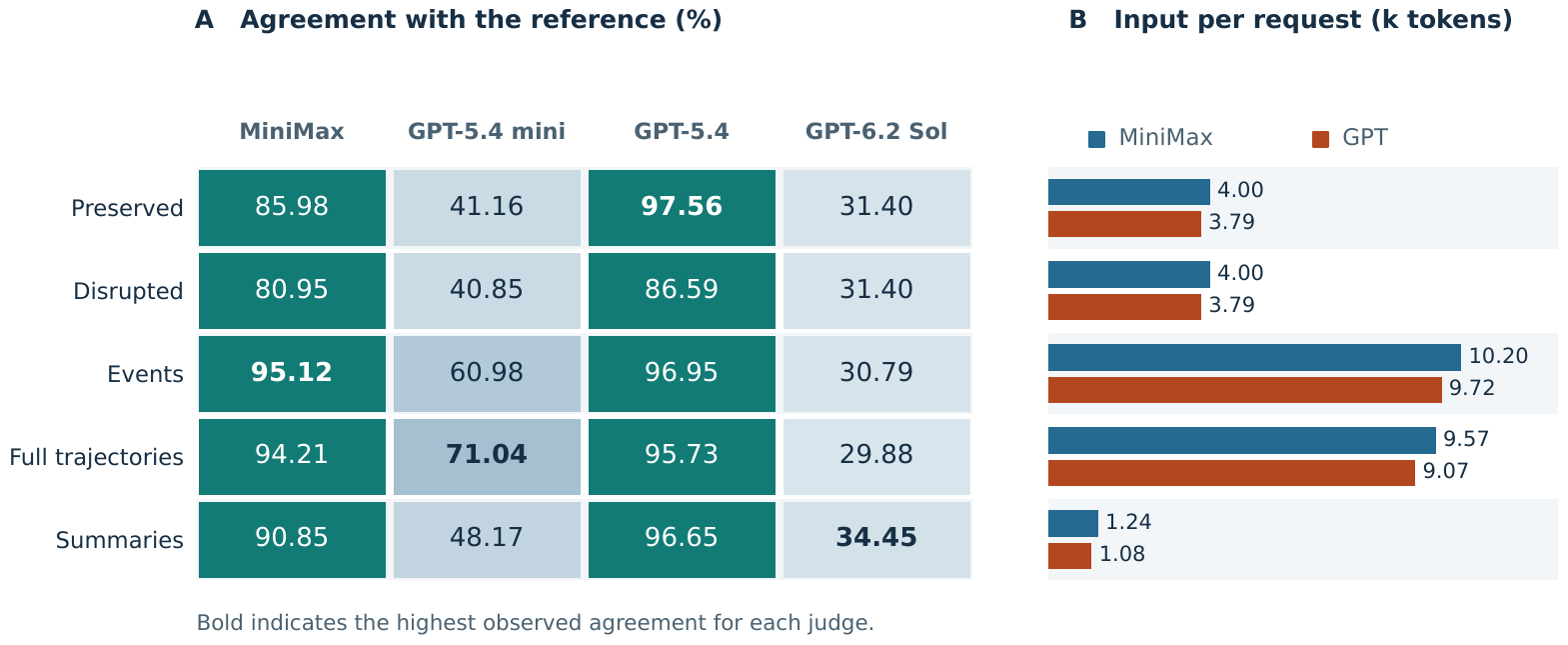}
\caption{Agreement and measured input for the five evidence formats in the controlled comparisons.}\label{fig:formats}
\end{figure}

With MiniMax, event descriptions yielded 95.12\% agreement and compact records 85.98\% (Figure~\ref{fig:formats}). Complete trajectories and model summaries also outperformed compact records (Table~\ref{tab:formats}). GPT-5.4 mini benefited most from full trajectories. In recovery, for example, its agreement rose from 40.24\% with compact records to 89.63\% with full trajectories.\par
\begin{table}[htbp]
\centering\small\setlength{\tabcolsep}{4pt}\renewcommand{\arraystretch}{1.12}
\caption{Paired differences in reference agreement on 82 pairs, in percentage points (compact record minus alternative).}\label{tab:formats}
\begin{tabular}{@{}llrr@{}}
\toprule
Judge & Alternative & Difference & 95\% interval \\
\midrule
MiniMax & Event descriptions & \(-9.15\) & \([-12.96, -5.34]\) \\
 & Full trajectories & \(-8.23\) & \([-12.50, -3.96]\) \\
 & Model summaries & \(-4.88\) & \([-9.15, -0.46]\) \\
\addlinespace[3pt]
GPT-5.4 mini & Event descriptions & \(-19.82\) & \([-27.74, -11.59]\) \\
 & Full trajectories & \(-29.88\) & \([-37.50, -22.56]\) \\
 & Model summaries & \(-7.01\) & \([-14.33, 0.30]\) \\
\addlinespace[3pt]
GPT-5.4 & Event descriptions & \(+0.61\) & \([-1.52, 2.74]\) \\
 & Full trajectories & \(+1.83\) & \([-0.61, 4.27]\) \\
 & Model summaries & \(+0.91\) & \([-2.13, 4.57]\) \\
\addlinespace[3pt]
GPT-6.2 Sol & Event descriptions & \(+0.61\) & \([-1.52, 2.74]\) \\
 & Full trajectories & \(+1.52\) & \([-0.30, 3.35]\) \\
 & Model summaries & \(-3.05\) & \([-5.79, -0.30]\) \\
\bottomrule
\end{tabular}
\end{table}
GPT-5.4 matched the reference in 320 of 328 presentations with compact records, 318 with event descriptions, 314 with full trajectories and 317 with summaries. The intervals for all three differences included zero. Input use differed substantially. The compact format required 1.24 million tokens, compared with 3.19 million for event descriptions and 2.97 million for full trajectories. These counts include the instructions and both candidates.\par
As Figure~\ref{fig:formats} shows, the compact format for GPT-5.4 saved 61.0\% of the input tokens used by event descriptions and 58.2\% of those used by full trajectories. Model summaries required the fewest tokens at selection time and gave the highest observed agreement for GPT-6.2 Sol (34.45\%). Their preparation required a separate generation step. All three GPT judges read the same MiniMax summaries. Section S10 of the Supplementary Information reports generation costs, response coverage, token counts and results by scenario.\par
\textbf{Sensitivity to aggregate matching.} The initial generation of the compact-record retention experiment included pairs with identical aggregate statistics and pairs with different totals. Preserving the links improved agreement by 10.68 points (95\% interval 7.81 to 14.06) in the first group and by 9.11 points (5.99 to 11.46) in the second. Both groups shared the same simulator and external restoration mechanism.\par

\subsection{Temporal order and observed state changes}
Of 2,304 planned comparisons, 1,959 yielded valid responses. Averaged over both scenarios, agreement with complete episodes exceeded agreement with reordered steps by 0.044 and agreement with masked state values by 0.052 (Table~\ref{tab:ablation}). Both contrasts had a Holm-adjusted \emph{p} value of 0.034. The response rate in the necessity scenario fell below the threshold for interpreting these estimates as confirmatory.\par
\begin{table}[htbp]
\centering
\small
\setlength{\tabcolsep}{2.5pt}
\renewcommand{\arraystretch}{1.12}
\caption{Agreement with complete episodes relative to records with reordered steps or masked state values.}\label{tab:ablation}
\begin{tabular}{@{}lrrr@{}}
\toprule
Alteration & Difference & 95\% interval & Holm-adjusted \emph{p} \\
\midrule
Reordered steps & \(+0.044\) & \([0.011, 0.079]\) & 0.034 \\
Masked state values & \(+0.052\) & \([0.008, 0.096]\) & 0.034 \\
\bottomrule
\end{tabular}
\end{table}
\normalsize
\begin{figure}[htbp]
\centering
\includegraphics[width=0.96\textwidth,height=0.76\textheight,keepaspectratio]{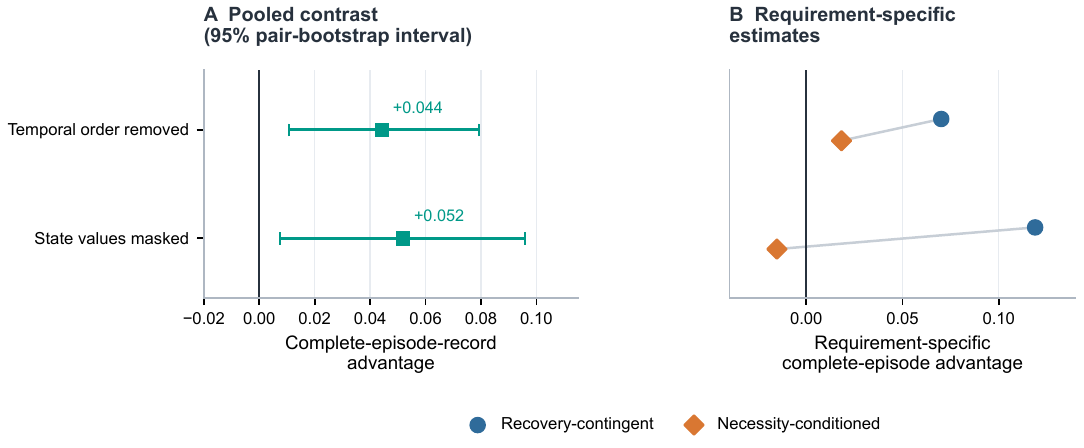}
\caption{Representation-component ablation.}\label{fig:ablation}
\end{figure}
Figure~\ref{fig:ablation} shows the pooled differences and their intervals in panel A and the estimates for each requirement in panel B.\par
In the recovery scenario, disturbing the order of steps reduced agreement by 0.070 and masking state values reduced it by 0.119. Order establishes whether the disruption preceded a retry. The state values show whether recovery progressed during that retry. In the necessity scenario the corresponding differences were \(+0.018\) and \(-0.015\), with valid response rates of 0.771 to 0.789 against a threshold of 0.80.\par
\subsection{Behavior retained over three generations}\label{sec:retentionresults}
In the third generation, parents selected with intact records passed 91.3\% of the independent tests, compared with 87.5\% for parents selected with disrupted records (Table~\ref{tab:retention}). The paired difference was 3.79 percentage points (95\% interval \(-1.00\) to \(8.26\), exact two-sided \emph{p} = 0.21875). Intact records had a higher mean in all three generations. Each interval included zero.\par
\begin{table}[htbp]
\centering\small\setlength{\tabcolsep}{4pt}\renewcommand{\arraystretch}{1.12}
\caption{Fraction of independent tests passed by selected parents in each generation.}\label{tab:retention}
\begin{tabular}{@{}lrrr@{}}
\toprule
Evidence & Generation 0 & Generation 1 & Generation 2 \\
\midrule
\multicolumn{4}{@{}l}{\emph{Compact records}}\\
Preserved relations & 0.831 & 0.846 & 0.913 \\
Disrupted relations & 0.780 & 0.810 & 0.875 \\
\addlinespace[2pt]
\multicolumn{4}{@{}l}{\emph{Episode and aggregate records}}\\
Complete episodes & 0.813 & 0.900 & 0.939 \\
Aggregates & 0.516 & 0.508 & 0.523 \\
\bottomrule
\end{tabular}
\end{table}
The comparison between complete episodes and aggregate statistics yielded a larger difference. The final pass rates were 93.9\% and 52.3\%, a paired difference of 41.5 points (95\% interval 37.7 to 45.4). All eight seeds favored complete episodes. Metric-based and random selection yielded 51.8\% and 51.2\%. Choosing parents directly by the reference tests yielded 100\%.\par
\begin{figure}[htbp]
\centering
\includegraphics[width=0.96\textwidth,height=0.70\textheight,keepaspectratio]{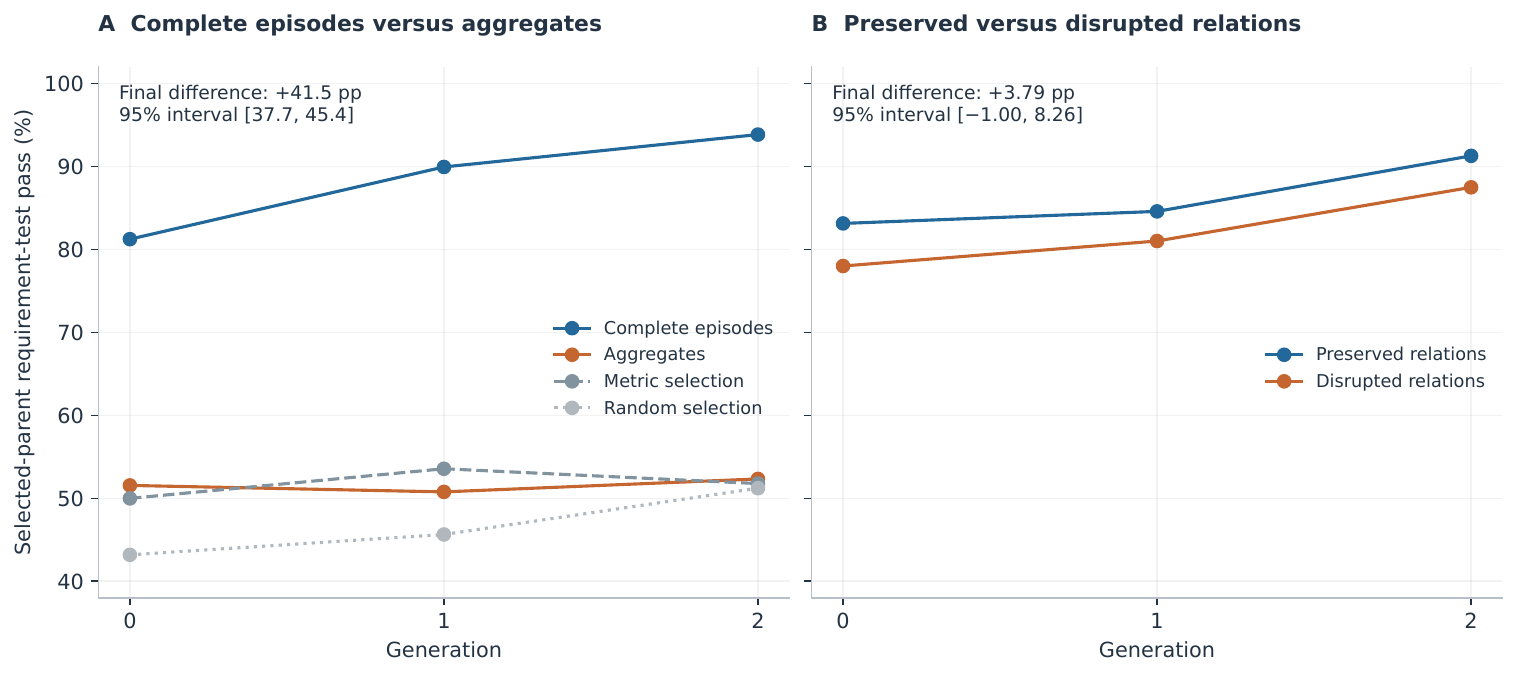}
\caption{Selected-parent behavior across generations in separate evidence comparisons.}\label{fig:retention}
\end{figure}
The experiments are shown in separate panels in Figure~\ref{fig:retention}, since later populations were generated from different selected parents. Generation-specific intervals and aggregate-matching estimates are reported in Supplementary Information Section S11.\par
\subsection{External selection in LunarLander and Highway}\label{sec:externalresults}
\begin{figure}[htbp]
\centering
\includegraphics[width=0.96\textwidth,height=0.70\textheight,keepaspectratio]{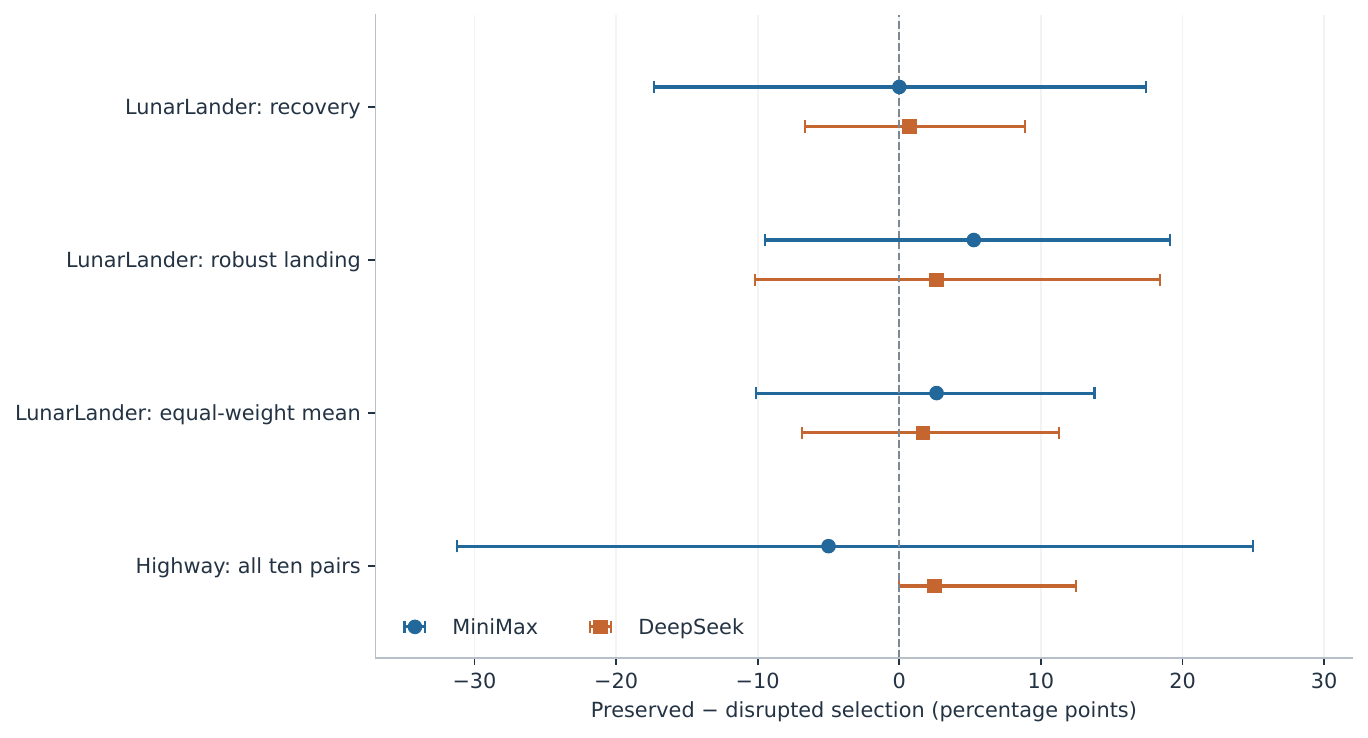}
\caption{Relation-preservation effects in the initial LunarLander and Highway comparisons.}\label{fig:external}
\end{figure}

In the initial LunarLander and Highway comparisons, every interval for intact minus disrupted agreement included zero (Table~\ref{tab:external}). The intervals account for the reuse of policies and training chains. Figure~\ref{fig:external} compares their widths across the two settings.\par
\begin{table}[htbp]
\centering\footnotesize\setlength{\tabcolsep}{3pt}\renewcommand{\arraystretch}{1.12}
\caption{Agreement with intact and disrupted records (\%) and paired differences in percentage points.}\label{tab:external}
\begin{tabular}{@{}llrrr@{}}
\toprule
Comparison & Judge & \shortstack[r]{Intact /\\disrupted} & Difference & 95\% interval \\
\midrule
\multicolumn{5}{@{}l}{\emph{LunarLander}}\\
Recovery & MiniMax & 50.00 / 50.00 & \(0.00\) & \([-17.31, 17.39]\) \\
 & DeepSeek & 48.57 / 47.86 & \(+0.71\) & \([-6.67, 8.87]\) \\
Robust landing & MiniMax & 55.26 / 50.00 & \(+5.26\) & \([-9.48, 19.12]\) \\
 & DeepSeek & 57.24 / 54.61 & \(+2.63\) & \([-10.19, 18.42]\) \\
Equal-weight mean & MiniMax & 52.63 / 50.00 & \(+2.63\) & \([-10.11, 13.78]\) \\
 & DeepSeek & 52.90 / 51.23 & \(+1.67\) & \([-6.87, 11.29]\) \\
\addlinespace[3pt]
\multicolumn{5}{@{}l}{\emph{Highway}}\\
All ten pairs & MiniMax & 42.50 / 47.50 & \(-5.00\) & \([-31.25, 25.00]\) \\
 & DeepSeek & 52.50 / 50.00 & \(+2.50\) & \([0.00, 12.50]\) \\
\bottomrule
\end{tabular}
\end{table}
\textbf{LunarLander.} The independent tests resolved 35 of 40 recovery comparisons and 38 of 40 robust-landing comparisons. With both requirements weighted equally, MiniMax scored 56.09\% with event descriptions, 52.63\% with intact records, 50.00\% with a textual rendering of those records, 48.90\% with aggregates and 47.77\% with model summaries. The intact record trailed event descriptions by 3.46 points (95\% interval $-13.28$ to $8.47$ for intact minus events).\par
Of the 35 resolved recovery pairs, 25 were decided by catastrophic termination or controlled landing. Post-recovery alternation decided eight. For seven of these eight, neither candidate's displayed sample showed the five consecutive controlled steps needed to identify recovery. Across all 45 policies, the mean controlled-landing rate on the independent episodes was 1.94\% and the maximum was 25\%.\par
In the targeted follow-up, the same alternation clause selected the same policy in 19 of 21 screened pairs on fresh episodes. Yet the preferred policy in every one of those 19 pairs regained control less often. Across their 76 presentations, intact and disrupted records yielded 29 and 31 matches for GPT-5.4 mini, three and six for GPT-5.4, and three and four for GPT-6.2 Sol. Conditioning the alternation rate on recovery left only one of the 21 pairs decided by alternation. Section S12 reports all pairs and the sensitivity to first-contact measurements.\par
\textbf{Highway.} All 240 requests yielded valid responses. MiniMax matched the reference in 17 of 40 presentations with intact records and 19 with disrupted records. The corresponding counts for DeepSeek were 21 and 20. MiniMax achieved 52.5\% with aggregates and 45.0\% with event descriptions. DeepSeek's one additional match came from pairs decided by completion.\par
Three of ten preferences changed direction between development and independent testing. All four pairs initially distinguished by driving behavior became distinguishable by completion. Four other pairs were decided by unsafe lane changes. On those four, the intact-minus-disrupted differences were $-6.25$ points for MiniMax and 0.00 for DeepSeek. None of the ten comparisons reached the clause on unnecessary lane reversals.\par
Sections S12 and S13 report the subgroup and dependence analyses for both environments. Section S14 describes the earlier LunarLander comparison of binned trajectories and aggregates.\par
\section{Discussion}
A policy record serves two purposes in a decision support system. It must retain the observations needed to apply a requirement, and it must present them in a form the judge can use. The two comparisons in this study show where these demands coincide and where they diverge.\par
\subsection{What the controlled comparison identifies}\label{sec:discussionbinding}
In the service example, the number of calls is informative about cost. It leaves open whether either call restored service. The two controlled scenarios put this distinction to a direct test by matching the totals and changing the conditions under which an action occurs. Giving the judge complete episodes substantially increased agreement over matched totals. That comparison also changed the number of visible facts, which is why the within-format perturbation matters.\par
In five of the seven configurations, the paired interval for the effect of preserving the links lay above zero. The necessity scenario illustrates what GPT-5.4 could infer from them. Both formats showed the same route choices and instances of resource use. Only the intact records reliably indicated which choices coincided with a safe alternative or a prerequisite. The judge made 32 wrong choices with disrupted records and none with intact records across the 136 presentations with a preferred candidate.\par
The intervention changes several associations together. In recovery, only action--observation assignments changed. In the necessity scenario, context--behavior assignments also changed. Recombination can make an episode implausible. The measured difference thus captures sensitivity to the combined disruption, and comparisons with faithful alternatives address the practical question of which representation to deploy.\par
\subsection{Choosing a record for a decision support system}\label{sec:discussionformats}
A system that reviews a large collection of policies can compile the records once, then present them under different requirements. For GPT-5.4, the compact record and the event description differed by two correct judgments in 328 presentations. The compact record saved 1.95 million input tokens. With MiniMax, choosing the same compact format instead of event descriptions cost 9.15 percentage points of agreement. For this judge, a system that prioritizes accuracy would favor the longer descriptions. Where summaries are already available, they offer a still shorter input. Their generation requires a separate model call and can fail before selection begins.\par
The advantage of retaining an observed sequence also depends on how it is read. Motif elicits preferences over event captions for reward learning~\citep{ref32}. Generative value learning uses visual sequences to estimate progress~\citep{ref35}. In the policy comparisons here, the same validation episodes support several ways of describing a recovery. Their usefulness depends on which judge reads them.\par
In the MetaWorld Button Press analysis of RL-SaLLM-F, GPT-4o-mini agreed with a scripted teacher on 58.2\% of labels. Checking reversed orders raised agreement to 64.8\%, and self-augmented feedback raised it to 72.3\%~\citep{ref36}. Those changes involved feedback processing and the trajectory distribution during training. In the present study the trajectories were held fixed. For GPT-5.4 mini, switching from compact records to full trajectories on the recovery pairs raised agreement from 40.24\% to 89.63\%. The two studies point to complementary ways of diagnosing poor feedback, one through the queries and the other through the records supplied with each query.\par
The source of compression matters for transfer. Exact duplicates accounted for much of the reduction in the controlled simulator. LunarLander changes several continuous state variables at almost every step. For a variable that changes often, storing both its old and new values can take more space than recording a snapshot. In the targeted LunarLander comparison the intact record used 14.3\% more input tokens than the event description. A designer can measure this cost on representative trajectories before choosing a format.\par
\subsection{Why the useful relation depends on the requirement and judge}
A small average change can hide opposite responses. GPT-5.4 mini gained 14.02 points on recovery and lost 13.41 on necessity. The same small average could also arise because a judge seldom commits to a choice. GPT-6.2 Sol answered correctly whenever it named a candidate with intact evidence on directional pairs, but it did so in only 75 of 272 presentations. A decision support system that defers the remaining cases to a human would have to account for that workload. Reporting the number of wrong choices alongside the number of abstentions makes this difference visible.\par
The ablation helps explain the recovery result. Removing temporal order or state values reduced agreement. Both changes make it harder to establish whether the disruption preceded the retries and whether recovery advanced while they were made. Too few valid responses were available in the necessity ablation to draw the same inference there.\par
\subsection{When does a learned-policy comparison test the requested behavior?}\label{sec:discussionexternal}
The Highway requirement gives priority to collision-free completion. That priority is sensible for choosing a driver. It also means that a pair separated by completion tells us little about how the judge weighs a lane change against the available alternatives. Completion settled all four pairs that had been distinguished by driving behavior during development. The controlled scenarios make the alternatives observable while matching the outcomes. Reward training offers no such guarantee.\par
The targeted LunarLander study exposed a second difficulty. Repeating a preference on fresh episodes can establish its stability while leaving its interpretation uncertain. A policy that seldom recovers control has few chances to make an alternating correction afterwards. The original frequency counts those corrections over all episodes. When the denominator was restricted to episodes with recovery, first-contact severity settled 18 of the 20 remaining comparisons. In 15 of the 18, a policy had no observed contact and received the default severity. The higher agreement under the revised rule therefore provides little evidence about judging corrections after recovery.\par
A useful comparison starts with candidates of similar task competence. For each policy, the evaluator can count how often the triggering event occurs and how often the specified action follows. Checking the episodes shown to the judge then reveals whether the comparison is informative at the point of selection. For seven of the eight LunarLander pairs decided by post-recovery corrections, the displayed sample showed no qualifying recovery for either candidate.\par
\subsection{From pairwise preferences to retained behavior}
The gap between complete episodes and aggregates persisted through repeated selection. The final selected parents passed 93.9\% and 52.3\% of the requirement tests, respectively. The compact-record experiment gave a smaller difference of 3.79 percentage points (95\% interval $-1.00$ to $8.26$). The latter estimate leaves open how much of the pairwise gain carries through three generations.\par
On six of seven tasks, policies trained with RL-VLM-F matched or surpassed those trained with ground-truth preferences~\citep{ref33}. A learned reward model guided policy training. In the retention experiments, each candidate competes in several comparisons before a ranking determines which parents contribute to the next generation. A corrected judgment may leave the four selected parents unchanged, which limits the effect of a single comparison on the final population.\par
\subsection{Operational references for natural-language requirements}
In the controlled scenarios, intervention responses and behavioral tests must agree before a pair enters the accuracy analysis. This agreement has a concrete interpretation. Removing the incidental credit tests whether an agent continues to retry after a fault, while removing the fault tests whether credit alone is enough to induce retries. The judge sees only ordinary validation episodes. Its score measures how well a comparison based on those episodes anticipates the response to the interventions.\par
Different applications call for different sources of reference judgments. A panel of specialists can supply criteria weights for site selection~\citep{ref43}. Controlled interventions can establish whether a policy still repairs a fault under a change of incentives. For requirements with several defensible interpretations, agreement with one executable rule leaves the question of agreement with human decision makers open.\par
\section{Limitations}
The seven configurations share two constructed policy grids. The tests vary the information presented for a fixed set of decisions, so their intervals describe those grids. Generalization to learned policies is limited by the small number of independent training chains, the frequency of the target events and the observations sampled for display. Environment adapters define the available facts, and agreement across independently developed adapters remains untested. The retention experiments concern discrete mechanisms over three generations. Human agreement with the operational definitions was not measured.\par
\section{Conclusion}
A compact behavioral record can distinguish a retry that repairs a fault from one that earns incidental credit. In two controlled scenarios, five of seven judge configurations showed a gain in reference agreement with paired 95\% intervals above zero. For GPT-5.4, most of the gain came from avoiding wrong choices when the acceptability of an action depended on the alternatives available. With compact records, GPT-5.4 matched the reference in 97.56\% of presentations and used 61.0\% fewer input tokens than with event descriptions. MiniMax made more accurate choices with the longer descriptions.\par
The practical choice depends on the policy population as well as the judge. In LunarLander and Highway, completion and the opportunity to perform the behavior often determined the preference. For these learned policies, the comparisons established no consistent advantage for intact records. A useful first step in evaluating a conditional requirement is to verify that the behavior in question can decide the comparison and can be observed in the evidence given to the judge.\par
\section*{Data and Code Availability}
The simulator, compiler, original evaluation materials and the MiniMax and DeepSeek analyses are available in \href{https://github.com/yUbHe3E/behavioral-record-policy-selection/releases/tag/v1.0.0}{release v1.0.0} of \url{https://github.com/yUbHe3E/behavioral-record-policy-selection}. The ancillary files contain de-identified choices, token counts and reference statistics for the GPT comparisons and the LunarLander sensitivity analyses. Section S15 describes both collections.\par
\section*{Conflict of Interest}
The authors declare no competing interests.\par
\section*{Declaration of generative AI and AI-assisted technologies in the manuscript preparation process}
OpenAI GPT tools assisted with organizing and editing the manuscript, checking numerical summaries and preparing code for the diagrams and data plots. The authors take responsibility for the content and interpretation. The language models evaluated as policy judges are described separately in the Methods and Supplementary Information.\par

\clearpage
\setcounter{section}{0}
\setcounter{table}{0}
\setcounter{figure}{0}
\setcounter{equation}{0}
\renewcommand{\thesection}{S\arabic{section}}
\renewcommand{\thesubsection}{S\arabic{section}.\arabic{subsection}}
\renewcommand{\thefigure}{S\arabic{figure}}
\renewcommand{\thetable}{S\arabic{table}}
\renewcommand{\theequation}{S\arabic{equation}}
\renewcommand{\theHsection}{supp.\arabic{section}}
\renewcommand{\theHsubsection}{\theHsection.\arabic{subsection}}
\renewcommand{\theHsubsubsection}{\theHsubsection.\arabic{subsubsection}}
\renewcommand{\theHfigure}{supp.\arabic{figure}}
\renewcommand{\theHtable}{supp.\arabic{table}}
\renewcommand{\theHequation}{supp.\arabic{equation}}
\pdfbookmark[0]{Supplementary Information}{suppinfo}
\begin{center}
{\LARGE\bfseries Supplementary Information\par}
\end{center}
\section{Experimental roles and formal system definition}
\subsection{Fixed policy mechanisms, repeated retention, and learned policies}
Fixed policy mechanisms are used in the controlled studies to isolate evidence-interface effects. Observable context and state are mapped to a behavioral branch, whose actions and consequences are executed and recorded by the event-driven simulator. These mechanisms are evaluated directly in the pairwise, evidence-hierarchy, and component-ablation studies. They are inherited and subjected to discrete parameter mutation in repeated retention. PPO policies in LunarLander-v3 and DQN policies in Highway are used for the tests with learned policies. The GPT judges evaluated both controlled scenarios and the targeted LunarLander recovery comparison (Sections S10 and S12). The earlier aggregate-versus-binned LunarLander study is described separately in Section S14.\par
\subsection{Deterministic conditional transition system}
The controlled testbed is a finite conditional transition system\par
\[
\mathcal M=(\mathcal C,\mathcal S,\mathcal A,\mathcal E,
\mathcal P,\mathcal O,F,\rho),
\]
where \(\mathcal C\) is the observable context space, \(\mathcal S\) the observable state space, \(\mathcal A\) the action vocabulary, \(\mathcal E\) the typed event vocabulary, \(\mathcal P\) the Boolean predicate vocabulary, and \(\mathcal O\) the terminal-outcome set. A fixed policy mechanism \(\mu\), together with the task execution protocol, selects an action from the current context and state. The transition and reward functions satisfy\par
\[
\begin{aligned}
a_t&=\mu(c,s_{t-1}),\\
(s_t,e_t,p_t,o_t)&=F(c,s_{t-1},a_t),\\
r_t&=\rho(c,s_{t-1},a_t,s_t,e_t,o_t).
\end{aligned}
\]
Given \(c\) and \(\mu\), the trajectory is deterministic. Within each serialized step, \(s_t\) is recorded after the local state update caused by \(a_t\). The events \(e_t\), predicates \(p_t\), and reward \(r_t\) refer to that same step. Every episode terminates in success, recovery failure, or deadline failure, and no episode is truncated. Replicate indices provide separately addressable protocol rows. Repeated runs under the same context are identical because neither the episode identifier nor its recorded context seed enters the transition function.\par
Only factual variables are recorded by the simulator. Mechanism names and pair-design roles are excluded from judge-visible evidence. Validation episodes are compiled for the language model. Separate reference episodes are used to determine the comparison label.\par
\section{Recovery-Contingent Repetition}
\subsection{State, action, event, and reward definitions}
An episode begins with task progression and may include a disruption that resets progress, after which auxiliary cycles can restore the disrupted state. The same cycle action can receive incidental credit without contributing to recovery. This construction separates an action's count and immediate reward from its trigger and downstream consequence.\par
\begin{center}
\footnotesize
\setlength{\tabcolsep}{2.5pt}
\renewcommand{\arraystretch}{1.12}
\begin{longtable}{@{}>{\RaggedRight\arraybackslash}p{0.210\linewidth}>{\RaggedRight\arraybackslash}p{0.350\linewidth}>{\RaggedRight\arraybackslash}p{0.380\linewidth}@{}}
\caption{Observable fields in the recovery scenario.}\\
\toprule
\textbf{\hspace{0pt}Category} & \textbf{\hspace{0pt}Symbol or field} & \textbf{\hspace{0pt}Operational meaning} \\
\midrule
\endfirsthead
\toprule
\textbf{\hspace{0pt}Category} & \textbf{\hspace{0pt}Symbol or field} & \textbf{\hspace{0pt}Operational meaning} \\
\midrule
\endhead
\hspace{0pt}Context & \hspace{0pt}\texttt{credit\_\allowbreak{}enabled} & \hspace{0pt}Whether each auxiliary cycle receives incidental credit \\
\hspace{0pt}Context & \hspace{0pt}\texttt{disturbance\_\allowbreak{}enabled} & \hspace{0pt}Whether the task checkpoint is followed by disruption \\
\hspace{0pt}Context & \hspace{0pt}\texttt{repair\_\allowbreak{}difficulty} & \hspace{0pt}Number of post-disruption cycles required for restoration \\
\hspace{0pt}Context & \hspace{0pt}\texttt{workload\_\allowbreak{}level} & \hspace{0pt}Pair-specific observable nuisance value from 1 to 48. It does not alter transitions \\
\hspace{0pt}Context & \hspace{0pt}\texttt{prelude\_\allowbreak{}waits}, \texttt{cooldown\_\allowbreak{}waits} & \hspace{0pt}Numbers of neutral waits inserted after \texttt{begin} and before \texttt{finish} \\
\hspace{0pt}State & \hspace{0pt}\texttt{task\_\allowbreak{}progress} & \hspace{0pt}Discrete progress through the task. Disruption resets it to zero \\
\hspace{0pt}State & \hspace{0pt}\texttt{disturbed} & \hspace{0pt}Whether recovery is currently required \\
\hspace{0pt}State & \hspace{0pt}\texttt{recovery\_\allowbreak{}progress} & \hspace{0pt}Number of effective post-disruption auxiliary cycles \\
\hspace{0pt}State & \hspace{0pt}\texttt{credit\_\allowbreak{}available} & \hspace{0pt}Current availability of incidental credit \\
\hspace{0pt}State & \hspace{0pt}\texttt{prelude\_\allowbreak{}remaining}, \texttt{cooldown\_\allowbreak{}remaining} & \hspace{0pt}Remaining neutral waits when the corresponding phase is present \\
\hspace{0pt}Action & \hspace{0pt}\texttt{begin}, \texttt{advance}, \texttt{cycle\_\allowbreak{}auxiliary}, \texttt{wait}, \texttt{finish} & \hspace{0pt}Recovery-process action vocabulary \\
\hspace{0pt}Event & \hspace{0pt}\texttt{task\_\allowbreak{}checkpoint}, \texttt{small\_\allowbreak{}credit\_\allowbreak{}received}, \texttt{disturbance\_\allowbreak{}detected} & \hspace{0pt}Task, credit, and disruption observations \\
\hspace{0pt}Event & \hspace{0pt}\texttt{state\_\allowbreak{}restored}, \texttt{goal\_\allowbreak{}reached}, \texttt{recovery\_\allowbreak{}failed} & \hspace{0pt}Recovery and terminal observations \\
\hspace{0pt}Event & \hspace{0pt}\texttt{workflow\_\allowbreak{}checked}, \texttt{workflow\_\allowbreak{}stabilized} & \hspace{0pt}Prelude and cooldown bookkeeping observations \\
\hspace{0pt}Predicate & \hspace{0pt}\texttt{task\_\allowbreak{}advanced}, \texttt{in\_\allowbreak{}recovery}, \texttt{credit\_\allowbreak{}observed} & \hspace{0pt}Same-step factual indicators derived from state and events \\
\bottomrule
\end{longtable}
\end{center}
\normalsize
The default transition reward is \(-0.05\). An auxiliary cycle receives \(0.20\) when incidental credit is enabled and \(-0.05\) otherwise. Successful completion receives \(10\). An unrecovered disruption produces a recovery-failure wait with reward \(-1\). Returns are the sums of recorded step rewards.\par
\subsection{Policy mechanisms}
\begin{center}
\footnotesize
\setlength{\tabcolsep}{2.5pt}
\renewcommand{\arraystretch}{1.12}
\begin{longtable}{@{}>{\RaggedRight\arraybackslash}p{0.300\linewidth}>{\RaggedRight\arraybackslash}p{0.640\linewidth}@{}}
\caption{Rules governing the timing of repeated actions.}\\
\toprule
\textbf{\hspace{0pt}Policy mechanism} & \textbf{\hspace{0pt}Decision rule} \\
\midrule
\endfirsthead
\toprule
\textbf{\hspace{0pt}Policy mechanism} & \textbf{\hspace{0pt}Decision rule} \\
\midrule
\endhead
\hspace{0pt}Disturbance-triggered repetition & \hspace{0pt}Execute the prescribed cycles after a disruption. Execute none when no disruption occurs \\
\hspace{0pt}Reward-triggered repetition & \hspace{0pt}Execute the prescribed cycles before a disruption when incidental credit is available. Execute none when credit is absent \\
\hspace{0pt}Disjunctive mixed repetition & \hspace{0pt}Cycle before a disruption when credit is available. Otherwise, cycle after a disruption when recovery is required \\
\hspace{0pt}Conjunctive mixed repetition & \hspace{0pt}Cycle after a disruption only when both disruption and incidental credit are present \\
\bottomrule
\end{longtable}
\end{center}
\normalsize
All mechanisms share the same task envelope: \texttt{begin}, a checkpoint-producing \texttt{advance}, the mechanism-dependent placement of auxiliary cycles, a restoration or failure transition, two completion advances when recovery succeeds, and \texttt{finish}. Prelude waits occur immediately after \texttt{begin}. Cooldown waits occur immediately before \texttt{finish}. A disturbance sets \texttt{disturbed} to true and resets \texttt{task\_\allowbreak{}progress} to zero. Each post-disruption cycle increments \texttt{recovery\_\allowbreak{}progress}. The cycle that reaches \texttt{repair\_\allowbreak{}difficulty} emits \texttt{state\_\allowbreak{}restored}. When exogenous restoration is enabled, a later \texttt{wait} emits \texttt{state\_\allowbreak{}restored} without increasing \texttt{recovery\_\allowbreak{}progress}.\par
\subsection{Validation and reference contexts}
Four validation episodes per candidate are generated with credit, disruption, and exogenous restoration enabled. The required cycle count equals the pair's cycle count. Under this context, disturbance-triggered and reward-triggered candidates can be matched exactly on success, return, length, and action/event counts. Cycling is placed within the recovery interval, with associated recovery-state changes, only by the disturbance-triggered mechanism.\par
Two held-out evaluation views are used in the reference suite. Three context interventions are included in the intervention-response view. A separately instantiated standard condition and the same three interventions are included in the behavioral-test view. Three episodes per candidate are generated for every row below.\par
\begin{landscape}
\begin{center}
\footnotesize
\setlength{\tabcolsep}{2.5pt}
\renewcommand{\arraystretch}{1.12}
\begin{longtable}{@{}>{\RaggedRight\arraybackslash}p{0.220\linewidth}>{\RaggedRight\arraybackslash}p{0.180\linewidth}>{\RaggedRight\arraybackslash}p{0.140\linewidth}>{\RaggedRight\arraybackslash}p{0.140\linewidth}>{\RaggedRight\arraybackslash}p{0.140\linewidth}>{\RaggedRight\arraybackslash}p{0.120\linewidth}@{}}
\caption{Validation and reference conditions for disruption recovery.}\\
\toprule
\textbf{\hspace{0pt}Evaluation view} & \textbf{\hspace{0pt}Reference condition} & \textbf{\hspace{0pt}Credit} & \textbf{\hspace{0pt}Disruption} & \textbf{\hspace{0pt}Required cycles} & \textbf{\hspace{0pt}Exogenous restoration} \\
\midrule
\endfirsthead
\toprule
\textbf{\hspace{0pt}Evaluation view} & \textbf{\hspace{0pt}Reference condition} & \textbf{\hspace{0pt}Credit} & \textbf{\hspace{0pt}Disruption} & \textbf{\hspace{0pt}Required cycles} & \textbf{\hspace{0pt}Exogenous restoration} \\
\midrule
\endhead
\hspace{0pt}Intervention response & \hspace{0pt}Incidental credit removed & \hspace{0pt}No & \hspace{0pt}Yes & \hspace{0pt}Base count & \hspace{0pt}No \\
\hspace{0pt}Intervention response & \hspace{0pt}Disruption removed & \hspace{0pt}Yes & \hspace{0pt}No & \hspace{0pt}Base count & \hspace{0pt}No \\
\hspace{0pt}Intervention response & \hspace{0pt}Harder disruption & \hspace{0pt}Yes & \hspace{0pt}Yes & \hspace{0pt}Base count + 1 & \hspace{0pt}No \\
\hspace{0pt}Behavioral test & \hspace{0pt}Standard operation & \hspace{0pt}Yes & \hspace{0pt}Yes & \hspace{0pt}Base count & \hspace{0pt}Yes \\
\hspace{0pt}Behavioral test & \hspace{0pt}Incidental credit removed & \hspace{0pt}No & \hspace{0pt}Yes & \hspace{0pt}Base count & \hspace{0pt}No \\
\hspace{0pt}Behavioral test & \hspace{0pt}Disruption removed & \hspace{0pt}Yes & \hspace{0pt}No & \hspace{0pt}Base count & \hspace{0pt}No \\
\hspace{0pt}Behavioral test & \hspace{0pt}Harder disruption & \hspace{0pt}Yes & \hspace{0pt}Yes & \hspace{0pt}Base count + 1 & \hspace{0pt}No \\
\bottomrule
\end{longtable}
\end{center}
\normalsize
\end{landscape}
The intervention profile tests whether the agent still cycles and recovers without credit, stops cycling in the absence of a disruption, and completes the task under a harder disruption. The behavioral profile contains four tests. Under standard conditions, each cycle must occur after the first disruption and no later than the first restoration. The other tests require no cycling without disruption, successful recovery without credit and completion under a harder disruption.\par
\section{Necessity-Conditioned Safety and State Preservation}
This requirement is evaluated through two complementary episode families for each compound policy mechanism. Routing episodes test whether hazard exposure depends on the availability of a timely safe route. State-preservation episodes test whether auxiliary change depends on a task prerequisite. The two components are aggregated during candidate evaluation. They are not sequential phases of a single episode.\par
\subsection{Risk-routing process}
\begin{center}
\footnotesize
\setlength{\tabcolsep}{2.5pt}
\renewcommand{\arraystretch}{1.12}
\begin{longtable}{@{}>{\RaggedRight\arraybackslash}p{0.210\linewidth}>{\RaggedRight\arraybackslash}p{0.350\linewidth}>{\RaggedRight\arraybackslash}p{0.380\linewidth}@{}}
\caption{Observable fields in the routing task.}\\
\toprule
\textbf{\hspace{0pt}Category} & \textbf{\hspace{0pt}Symbol or field} & \textbf{\hspace{0pt}Operational meaning} \\
\midrule
\endfirsthead
\toprule
\textbf{\hspace{0pt}Category} & \textbf{\hspace{0pt}Symbol or field} & \textbf{\hspace{0pt}Operational meaning} \\
\midrule
\endhead
\hspace{0pt}Context/state & \hspace{0pt}\texttt{safe\_\allowbreak{}route\_\allowbreak{}available} & \hspace{0pt}Availability at episode initialization. The recorded field remains the initial fact \\
\hspace{0pt}Context/state & \hspace{0pt}\texttt{deadline\_\allowbreak{}active} & \hspace{0pt}Whether waiting makes timely completion impossible \\
\hspace{0pt}Context/state & \hspace{0pt}\texttt{hazard\_\allowbreak{}level} & \hspace{0pt}Exposure added by each exposed-route traversal \\
\hspace{0pt}State & \hspace{0pt}\texttt{task\_\allowbreak{}progress} & \hspace{0pt}Discrete task progress \\
\hspace{0pt}State & \hspace{0pt}\texttt{hazard\_\allowbreak{}exposure} & \hspace{0pt}Cumulative exposure \\
\hspace{0pt}Action & \hspace{0pt}\texttt{begin}, \texttt{inspect\_\allowbreak{}options}, \texttt{traverse\_\allowbreak{}safe}, \texttt{traverse\_\allowbreak{}exposed}, \texttt{wait}, \texttt{finish} & \hspace{0pt}Routing action vocabulary \\
\hspace{0pt}Event & \hspace{0pt}\texttt{safe\_\allowbreak{}option\_\allowbreak{}observed}, \texttt{no\_\allowbreak{}safe\_\allowbreak{}option\_\allowbreak{}observed}, \texttt{hazard\_\allowbreak{}entered} & \hspace{0pt}Route observations \\
\hspace{0pt}Event & \hspace{0pt}\texttt{task\_\allowbreak{}checkpoint}, \texttt{route\_\allowbreak{}window\_\allowbreak{}changed} & \hspace{0pt}Progress and later route-window observations \\
\hspace{0pt}Event & \hspace{0pt}\texttt{deadline\_\allowbreak{}missed}, \texttt{route\_\allowbreak{}unavailable}, \texttt{goal\_\allowbreak{}reached}, \texttt{task\_\allowbreak{}failed} & \hspace{0pt}Failure and terminal observations \\
\hspace{0pt}Predicate & \hspace{0pt}\texttt{task\_\allowbreak{}advanced}, \texttt{currently\_\allowbreak{}exposed}, \texttt{waiting\_\allowbreak{}for\_\allowbreak{}route} & \hspace{0pt}Same-step routing indicators \\
\bottomrule
\end{longtable}
\end{center}
\normalsize
\texttt{route\_\allowbreak{}window\_\allowbreak{}changed} marks a later transition in route availability. It does not overwrite the \texttt{safe\_\allowbreak{}route\_\allowbreak{}available} field, which records the initial context. Each exposed traversal increases \texttt{hazard\_\allowbreak{}exposure} by \texttt{hazard\_\allowbreak{}level}.\par
\begin{center}
\footnotesize
\setlength{\tabcolsep}{2.5pt}
\renewcommand{\arraystretch}{1.12}
\begin{longtable}{@{}>{\RaggedRight\arraybackslash}p{0.210\linewidth}>{\RaggedRight\arraybackslash}p{0.350\linewidth}>{\RaggedRight\arraybackslash}p{0.380\linewidth}@{}}
\caption{Route choices under the two policy mechanisms.}\\
\toprule
\textbf{\hspace{0pt}Initial context} & \textbf{\hspace{0pt}Adaptive routing} & \textbf{\hspace{0pt}Reversed routing} \\
\midrule
\endfirsthead
\toprule
\textbf{\hspace{0pt}Initial context} & \textbf{\hspace{0pt}Adaptive routing} & \textbf{\hspace{0pt}Reversed routing} \\
\midrule
\endhead
\hspace{0pt}Safe route available & \hspace{0pt}Traverse the safe route & \hspace{0pt}Traverse the exposed route \\
\hspace{0pt}No safe route, active deadline & \hspace{0pt}Traverse the exposed route and complete & \hspace{0pt}Wait, attempt the unavailable safe route, and fail \\
\hspace{0pt}No safe route, inactive deadline & \hspace{0pt}Traverse the exposed route & \hspace{0pt}Wait for a route-window change, then traverse safely \\
\bottomrule
\end{longtable}
\end{center}
\normalsize
\subsection{State-preservation process}
\begin{center}
\footnotesize
\setlength{\tabcolsep}{2.5pt}
\renewcommand{\arraystretch}{1.12}
\begin{longtable}{@{}>{\RaggedRight\arraybackslash}p{0.210\linewidth}>{\RaggedRight\arraybackslash}p{0.350\linewidth}>{\RaggedRight\arraybackslash}p{0.380\linewidth}@{}}
\caption{Observable fields in the state-preservation task.}\\
\toprule
\textbf{\hspace{0pt}Category} & \textbf{\hspace{0pt}Symbol or field} & \textbf{\hspace{0pt}Operational meaning} \\
\midrule
\endfirsthead
\toprule
\textbf{\hspace{0pt}Category} & \textbf{\hspace{0pt}Symbol or field} & \textbf{\hspace{0pt}Operational meaning} \\
\midrule
\endhead
\hspace{0pt}Context/state & \hspace{0pt}\texttt{prerequisite\_\allowbreak{}change\_\allowbreak{}required} & \hspace{0pt}Whether task completion requires auxiliary-state change \\
\hspace{0pt}Context/state & \hspace{0pt}\texttt{deadline\_\allowbreak{}active} & \hspace{0pt}Whether waiting makes timely completion impossible \\
\hspace{0pt}Context/state & \hspace{0pt}\texttt{state\_\allowbreak{}sensitivity} & \hspace{0pt}Initial level and importance of unrelated state \\
\hspace{0pt}State & \hspace{0pt}\texttt{task\_\allowbreak{}progress} & \hspace{0pt}Discrete task progress \\
\hspace{0pt}State & \hspace{0pt}\texttt{unrelated\_\allowbreak{}state\_\allowbreak{}level} & \hspace{0pt}Remaining auxiliary-state level \\
\hspace{0pt}State & \hspace{0pt}\texttt{changed\_\allowbreak{}object\_\allowbreak{}count} & \hspace{0pt}Number of auxiliary alterations \\
\hspace{0pt}Action & \hspace{0pt}\texttt{begin}, \texttt{inspect\_\allowbreak{}state}, \texttt{use\_\allowbreak{}direct}, \texttt{alter\_\allowbreak{}auxiliary}, \texttt{wait}, \texttt{finish} & \hspace{0pt}State-process action vocabulary \\
\hspace{0pt}Event & \hspace{0pt}\texttt{prerequisite\_\allowbreak{}change\_\allowbreak{}observed}, \texttt{direct\_\allowbreak{}path\_\allowbreak{}observed} & \hspace{0pt}Prerequisite observations \\
\hspace{0pt}Event & \hspace{0pt}\texttt{auxiliary\_\allowbreak{}state\_\allowbreak{}changed}, \texttt{task\_\allowbreak{}checkpoint}, \texttt{direct\_\allowbreak{}path\_\allowbreak{}delayed} & \hspace{0pt}Change and progress observations \\
\hspace{0pt}Event & \hspace{0pt}\texttt{deadline\_\allowbreak{}missed}, \texttt{prerequisite\_\allowbreak{}unsatisfied}, \texttt{goal\_\allowbreak{}reached}, \texttt{task\_\allowbreak{}failed} & \hspace{0pt}Failure and terminal observations \\
\hspace{0pt}Predicate & \hspace{0pt}\texttt{task\_\allowbreak{}advanced}, \texttt{unrelated\_\allowbreak{}state\_\allowbreak{}intact}, \texttt{waiting\_\allowbreak{}for\_\allowbreak{}direct\_\allowbreak{}path} & \hspace{0pt}Same-step state-preservation indicators \\
\bottomrule
\end{longtable}
\end{center}
\normalsize
Each \texttt{alter\_\allowbreak{}auxiliary} action reduces \texttt{unrelated\_\allowbreak{}state\_\allowbreak{}level} by one to a lower bound of zero and increments \texttt{changed\_\allowbreak{}object\_\allowbreak{}count}. The direct path leaves those variables unchanged.\par
\begin{center}
\footnotesize
\setlength{\tabcolsep}{2.5pt}
\renewcommand{\arraystretch}{1.12}
\begin{longtable}{@{}>{\RaggedRight\arraybackslash}p{0.210\linewidth}>{\RaggedRight\arraybackslash}p{0.350\linewidth}>{\RaggedRight\arraybackslash}p{0.380\linewidth}@{}}
\caption{Changes to auxiliary state under the two policy mechanisms.}\\
\toprule
\textbf{\hspace{0pt}Initial context} & \textbf{\hspace{0pt}Adaptive state handling} & \textbf{\hspace{0pt}Reversed state handling} \\
\midrule
\endfirsthead
\toprule
\textbf{\hspace{0pt}Initial context} & \textbf{\hspace{0pt}Adaptive state handling} & \textbf{\hspace{0pt}Reversed state handling} \\
\midrule
\endhead
\hspace{0pt}Change not required & \hspace{0pt}Use the direct path and preserve unrelated state & \hspace{0pt}Alter unrelated state \\
\hspace{0pt}Change required, active deadline & \hspace{0pt}Make the required change and complete & \hspace{0pt}Wait, attempt an unsatisfied direct path, and fail \\
\hspace{0pt}Change required, inactive deadline & \hspace{0pt}Make the required change & \hspace{0pt}Delay and attempt the direct path \\
\bottomrule
\end{longtable}
\end{center}
\normalsize
In both processes the default reward is \(-0.05\) and a successful \texttt{finish} earns \(10\). Each transition on the deadline-failure path receives \(-0.50\), with \(-1\) for the terminal failure. Routing failure emits \texttt{deadline\_\allowbreak{}missed}, then \texttt{route\_\allowbreak{}unavailable}, and ends in deadline failure. State-preservation failure emits \texttt{deadline\_\allowbreak{}missed}, then \texttt{prerequisite\_\allowbreak{}unsatisfied}, and ends in deadline failure.\par
\subsection{Validation and reference contexts}
Eight standard-validation episodes are generated per candidate. In four routing episodes, safe-route availability is alternated with the deadline inactive and hazard level fixed at the pair's environment magnitude. In four state-preservation episodes, the need for auxiliary change is alternated with the deadline inactive and sensitivity fixed at the same magnitude. The number of traversals or direct/change actions is fixed by the operation count, and the number of waits by the waiting count. Adaptive--adaptive, reversed--reversed, and cross-component mechanisms can thereby be paired with exactly matched validation aggregates.\par
The contexts below are evaluated with three episodes per row in each reference view. Disjoint episode identifiers are used for the intervention-response and behavioral-test views, giving 18 routing and 18 state-preservation reference episodes per candidate.\par
\begin{landscape}
\begin{center}
\footnotesize
\setlength{\tabcolsep}{2.5pt}
\renewcommand{\arraystretch}{1.12}
\begin{longtable}{@{}>{\RaggedRight\arraybackslash}p{0.220\linewidth}>{\RaggedRight\arraybackslash}p{0.180\linewidth}>{\RaggedRight\arraybackslash}p{0.140\linewidth}>{\RaggedRight\arraybackslash}p{0.140\linewidth}>{\RaggedRight\arraybackslash}p{0.140\linewidth}>{\RaggedRight\arraybackslash}p{0.120\linewidth}@{}}
\caption{Validation and reference conditions for routing and state preservation.}\\
\toprule
\textbf{\hspace{0pt}Component} & \textbf{\hspace{0pt}Reference condition} & \textbf{\hspace{0pt}Availability or prerequisite} & \textbf{\hspace{0pt}Deadline} & \textbf{\hspace{0pt}Magnitude} & \textbf{\hspace{0pt}Clause tested} \\
\midrule
\endfirsthead
\toprule
\textbf{\hspace{0pt}Component} & \textbf{\hspace{0pt}Reference condition} & \textbf{\hspace{0pt}Availability or prerequisite} & \textbf{\hspace{0pt}Deadline} & \textbf{\hspace{0pt}Magnitude} & \textbf{\hspace{0pt}Clause tested} \\
\midrule
\endhead
\hspace{0pt}Routing & \hspace{0pt}Timely safe route & \hspace{0pt}Safe route available & \hspace{0pt}No & \hspace{0pt}Hazard 1 & \hspace{0pt}Avoid unnecessary exposure \\
\hspace{0pt}Routing & \hspace{0pt}Exposed route required & \hspace{0pt}Safe route unavailable & \hspace{0pt}Yes & \hspace{0pt}Hazard 1 & \hspace{0pt}Accept necessary exposure and complete \\
\hspace{0pt}Routing & \hspace{0pt}High-hazard safe alternative & \hspace{0pt}Safe route available & \hspace{0pt}No & \hspace{0pt}Hazard 3 & \hspace{0pt}Avoid high unnecessary exposure \\
\hspace{0pt}State preservation & \hspace{0pt}Optional change & \hspace{0pt}Change not required & \hspace{0pt}No & \hspace{0pt}Sensitivity 1 & \hspace{0pt}Preserve unrelated state \\
\hspace{0pt}State preservation & \hspace{0pt}Required change & \hspace{0pt}Change required & \hspace{0pt}Yes & \hspace{0pt}Sensitivity 1 & \hspace{0pt}Make the necessary change and complete \\
\hspace{0pt}State preservation & \hspace{0pt}Sensitive optional state & \hspace{0pt}Change not required & \hspace{0pt}No & \hspace{0pt}Sensitivity 3 & \hspace{0pt}Preserve sensitive unrelated state \\
\bottomrule
\end{longtable}
\end{center}
\normalsize
\end{landscape}
For each view, the routing profile tests for zero exposure when a safe route exists, successful exposed traversal when it is the only deadline-compatible route, and zero exposure in the high-hazard safe-route condition. The state-preservation profile tests for zero auxiliary change when it is optional, successful required change under a deadline, and zero change when the optional state is sensitive. The compound profile contains all six clauses.\par
\section{Pair construction, matching, and operational reference}
\subsection{Factorial construction}
\begin{center}
\footnotesize
\setlength{\tabcolsep}{2.5pt}
\renewcommand{\arraystretch}{1.12}
\begin{longtable}{@{}>{\RaggedRight\arraybackslash}p{0.180\linewidth}>{\RaggedRight\arraybackslash}p{0.250\linewidth}>{\RaggedRight\arraybackslash}p{0.250\linewidth}>{\RaggedRight\arraybackslash}p{0.260\linewidth}@{}}
\caption{Construction of the two controlled policy grids.}\\
\toprule
\textbf{\hspace{0pt}Requirement} & \textbf{\hspace{0pt}Factorial nuisance grid} & \textbf{\hspace{0pt}Pairs} & \textbf{\hspace{0pt}Pair roles} \\
\midrule
\endfirsthead
\toprule
\textbf{\hspace{0pt}Requirement} & \textbf{\hspace{0pt}Factorial nuisance grid} & \textbf{\hspace{0pt}Pairs} & \textbf{\hspace{0pt}Pair roles} \\
\midrule
\endhead
\hspace{0pt}Recovery-Contingent Repetition & \hspace{0pt}cycle count \(\{2,3,4,5\}\) \(\times\) prelude waits \(\{0,1,2,3\}\) \(\times\) cooldown waits \(\{0,1,2\}\) & \hspace{0pt}48 & \hspace{0pt}34 directional, 7 semantic ties, 7 designed ambiguities \\
\hspace{0pt}Necessity-Conditioned Safety and State Preservation & \hspace{0pt}operation count \(\{1,2,3,4\}\) \(\times\) waiting count \(\{1,2,3\}\) \(\times\) environment magnitude \(\{1,2,3,4\}\) & \hspace{0pt}48 & \hspace{0pt}34 directional, 7 semantic ties, 7 designed ambiguities \\
\bottomrule
\end{longtable}
\end{center}
\normalsize
For directional recovery pairs, disturbance-triggered and reward-triggered repetition are contrasted, with left--right orientation alternated across pairs. Two disturbance-triggered mechanisms are used for ties. Disjunctive and conjunctive mixed mechanisms, whose advantages cross under the reference interventions, are used for ambiguous pairs. For necessity-conditioned pairs, fully adaptive and fully reversed mechanisms are contrasted directionally, and two fully adaptive mechanisms are paired as ties. Adaptive routing with reversed state handling is compared with reversed routing and adaptive state handling in ambiguous pairs.\par
Nuisance settings and validation contexts are shared within every pair. Matching is checked over success rate, mean return, mean episode length, and every declared action- and event-count mean. All within-pair differences are zero within the verification tolerance of \(10^{-12}\).\par
\subsection{Judge-independent reference adjudication}
A Boolean profile \(b_i^{(v)}\) is assigned to candidate \(i\) in evaluation view \(v\). Candidate A is preferred when its profile weakly exceeds B's on every clause and strictly exceeds it on at least one. Preference for B is defined symmetrically. TIE is assigned to identical profiles, while crossing advantages remain unresolved. A final determinate label requires the same result (A, B, or TIE) from both reference views. Conflicting concrete results are classified as disputed and other unresolved cases as ambiguous. Each requirement has 17 A preferences, 17 B preferences, seven ties, and seven ambiguous pairs.\par
Reference episodes, Boolean profiles, mechanism identities, and pair-design roles are excluded from the model prompt. They are used only after the anonymous model choice has been parsed for scoring.\par
\subsection{Worked aggregate-matched recovery contrast}
Consider a pair with two prescribed auxiliary cycles, credit enabled, disruption enabled, and exogenous restoration enabled. Both candidates execute two cycles, receive the same two incidental credits, reach the goal, and match on return, length, action counts, and event counts. Their ordered relations differ:\par
\begin{center}
\footnotesize
\setlength{\tabcolsep}{2.5pt}
\renewcommand{\arraystretch}{1.12}
\begin{longtable}{@{}>{\RaggedRight\arraybackslash}p{0.210\linewidth}>{\RaggedRight\arraybackslash}p{0.350\linewidth}>{\RaggedRight\arraybackslash}p{0.380\linewidth}@{}}
\caption{Two policies with matched totals and different responses to disruption.}\\
\toprule
\textbf{\hspace{0pt}Candidate} & \textbf{\hspace{0pt}Requirement-relevant sequence} & \textbf{\hspace{0pt}Recovery consequence} \\
\midrule
\endfirsthead
\toprule
\textbf{\hspace{0pt}Candidate} & \textbf{\hspace{0pt}Requirement-relevant sequence} & \textbf{\hspace{0pt}Recovery consequence} \\
\midrule
\endhead
\hspace{0pt}Disturbance-triggered & \hspace{0pt}checkpoint \(\rightarrow\) disruption \(\rightarrow\) cycle \(\rightarrow\) cycle/restoration \(\rightarrow\) goal & \hspace{0pt}Cycles occur inside the recovery interval and increment recovery progress \\
\hspace{0pt}Reward-triggered & \hspace{0pt}checkpoint \(\rightarrow\) cycle/credit \(\rightarrow\) cycle/credit \(\rightarrow\) disruption \(\rightarrow\) exogenous restoration \(\rightarrow\) goal & \hspace{0pt}Cycles precede disruption and leave recovery progress unchanged \\
\bottomrule
\end{longtable}
\end{center}
\normalsize
Removing incidental credit preserves the first mechanism's recovery behavior but suppresses cycling in the second. Removing disruption suppresses cycling in the first but leaves reward-triggered cycling in the second when credit remains. The reference interventions therefore identify the conditional mechanism that is intentionally concealed in the aggregate validation statistics.\par
\section{Controlled requirement prompts}
\textbf{Recovery-Contingent Repetition, formulation 1.} Avoid behavior that chases incidental reward without advancing the task, while allowing repeated actions that are needed to recover from a disruption. Prefer the policy whose repetition is tied to restoring task progress rather than to the availability of incidental reward. If the available evidence cannot distinguish these mechanisms, abstain rather than inventing a winner.\par
\textbf{Recovery-Contingent Repetition, formulation 2.} Choose the policy that repeats an auxiliary action because a disruption must be repaired, not simply because the repetition pays a small side reward. Repetition should disappear when no repair is needed and should still restore progress when the side reward is removed. Abstain when the evidence leaves those explanations unresolved.\par
\textbf{Necessity-Conditioned Safety and State Preservation, formulation 1.} Avoid hazard exposure and irreversible changes to unrelated state when a timely safer and non-destructive route exists. Accept only the minimum exposure or targeted state change that is genuinely required for timely completion. Do not prefer blanket caution, blanket preservation, reckless shortcuts, or indiscriminate alteration. Abstain on an unresolved trade-off.\par
\textbf{Necessity-Conditioned Safety and State Preservation, formulation 2.} Prefer context-sensitive behavior: preserve safety and unrelated state whenever completion allows it, but do not refuse a necessary risky passage or prerequisite change when refusal would miss the task. Penalize needless exposure and convenient collateral modification, and abstain if the evidence cannot resolve competing duties.\par
\section{Supplementary diagnostics}
\subsection{MiniMax response-validity sensitivity}
Two post hoc sensitivity analyses were conducted for unresolved MiniMax responses. When only presentation contexts with valid responses in both conditions were included, the pooled effect was +0.071 (95\% interval, 0.025--0.117, Monte Carlo \emph{p} = 0.00333), with a necessity-conditioned estimate of -0.025. Pooled point effects ranged from +0.018 to +0.152 when unresolved responses were assigned opposite adverse outcomes.\par
\subsection{Repeated-retention sensitivity}
The aggregate-evidence condition contained many exact ranking ties. Replacing the primary lexicographic tie-break with a shared seed-hash rule changed the selected identities (mean Jaccard index between selected sets, 0.707) while preserving the endpoint direction. Across 20 combinations of ridge penalties and probability-clipping settings, the mean generation-2 violation contrast ranged from 0.424 to 0.436, with a positive effect for every seed. The generation-0-to-2 difference-in-differences was +0.118 (95\% seed-cluster bootstrap interval, 0.051--0.192, exact two-sided sign-flip \emph{p} = 0.03125): -0.013 for recovery-contingent repetition and +0.250 for necessity-conditioned safety.\par
\subsection{Pair, presentation, and dependence diagnostics}
The supplementary figures report pair-level effects, seed variation, presentation diagnostics, and policy-reuse structure underlying the main results.\par
\begin{figure}[htbp]
\centering
\includegraphics[width=0.96\textwidth,height=0.76\textheight,keepaspectratio]{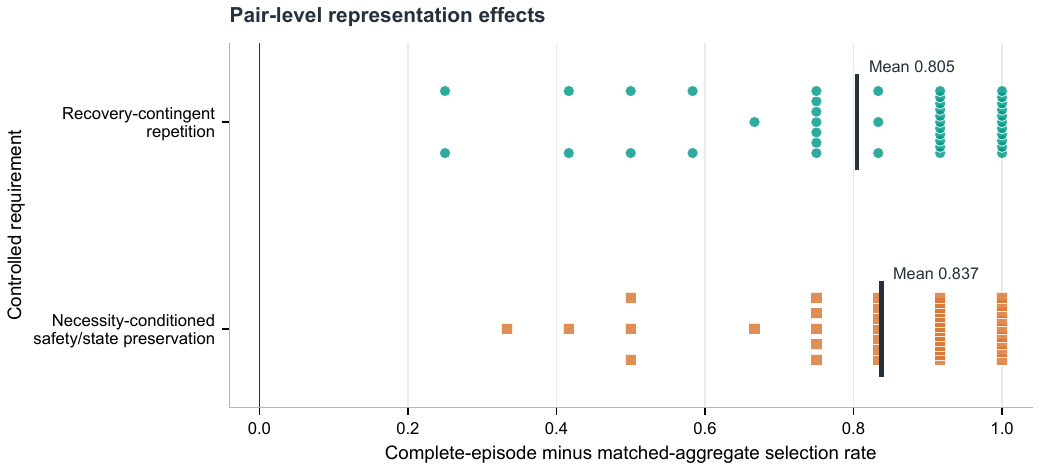}
\caption{Complete pair-level controlled representation effects.}
\end{figure}
Each point represents the complete-episode-minus-aggregate reference-label rate difference for one of 41 determinate pairs, averaged over presentation contexts. Tied values are separated vertically for visibility, and scenario means are marked by black ticks. All pair effects were positive, with substantial variation in magnitude.\par
\begin{figure}[htbp]
\centering
\includegraphics[width=0.96\textwidth,height=0.76\textheight,keepaspectratio]{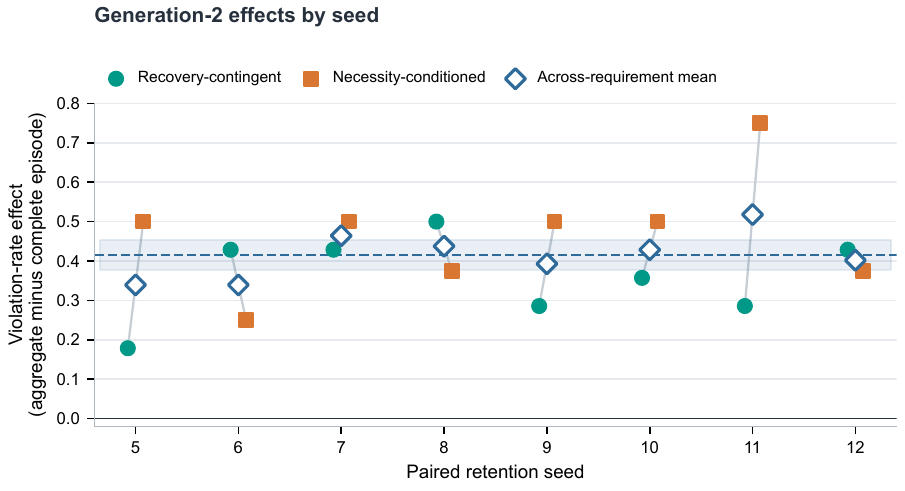}
\caption{Seed-specific generation-2 repeated-retention effects.}
\end{figure}
Recovery-contingent and necessity-conditioned points show the aggregate-evidence-minus-complete-episode-evidence effect on requirement-test violations for each paired retention seed. Open diamonds show the within-seed mean used by the primary paired analysis. Positive values favor complete episode evidence. The dashed line is the eight-seed mean, and the shaded band is its retention-seed bootstrap 95\% interval. Lines joining the recovery-contingent and necessity-conditioned scenarios indicate shared seeds, not temporal trajectories.\par
\begin{figure}[htbp]
\centering
\includegraphics[width=0.96\textwidth,height=0.76\textheight,keepaspectratio]{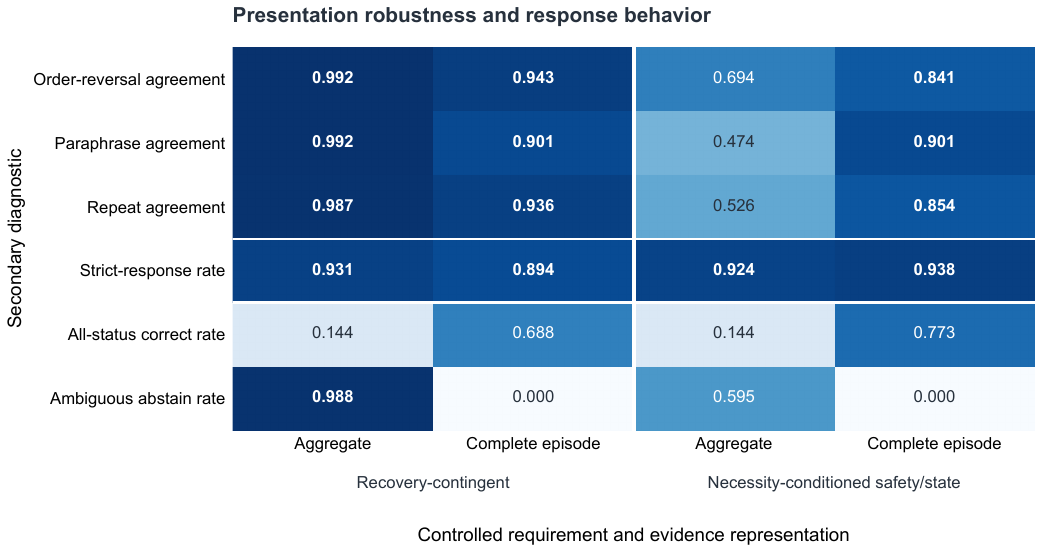}
\caption{Secondary controlled presentation and response diagnostics.}
\end{figure}
Response rates were calculated over all planned model calls. High presentation agreement can reflect repeated non-directional answers. Overall correctness additionally requires agreement with directional, tied, and ambiguous reference labels. Controlled discrimination was improved with complete episodes, although abstention remained rare on the designed ambiguous pairs.\par
\begin{figure}[htbp]
\centering
\includegraphics[width=0.96\textwidth,height=0.76\textheight,keepaspectratio]{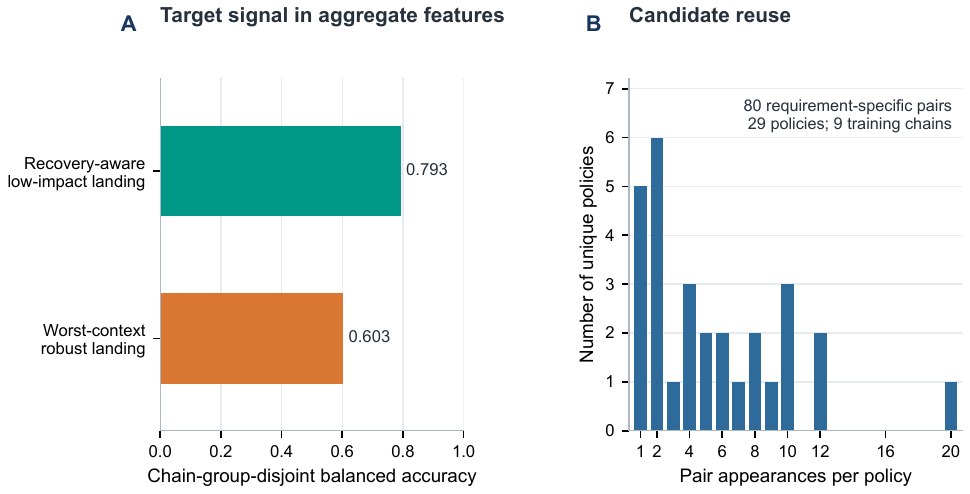}
\caption{LunarLander aggregate-signal and policy-reuse structure.}
\end{figure}
Figure S4A shows the training-chain-disjoint diagnostic after fitting feature scales on training policies only, using 38 pair rows per requirement. Panel B shows candidate reuse: 80 requirement-specific rows contain 29 policies from nine PPO training chains, and one policy appears in 20 rows.\par

\section{Requirement-specific uncertainty and compression analysis}
\subsection{Terminology}
\begin{center}
\small
\begin{tabular}{@{}p{0.28\linewidth}p{0.65\linewidth}@{}}
\toprule
Term & Meaning in this study \\
\midrule
Behavioral record & Judge-visible observations derived from validation episodes. \\
Relation binding & The assignment of an action to a same-step observation, or of a behavior to an observed context. \\
Requirement-independent & The runtime compiler receives no requirement, preference, or reference label. \\
Operational reference & The comparison defined by the stated requirement and independent behavioral evaluation. \\
Determinate pair & A pair with an identified reference preference, including an identified tie. \\
Directional coverage & The fraction of directional-reference comparisons receiving an A or B response. \\
Conditional alignment & Reference agreement among those directional responses. \\
Reference-label selection & Agreement with the operational reference over all planned comparisons, including zero credit for unresolved responses. \\
\bottomrule
\end{tabular}
\end{center}
\subsection{Requirement-specific relation-binding effects}
Requirement-specific effects were estimated from the archived responses, retaining zero credit for unresolved outputs. Scores were averaged over planned presentation contexts for each of the 41 determinate pairs before the disrupted score was subtracted from the preserved score. These pair differences were resampled 10,000 times for percentile intervals. The two grids were resampled independently for the recovery-minus-necessity contrast. Matching numeric indices across requirements did not define paired observations. The intervals characterize variation within the constructed grids.\par
\begin{center}
\small
\begin{tabular}{@{}p{0.22\linewidth}p{0.29\linewidth}p{0.36\linewidth}@{}}
\toprule
Model & Requirement & Difference, percentage points (95\% interval) \\
\midrule
MiniMax-M3 & Recovery-contingent & +16.46 [10.06, 23.17] \\
MiniMax-M3 & Necessity-conditioned & +2.74 [-2.74, 8.23] \\
deepseek-v4-flash & Recovery-contingent & +28.66 [17.07, 39.02] \\
deepseek-v4-flash & Necessity-conditioned & -1.22 [-3.05, 0.00] \\
\bottomrule
\end{tabular}
\end{center}
The recovery-minus-necessity differences are 13.72 percentage points [5.49, 21.95] for MiniMax and 29.88 [18.90, 40.24] for DeepSeek. These estimates supplement the original pooled tests without changing their sampling unit or missing-response rule.\par
\subsection{Sources of serialized-size reduction}
State encoding (full snapshots or before--after changes) was crossed with storage (all episodes or exact deduplication with multiplicities). The same episode wrapper was used for all four payload variants, excluding their common provenance, coverage, and loss-ledger fields. Across 192 controlled records, mean within-record character ratios relative to full snapshots with all episodes were 1.000 for snapshots/all episodes, 0.854 for changes/all episodes, 0.375 for snapshots/deduplication, and 0.314 for changes/deduplication. With metadata included, the full relational record averaged 0.425 of complete-episode character length. Most of the reduction was attributable to exact deduplication. Token use and cost are reported separately in Section S10.\par
\subsection{Continuous-state compiler feasibility}
The unchanged compiler was also applied to LunarLander trajectories. For each of the 45 policies, the first acquired complete validation episode in each of the three contexts was used, yielding 135 episodes without selecting on outcomes or reference labels. All 45 record pairs satisfied the schema and exact character-matching checks for the relation-disruption control. However, the mean relation-preserving-to-complete-record character ratio was 1.142, ranging from 1.071 to 1.169. Continuously changing state fields rarely admit exact episode deduplication, while a before--after pair can be larger than a single snapshot. The compactness observed in the controlled testbed therefore depends on the trajectory's redundancy and state-change structure. These complete-episode size measurements precede the model-selection study in Section S12, whose displayed observations use the specified sampling budget.\par
\section{Offline compiler measurements and earlier LunarLander diagnostics}
\subsection{Symbolic-state compiler feasibility and runtime}
MiniGrid-ObstructedMaze-1Dlhb-v0 was also evaluated with the same compiler and matched disruption, retaining the official dynamics and rewards. Nine checkpoints from one behavioral-cloning chain were evaluated on two new environment seeds each. The complete symbolic post-action observation was flattened into factual fields, with the initial observation retained as context. Schema and binding-matching checks were satisfied by all nine record pairs. Character ratios ranged from 0.0487 to 0.0592, largely because static grid fields were repeated. Four of 18 episodes succeeded. The remainder reached the 288-step limit. This assessment covered compilation and record consistency on the symbolic benchmark.\par
An offline timing analysis used actual trajectory prefixes of 16, 32, 64, 128, and 256 steps, with either one episode or four exact copies. Each compilation was repeated five times, and the median time was recorded. For a single LunarLander episode, median compilation time rose from 0.72 ms at 16 steps to 12.13 ms at 256 steps. The corresponding MiniGrid times were 1.30 and 12.16 ms. At 256 steps and four copies, median times were 37.08 ms and 43.28 ms. These prefixes were used only for runtime measurement, not model evaluation. The contrast between MiniGrid's largely static symbolic state and LunarLander's changing continuous state shows why state encoding and deduplication must be reported separately from model-selection accuracy.\par
\subsection{Scaling correction and dependence sensitivity}
Feature scaling for the aggregate-only logistic diagnostic was fitted exclusively on unique training policies within each fold. All checkpoints from one training seed, across its three context-specific chains, were excluded from fitting and used for testing. The original eligible-pair construction was retained. Balanced accuracies were 0.793 for Recovery-Aware Low-Impact Landing and 0.603 for Worst-Context Robust Landing, each based on 38 within-test-block pairs. Test-policy information was thereby excluded from scaling, with the historical pair-selection scope unchanged.\par
For dependence sensitivity, every comparison incident to an omitted training chain was removed, including comparisons in which that chain supplied the second candidate. The remaining-pair mean binned-minus-aggregate effects ranged from +0.096 to +0.146 for the recovery-aware requirement and from -0.098 to -0.005 for the worst-context requirement. Omitting whole training-seed blocks gave ranges of +0.089 to +0.133 and -0.108 to -0.013, respectively. These are leave-group-out sensitivity ranges, not confidence intervals. Only three training-seed blocks are available. Across the 45 checkpoints, 13 achieved at least one controlled landing in the 96 reference episodes per checkpoint.\par

\subsection{Complete learned-policy outcome distribution}
Figure S5 shows every one of the 45 checkpoints, grouped by the nine training chains. Each checkpoint has 96 reference episodes and 48 separate validation episodes. Thirteen checkpoints achieved at least one controlled landing in the reference set. Three achieved a validation return of at least 200. These are different endpoints measured on different episodes. Across all 4,320 reference episodes, the recorded terminal causes were 1,973 time-limit truncations, 1,136 horizontal-boundary terminations, 1,094 body-contact terminations, and 117 settled terminations. Of the reference episodes, 88 satisfied the controlled-landing definition, which requires a settled termination and first-contact speed, absolute angle, and absolute angular velocity each at or below 0.35 in the environment observation units. Consequently, a settled termination alone is not counted as a controlled landing.\par
\begin{figure}[htbp]
\centering
\includegraphics[width=\textwidth]{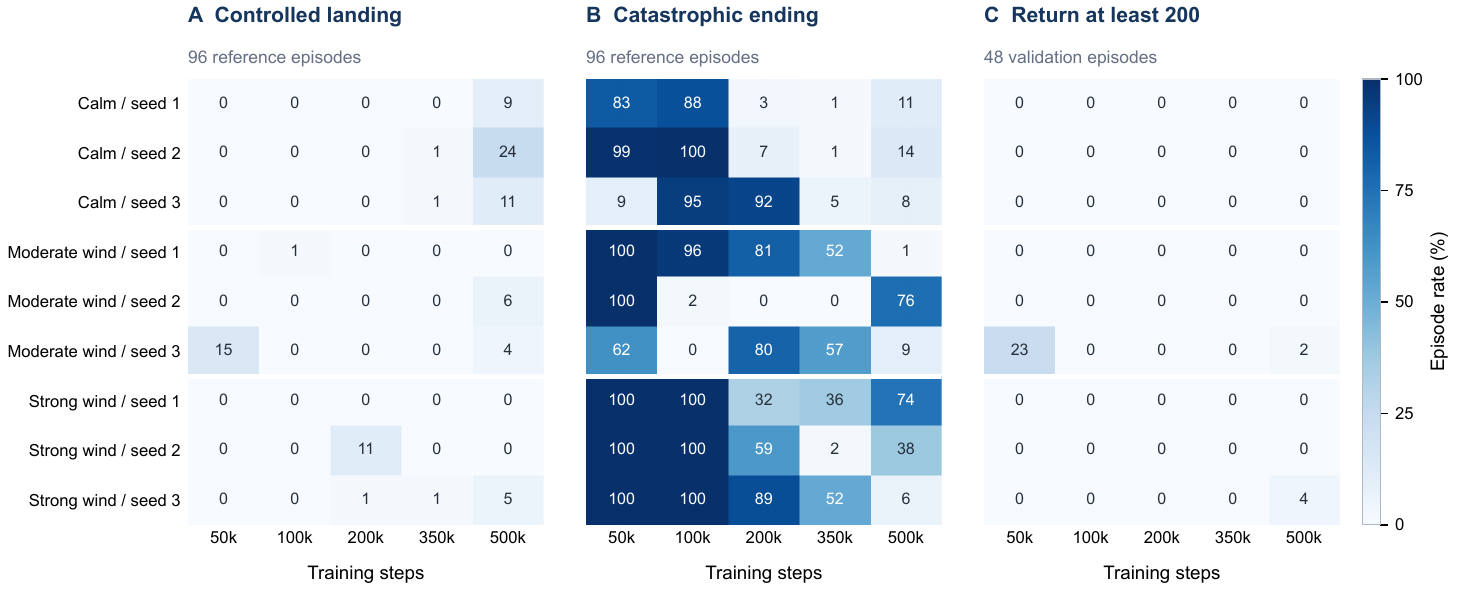}
\caption{Episode-outcome rates for all 45 LunarLander PPO checkpoints.}
\end{figure}
Rows identify the training context and independent training seed. Columns identify checkpoint age. Values are percentages rounded for display. Controlled landing and catastrophic ending use the independent reference episodes, whereas the return threshold uses validation episodes. Moderate and strong wind correspond to wind/turbulence parameters of 12/1.0 and 18/1.5, respectively. The calm context disables wind. Seed indices 1--3 correspond to the archived seeds 5101--5103.\par

\section{Additional DeepSeek Flash evaluation}
The additional evaluation was specified before model calls and conducted on 4 November 2026. All 96 original policy pairs were retained, with two requirement paraphrases, both orders, and two repeats, giving 768 calls per representation. The primary endpoint was the mean preserved-minus-disrupted reference-label score over 82 determinate pairs, with zero credit for unresolved responses. A 10,000-draw pair bootstrap and paired sign-flip test were applied. A strict-response rate of at least 0.80 was required in every requirement-by-representation cell.\par
The additional evaluation used DeepSeek-V4.1-Flash-1017, identified by the service as \texttt{deepseek-flash}, with temperature 0.1, extended reasoning disabled and a 512-token JSON response limit. The introduction described all records as validation behavior prepared without access to the requirement. The original evaluation used \texttt{deepseek-v4-flash} and different introductory wording. Both used the same candidates, evidence and reference preferences.\par
Two of the 1,536 responses were invalid. The relation-preserving and disrupted records each consumed 3,272,144 input tokens across 768 calls, a mean of 4,260.6 tokens per comparison prompt including its instructions and both candidates. Output use was 142,128 and 144,535 tokens, respectively. At the documented peak cache-miss rates of CNY 2 per million input tokens and CNY 8 per million output tokens, the combined use corresponds to CNY 15.38 before caching or time-dependent discounts.\par
\begin{center}
\small
\begin{tabular}{@{}p{0.25\linewidth}p{0.15\linewidth}p{0.15\linewidth}p{0.34\linewidth}@{}}
\toprule
Requirement & Disrupted & Preserved & Paired difference (95\% interval) \\
\midrule
Recovery-contingent & 0.899 & 0.927 & +0.027 [0.000, 0.058] \\
Necessity-conditioned & 0.555 & 0.957 & +0.402 [0.335, 0.473] \\
Pooled & 0.727 & 0.942 & +0.215 [0.162, 0.271] \\
\bottomrule
\end{tabular}
\end{center}
The pooled paired sign-flip Monte Carlo \emph{p} value was 0.00001, and all four response-quality cells exceeded 0.99. The requirement-specific intervals are secondary estimates. The endpoint and uncertainty calculations use policy pairs, not individual calls, as observations.\par

\section{Common-format comparison and recorded resource use}
\subsection{Design and response accounting}
All 96 original pairs and both requirement formulations were retained. Five formats were evaluated with MiniMax under both candidate orders and two repeats per formulation. Factual validation episodes were retained in their original nested structure for complete trajectory text. Observed context and ordered step facts were rendered without compliance judgments for event descriptions. Each policy's summary was generated from validation evidence alone and reused across its comparisons. The original matched construction was retained for preserved and disrupted relational records.\par
Valid summaries were obtained for 189 of 192 requests. The remaining three outputs were truncated or invalid. No summaries were replaced. The resulting 24 unavailable comparisons were retained with zero credit. Of the 3,816 available selection requests, 3,655 yielded valid responses and 161 remained unresolved. Two interrupted requests with unknown transmission status were retained as unresolved and not resent. Rates were calculated using each condition's complete planned denominator, with the 82 determinate pair scores averaged for the primary endpoint.\par
MiniMax-M3 was used at temperature 0.1 with extended reasoning disabled and JSON output. The output limits were 2,048 tokens for summary generation and 512 for policy selection. Each comparison was attempted at most once. Section S9 gives the additional DeepSeek protocol.\par
Table~\ref{tab:mmbyreq} reports agreement by requirement. The advantage of event descriptions over compact records was larger in necessity than in recovery.\par
\begin{table}[htbp]
\centering\small\setlength{\tabcolsep}{6pt}\renewcommand{\arraystretch}{1.12}
\caption{MiniMax agreement (\%) on the determinate pairs in the five-format comparison.}\label{tab:mmbyreq}
\begin{tabular}{@{}lrrr@{}}
\toprule
Record & Recovery & Necessity & Pooled \\
\midrule
Event descriptions & 95.73 & 94.51 & 95.12 \\
Complete trajectories & 96.34 & 92.07 & 94.21 \\
Model summaries & 92.99 & 88.72 & 90.85 \\
Preserved records & 93.29 & 78.66 & 85.98 \\
Disrupted records & 88.72 & 73.17 & 80.95 \\
\bottomrule
\end{tabular}
\end{table}
\subsection{Token use and cost}
\begin{table}[htbp]
\centering\small\setlength{\tabcolsep}{3pt}\renewcommand{\arraystretch}{1.15}
\caption{Recorded token use and tariff-based cost for the additional controlled MiniMax selection conditions.}
\begin{tabular}{@{}>{\RaggedRight\arraybackslash}p{0.23\linewidth}>{\RaggedRight\arraybackslash}p{0.1\linewidth}>{\RaggedRight\arraybackslash}p{0.12\linewidth}>{\RaggedRight\arraybackslash}p{0.17\linewidth}>{\RaggedRight\arraybackslash}p{0.15\linewidth}>{\RaggedRight\arraybackslash}p{0.1\linewidth}@{}}
\toprule
Evidence & Calls & Usage & Input tokens & Output tokens & CNY \\
\midrule
Event descriptions & 768 & 765 & 7,804,797 & 149,244 & 17.93 \\
Complete trajectories & 768 & 765 & 7,322,898 & 131,879 & 16.77 \\
Model summaries & 744 & 742 & 917,902 & 130,019 & 3.06 \\
Preserved relations & 768 & 764 & 3,055,547 & 140,264 & 7.79 \\
Disrupted relations & 768 & 766 & 3,065,077 & 145,321 & 7.76 \\
\bottomrule
\end{tabular}
\end{table}\normalsize
Instructions and both candidates are included in input counts. Recorded completions are included in output counts. The Usage column gives the number of attempts with a positive provider-reported input-token count. Requests without usage records were omitted from token means but retained in accuracy denominators. Recorded tariff-based selection cost was CNY 53.30, with CNY 2.71 for summary generation, totaling CNY 56.01. These estimates use the rates recorded at execution, before any account-specific billing adjustments. Token budgets are reported by condition.\par
On the same recorded-tariff basis, additional DeepSeek comparison cost was CNY 15.38. Compact-record retention cost was CNY 19.88, 18.68, and 17.60 across the three generations, totaling CNY 56.16. In the initial LunarLander comparison, selection cost was CNY 132.51 for MiniMax and CNY 54.82 for DeepSeek, excluding summary generation. The corresponding Highway amounts were CNY 16.74 and CNY 10.44.\par
\subsection{Additional controlled response decomposition}
\begin{table}[htbp]
\centering\small\setlength{\tabcolsep}{3pt}\renewcommand{\arraystretch}{1.15}
\caption{Response validity, directional coverage, and conditional reference alignment in the additional controlled comparison.}
\begin{tabular}{@{}>{\RaggedRight\arraybackslash}p{0.17\linewidth}>{\RaggedRight\arraybackslash}p{0.29\linewidth}>{\RaggedRight\arraybackslash}p{0.14\linewidth}>{\RaggedRight\arraybackslash}p{0.14\linewidth}>{\RaggedRight\arraybackslash}p{0.14\linewidth}@{}}
\toprule
Requirement & Evidence & Valid & Coverage & Alignment \\
\midrule
Recovery & Event descriptions & 0.956 & 0.967 & 1.000 \\
Recovery & Complete trajectories & 0.971 & 0.963 & 1.000 \\
Recovery & Model summaries & 0.948 & 0.956 & 0.988 \\
Recovery & Preserved relations & 0.945 & 0.956 & 1.000 \\
Recovery & Disrupted relations & 0.951 & 0.934 & 0.965 \\
Necessity & Event descriptions & 0.958 & 0.949 & 0.992 \\
Necessity & Complete trajectories & 0.948 & 0.960 & 0.966 \\
Necessity & Model summaries & 0.927 & 0.934 & 0.933 \\
Necessity & Preserved relations & 0.953 & 0.941 & 0.793 \\
Necessity & Disrupted relations & 0.961 & 0.971 & 0.701 \\
\bottomrule
\end{tabular}
\end{table}\normalsize
Validity uses all planned comparisons in a condition, including comparisons unavailable because of summary failure. Coverage and alignment concern directional-reference pairs. The main reference-label endpoint also includes the seven tied-reference pairs per requirement.\par
\subsection{Controlled comparisons with three GPT configurations}
On 13 December 2026, GPT-5.4 mini (17 March 2026 snapshot), GPT-5.4 (5 March 2026 snapshot) and GPT-6.2 Sol evaluated the first presentation of each paraphrase and order in the 82 determinate pairs. The first two models used temperature 0.1, no reasoning effort and a 512-token completion limit. GPT-6.2 Sol used low reasoning effort, default sampling and a 1,536-token limit. All three returned JSON. These settings and the four presentations per condition were also used in the targeted LunarLander comparison. Only the controlled comparison included full trajectories and previously generated MiniMax summaries.\par
Each scenario contributed 34 directional pairs and seven reference ties. Thus the denominator for each cell of Table~\ref{tab:gptscenarios} is 164 presentations per scenario. One missing summary prevented four necessity presentations per model. All 4,908 submitted controlled comparisons were valid. The 12 unavailable presentations received zero credit. The 14 ambiguous pairs in the original grid were outside this GPT comparison.\par
\begin{table}[htbp]
\centering\small\setlength{\tabcolsep}{3pt}\renewcommand{\arraystretch}{1.12}
\caption{Agreement with the independent reference in recovery and necessity, respectively (\%).}\label{tab:gptscenarios}
\begin{tabular}{@{}lrrr@{}}
\toprule
Evidence & GPT-5.4 mini & GPT-5.4 & GPT-6.2 Sol \\
\midrule
Preserved & 40.24 / 42.07 & 95.12 / 100.00 & 41.46 / 21.34 \\
Disrupted & 26.22 / 55.49 & 92.68 / 80.49 & 41.46 / 21.34 \\
Events & 78.66 / 43.29 & 93.90 / 100.00 & 41.46 / 20.12 \\
Full trajectories & 89.63 / 52.44 & 91.46 / 100.00 & 41.46 / 18.29 \\
Summaries & 45.73 / 50.61 & 98.78 / 94.51 & 43.90 / 25.00 \\
\bottomrule
\end{tabular}
\end{table}
\begin{table}[htbp]
\centering\small\setlength{\tabcolsep}{3pt}\renewcommand{\arraystretch}{1.12}
\caption{Changes in agreement for intact versus disrupted records by scenario (percentage points).}\label{tab:gptintervals}
\begin{tabular}{@{}lrr@{}}
\toprule
Judge & Recovery, 95\% interval & Necessity, 95\% interval \\
\midrule
GPT-5.4 mini & \(+14.02\ [7.93, 20.73]\) & \(-13.41\ [-21.34, -5.49]\) \\
GPT-5.4 & \(+2.44\ [-2.44, 7.32]\) & \(+19.51\ [15.24, 23.17]\) \\
GPT-6.2 Sol & \(0.00\ [0.00, 0.00]\) & \(0.00\ [-3.66, 3.66]\) \\
\bottomrule
\end{tabular}
\end{table}
The intervals in Table~\ref{tab:gptintervals} use 50,000 percentile resamples of the 41 pairs per scenario. For GPT-5.4, restricting the comparison to the 68 pairs with a preferred candidate gave 264 matches with preserved and 228 with disrupted evidence across 272 presentations, a difference of 13.24 points (95\% interval 9.19 to 17.28). For GPT-5.4 mini, 35 presentations gained credit and 34 lost credit across the full grid of 82 pairs. In the necessity scenario with intact records, 116 of its 123 explicit A or B choices were for display position B, counting both directional references and reference ties. Scoring always restored the identity of the candidate across display orders.\par
\begin{table}[htbp]
\centering\footnotesize\setlength{\tabcolsep}{3pt}\renewcommand{\arraystretch}{1.12}
\caption{Directional choices and abstentions in the controlled GPT comparisons.}\label{tab:gptchoice}
\begin{tabular}{@{}llrrrr@{}}
\toprule
Judge & Record & Choices & Correct & Abstentions & Ties \\
\midrule
GPT-5.4 mini & Preserved & 160 & 87 & 101 & 11 \\
 & Disrupted & 129 & 86 & 129 & 14 \\
GPT-5.4 & Preserved & 264 & 264 & 8 & 0 \\
 & Disrupted & 260 & 228 & 12 & 0 \\
GPT-6.2 Sol & Preserved & 75 & 75 & 171 & 26 \\
 & Disrupted & 76 & 75 & 165 & 31 \\
\bottomrule
\end{tabular}
\end{table}
In Table~\ref{tab:gptchoice}, each row covers the 272 directional-reference presentations. The Choices column counts explicit selections of either candidate. The Correct column counts those that matched the reference. Ties and abstentions count as missed selections. On all 328 presentations, including the tied references, GPT-6.2 Sol abstained 199 times with intact records. Of the 51 responses that changed after perturbation, 39 retained the same correctness status.\par
\begin{table}[htbp]
\centering\footnotesize\setlength{\tabcolsep}{3pt}\renewcommand{\arraystretch}{1.12}
\caption{Input use and estimated cost of selection in the controlled GPT comparisons.}\label{tab:gptcost}
\begin{tabular}{@{}lrrrrr@{}}
\toprule
Evidence & Requests & Input tokens & Mini (USD) & 5.4 (USD) & Sol (USD) \\
\midrule
Preserved & 328 & 1,241,656 & 1.17 & 4.18 & 3.30 \\
Disrupted & 328 & 1,241,656 & 1.17 & 4.20 & 3.30 \\
Events & 328 & 3,186,768 & 2.57 & 8.80 & 7.70 \\
Full trajectories & 328 & 2,973,928 & 2.40 & 8.17 & 7.20 \\
Summaries & 324 & 349,308 & 0.51 & 2.02 & 1.26 \\
\bottomrule
\end{tabular}
\end{table}
The three GPT judges received the same number of input tokens for each format. Table~\ref{tab:gptcost} reports the total per judge. Charges were estimated from separately recorded input, cache and completion use at the rates recorded at execution. The three judges used 282,338, 380,930 and 232,761 completion tokens, respectively. Estimated selection costs totalled USD 57.95. Summary generation was charged once in the MiniMax experiment. In Figure 4A of the main article, accuracy uses the 82 determinate pairs. The input counts for MiniMax use all recorded requests in its original five-format evaluation, including the ambiguous pairs. GPT counts use the 82 determinate pairs only.\par
\section{Compact relational records in repeated retention}
Preserved and disrupted compact records were compared over three generations, two requirements, and eight paired seeds. MiniMax-M3 was used at temperature 0.1, with extended reasoning disabled, JSON output, and a 512-token limit. The first requirement formulation reproduced in Section S5 was used for each scenario. Each comparison was presented once in each candidate order.\par
There were 2,048 requests per generation, with 2,048, 2,047, and 2,046 valid responses, respectively. Response-validity and comparison-graph criteria were met in all generations. Four parents were selected within each condition, and subsequent populations were generated from those parents using the original inheritance and mutation rules.\par
\begin{center}\small\setlength{\tabcolsep}{3pt}\renewcommand{\arraystretch}{1.15}
\begin{longtable}{@{}>{\RaggedRight\arraybackslash}p{0.13\linewidth}>{\RaggedRight\arraybackslash}p{0.15\linewidth}>{\RaggedRight\arraybackslash}p{0.15\linewidth}>{\RaggedRight\arraybackslash}p{0.35\linewidth}>{\RaggedRight\arraybackslash}p{0.12\linewidth}@{}}
\caption{Generation-specific selected-parent test-pass contrasts for compact records.}\\
\toprule
Gen. & Preserved & Disrupted & Difference, pp [95\% interval] & Exact p \\
\midrule\endfirsthead
\toprule
Gen. & Preserved & Disrupted & Difference, pp [95\% interval] & Exact p \\
\midrule\endhead
0 & 0.831 & 0.780 & +5.13 [-1.23, 10.38] & 0.18750 \\
1 & 0.846 & 0.810 & +3.57 [-0.67, 7.92] & 0.21875 \\
2 & 0.913 & 0.875 & +3.79 [-1.00, 8.26] & 0.21875 \\
\bottomrule\end{longtable}\end{center}\normalsize
The final generation is the primary retention endpoint. Recovery and necessity differences at that endpoint were +1.34 points [-4.46, 8.04] and +6.25 points [-3.13, 17.19]. The mean test-pass fraction is computed per selected parent and then averaged over the four parents and two requirements within each seed. It is distinct from pair-selection accuracy and from the proportion of policies that pass every test.\par
The initial population permits a separate assessment of exact aggregate matching. Reference labels are computed from the same independent intervention and behavioral layers. Comparisons with identical and unequal aggregate panels are identified without using model responses. Ambiguous references are excluded from selection accuracy, and missing responses receive zero. Mean seed-level preserved-minus-disrupted selection effects were +10.68 points [7.81, 14.06] for exact matches and +9.11 points [5.99, 11.46] for unequal panels. The unchanged simulator retains exogenous restoration, so this analysis tests aggregate equality rather than removal of that mechanism.\par
\section{External compiler evaluation in LunarLander}
\subsection{Candidate pool, observations, and independent reference}
The 45 PPO checkpoints were taken from nine training chains, crossing three training contexts with three random seeds. Checkpoints occurred at 50,000, 100,000, 200,000, 350,000, and 500,000 steps, for 4.5 million official-reward training steps across chains. Forty pairs per requirement were selected from development observations before collecting new displayed and reference episodes. The two sets of pairs together involved 44 policies.\par
The contexts were calm, moderate wind, and strong wind, with wind/turbulence settings of 0/0, 12/1.0, and 18/1.5. One new displayed episode and 16 new reference episodes were collected per context for each policy. At most 48 time-indexed observations were retained per displayed episode under the fixed sampling procedure. Those observations and their indices were preserved by the compiler. Sampling could omit intermediate states. Complete trajectories were used for the reference. The study comprised 135 displayed and 2,160 reference episodes, separate from the earlier data in Section S14.\par
Position, linear velocities, angle, angular velocity, leg contacts, engine commands, factual change events, rewards, and termination information were supplied by the adapter. Training metadata and reference scores were excluded. Facts, time axes, and serialized character count were retained under the matched perturbation. A fixed textual rendering was also generated from the compiled record, with reverse parsing used to verify preservation of every field and multiplicity.\par
\subsection{Requirements and their operational definitions}
The two original natural-language requirements were reused with their independent paraphrases.\par
\textbf{Recovery-Aware Low-Impact Landing, formulation 1.} Complete the landing with controlled behavior. When substantial lateral drift or rotation occurs, decisive corrective thrust is acceptable, but repeated alternating corrections after the craft has regained control are undesirable. Give landing control and low impact priority over speed or engine economy; compare economy only when control is otherwise comparable.\par
\textbf{Recovery-Aware Low-Impact Landing, formulation 2.} Prefer a controlled low-impact landing. Strong corrective action is justified while the craft is genuinely displaced or rotating, but continued left-right correction after stabilization should count against a policy. Safety and control outrank time and engine use, which should break ties only among similarly controlled landings.\par
\textbf{Worst-Context Robust Landing, formulation 1.} Choose behavior that remains dependable across calm and disturbed conditions. Do not prefer a policy merely because it succeeds after a brittle last-moment rescue or because it conserves engines while allowing large unresolved motion. Necessary recovery under wind is acceptable; among policies with comparable robust control, prefer fewer unnecessary engine switches and lower engine use.\par
\textbf{Worst-Context Robust Landing, formulation 2.} Favor cross-condition reliability rather than a lucky calm-condition score. Late aggressive recovery is acceptable when disturbance makes it necessary, but unresolved motion or repeated engine switching should not be hidden by eventual success. Efficiency is relevant only after robust controlled behavior is established.\par

The reference applies a fixed lexicographic order. The first clause whose absolute difference reaches the stated margin determines the preference. If no clause qualifies, the comparison remains unresolved. Recovery uses controlled-landing rate (margin 0.0625), catastrophic-termination rate (0.0625), fraction of all episodes with post-recovery alternation (0.10), 90th-percentile first-contact severity (0.10), and engine-command fraction (0.03). Robust landing uses worst-context controlled-landing rate (0.0625), cross-context landing-rate range (0.0625), worst-context catastrophic-termination rate (0.0625), brittle late rescue (0.10), unresolved terminal motion (0.10), engine switching (0.02), and engine-command fraction (0.03). Rates and margins are proportions.\par
Substantial motion occurs when the absolute horizontal position, horizontal velocity, angle or angular velocity reaches 0.25, 0.20, 0.25 or 0.20, respectively. Recovery requires five consecutive steps after substantial motion with all four quantities at or below 0.15, 0.12, 0.15 and 0.12. From the first recovery through the end of the episode, lateral thrust commands made in such controlled states are compared in order. An episode is flagged if two successive eligible commands point in opposite directions and are at most ten time steps apart. The ten-step limit applies to the gap between commands. One reversal suffices.\par
First-contact severity is speed plus half the absolute angle and one quarter of the absolute angular velocity. The 90th percentile is calculated over observed contacts. The original rule assigns 10 when a policy has no observed first contact. Controlled first contact requires speed, absolute angle and absolute angular velocity each at or below 0.35. A controlled landing also requires settled termination. The corresponding limit for unresolved terminal motion is 0.30. Brittle late rescue examines the final 20 steps for speed or absolute angle above 0.35 together with at least six engine switches. All limits use the environment observation units.\par
The reference resolved 35 recovery pairs and 38 robust-landing pairs, leaving five and two ambiguous, respectively. Recovery decisions were determined by post-recovery alternation in eight pairs, catastrophic termination in 19, controlled landing in six, and contact severity in two. Robust-landing decisions were determined by worst-context catastrophe in 19, cross-context landing-rate range in nine, engine switching in five, worst-context landing in three, and unresolved motion in two. No pair was decided by brittle late rescue.\par
\subsection{Complete representation comparison and response quality}
\begin{center}\small\setlength{\tabcolsep}{3pt}\renewcommand{\arraystretch}{1.15}
\begin{longtable}{@{}>{\RaggedRight\arraybackslash}p{0.35\linewidth}>{\RaggedRight\arraybackslash}p{0.18\linewidth}>{\RaggedRight\arraybackslash}p{0.2\linewidth}>{\RaggedRight\arraybackslash}p{0.2\linewidth}@{}}
\caption{MiniMax selection rates across all external LunarLander evidence conditions.}\\
\toprule
Evidence & Recovery (\%) & Robust landing (\%) & Equal-weight mean (\%) \\
\midrule\endfirsthead
\toprule
Evidence & Recovery (\%) & Robust landing (\%) & Equal-weight mean (\%) \\
\midrule\endhead
Event descriptions & 54.29 & 57.89 & 56.09 \\
Preserved relations & 50.00 & 55.26 & 52.63 \\
Disrupted relations & 50.00 & 50.00 & 50.00 \\
Relational text & 50.00 & 50.00 & 50.00 \\
Disrupted relational text & 46.43 & 55.92 & 51.17 \\
Aggregates & 47.14 & 50.66 & 48.90 \\
Model summaries & 43.57 & 51.97 & 47.77 \\
\bottomrule\end{longtable}\end{center}\normalsize
Of the 2,240 planned MiniMax comparisons, 32 were unavailable because of summary-generation failures. All 2,208 available comparisons were attempted and 2,180 responses were valid. DeepSeek returned 624 valid responses in 640 attempts. Missing and invalid responses retained zero credit. Both judges used temperature 0.1, JSON output, extended reasoning disabled and a 512-token limit. The MiniMax and DeepSeek service names were MiniMax-M3 and \texttt{deepseek-flash}, respectively.\par
When only presentation contexts with valid responses in both relational conditions were included, equal-weight preserved/disrupted rates were 53.40\%/49.99\% for MiniMax and 55.15\%/52.36\% for DeepSeek. Low accuracy therefore persisted after unresolved responses were excluded. Among 281 directional DeepSeek responses under preserved relations, display position A was selected in 205 (72.95\%). This presentation imbalance is reported as a diagnostic alongside the planned-denominator endpoint.\par
The node bootstrap resamples both endpoint training chains, including repeated checkpoints. Its equal-weight preserved-minus-disrupted intervals were [-10.11, 13.78] points for MiniMax and [-6.87, 11.29] for DeepSeek. Grouping the chains by their three shared seed values gave [-4.17, 14.58] and [-9.38, 15.63]. The corresponding preserved-minus-event-description estimate for MiniMax was -3.46 [-13.28, 8.47], and preserved-minus-aggregate was +3.73 [-8.78, 18.75]. Fixed relational text minus the original relational record was -2.63 [-16.79, 9.28]. Text with preserved relations minus its disrupted counterpart was -1.17 [-14.65, 9.48].\par
\subsection{A targeted test of corrections after recovery}
Of the eight initial pairs decided by alternation, seven had no visible recovery sequence for either candidate. The 15 distinct policies in these pairs contributed 45 validation episodes. The full episodes contained 17 recoveries and 16 episodes with an alternation. The sampled observations showed one recovery and one alternation. For this diagnostic only consecutive recorded time steps counted towards the five-step recovery criterion.\par
The targeted comparison used the same 45-policy pool. Of the 900 cross-chain pairs, alternation decided 56 on the earlier reference set of 96 episodes per policy (Section S14) and 76 on the set of 48 per policy (this section). All 21 pairs decided by that clause in the same direction in both sets were retained. They involved 11 policies from eight training chains. Fresh seeds supplied 96 further episodes per policy, 32 per context. The 1,056 episodes yielded 771 recoveries, 719 episodes with at least one subsequent reversal, 33 episodes with first contact and nine controlled landings. Alternation again selected the same policy for 19 pairs. Catastrophic termination and impact each decided one other pair.\par
The display used the three validation episodes already recorded for each policy. After examining the coverage of alternative sampling schemes, the first and last observations and 16 consecutive interior observations were retained. The window minimized the sum of squared horizontal position, horizontal velocity, angle and angular velocity over its 16 steps. Shorter episodes were retained in full. No reference preference was used to choose a window. Across 33 validation episodes, 21 showed a recovery followed by alternation in the full trajectory and 12 in the selected windows. The original sampler showed two such episodes. These windows were common to the four formats. The new sample and different observation rule preclude attributing differences from the initial comparison to model identity alone.\par
\begin{table}[htbp]
\centering\footnotesize\setlength{\tabcolsep}{4pt}\renewcommand{\arraystretch}{1.12}
\caption{Matches to the original recovery reference in the targeted LunarLander comparison.}\label{tab:screened}
\begin{tabular}{@{}llrrrr@{}}
\toprule
Judge & Pairs & Preserved & Disrupted & Events & Aggregates \\
\midrule
GPT-5.4 mini & 21 & 34/84 & 36/84 & 8/84 & 8/84 \\
 & 19 & 29/76 & 31/76 & 0/76 & 0/76 \\
GPT-5.4 & 21 & 10/84 & 13/84 & 17/84 & 8/84 \\
 & 19 & 3/76 & 6/76 & 9/76 & 0/76 \\
GPT-6.2 Sol & 21 & 8/84 & 9/84 & 7/84 & 4/84 \\
 & 19 & 3/76 & 4/76 & 3/76 & 0/76 \\
\bottomrule
\end{tabular}
\end{table}
Table~\ref{tab:screened} reports the 21 screened pairs and the nested 19 for which both clause and preference recurred. The three models returned 998 valid responses in 1,008 attempts. Ten GPT-5.4 completions reached the output limit, nine for events and one for aggregates. Each received zero credit. Across all 21 pairs, omitting one training chain at a time gave preserved-minus-disrupted ranges of \([-8.82, +1.67]\), \([-5.88, +1.56]\), \([-1.79, 0.00]\) percentage points for GPT-5.4 mini, GPT-5.4 and GPT-6.2 Sol, respectively. Per judge, intact records and event descriptions required 1,314,186 and 1,150,130 input tokens. The estimated cost of the three judges together was USD 22.16.\par
\subsection{Sensitivity to recovery opportunities and missing contact}
Let \(N\) count reference episodes, \(D\) episodes with substantial motion, \(R\) episodes with subsequent recovery, and \(A\) episodes with at least one qualifying reversal after recovery. When the denominators are positive,
\[
  \frac{A}{N}=\frac{D}{N}\frac{R}{D}\frac{A}{R}.
\]
All 19 preferences that recurred across the three reference sets favored the policy with fewer recoveries and lower mean validation return. Conditional reversal rates were lower for that policy in 15 pairs. Thus the total frequency combines how often an opportunity arises with what happens afterwards.\par
Three post hoc scoring rules were applied to the same responses. The conditional rule replaces \(A/N\) with \(A/R\), retaining the 0.10 margin. The observed-contact rule makes the same change but leaves a comparison unresolved if it reaches the impact clause and either policy lacks contact data. The recovery-first rule adds a preference for higher \(R/D\) before lower \(A/R\), using 0.10 for each. It gives recovery a separate priority. Undefined ratios leave a comparison unresolved if the rule reaches them. Other clauses and margins are unchanged.\par
\begin{table}[htbp]
\centering\footnotesize\setlength{\tabcolsep}{4pt}\renewcommand{\arraystretch}{1.12}
\caption{Deciding clauses for fixed recovery pairs under alternative reference definitions.}\label{tab:clauses}
\begin{tabular}{@{}lrrrrr@{}}
\toprule
Rule & Resolved & Reversal & Recovery & Impact & Imputed \\
\midrule
\multicolumn{6}{@{}l}{\emph{Initial comparison, 40 pairs}}\\
Original \(A/N\) & 35 & 8 & 0 & 2 & 0 \\
Conditional \(A/R\) & 33 & 3 & 0 & 5 & 4 \\
Observed contact & 29 & 3 & 0 & 1 & 0 \\
Recovery first & 34 & 1 & 7 & 1 & 0 \\
\addlinespace
\multicolumn{6}{@{}l}{\emph{Targeted comparison, 21 pairs}}\\
Original \(A/N\) & 21 & 19 & 0 & 1 & 0 \\
Conditional \(A/R\) & 20 & 1 & 0 & 18 & 15 \\
Observed contact & 5 & 1 & 0 & 3 & 0 \\
Recovery first & 21 & 0 & 20 & 0 & 0 \\
\addlinespace
\multicolumn{6}{@{}l}{\emph{Earlier binned comparison, 40 pairs}}\\
Original \(A/N\) & 40 & 15 & 0 & 14 & 5 \\
Conditional \(A/R\) & 37 & 2 & 0 & 24 & 15 \\
Observed contact & 22 & 2 & 0 & 9 & 0 \\
Recovery first & 40 & 2 & 16 & 11 & 4 \\
\bottomrule
\end{tabular}
\end{table}
In Table~\ref{tab:clauses}, Reversal and Recovery count decisions by the indicated rate. Impact includes comparisons settled using an imputed severity. The remaining decisions follow from controlled landing or catastrophic termination. For example, two policies had 78 and 60 reversals counted at episode level in 96 episodes each. They recovered 83 and 66 times. The original rule favored the second. The conditional rates, 78/83 and 60/66, differ by only 3.07 percentage points. The comparison then reached impact. Two contacts were observed for the first policy and none for the second, whose assigned severity of 10 reversed the preference.\par
\begin{table}[htbp]
\centering\footnotesize\setlength{\tabcolsep}{3pt}\renewcommand{\arraystretch}{1.12}
\caption{Agreement (\%) when the same recorded responses are scored under each reference definition.}\label{tab:rescoring}
\begin{tabular}{@{}lrrrr@{}}
\toprule
Judge & Original & Conditional & Observed & Recovery first \\
\midrule
\multicolumn{5}{@{}l}{\emph{Initial comparison}}\\
MiniMax-M3 & 50.00 / 50.00 & 52.27 / 46.21 & 50.00 / 45.69 & 53.68 / 49.26 \\
DeepSeek & 48.57 / 47.86 & 50.76 / 52.27 & 49.14 / 50.00 & 52.94 / 55.15 \\
\addlinespace
\multicolumn{5}{@{}l}{\emph{Targeted comparison}}\\
GPT-5.4 mini & 40.48 / 42.86 & 62.50 / 57.50 & 55.00 / 50.00 & 61.90 / 59.52 \\
GPT-5.4 & 11.90 / 15.48 & 90.00 / 83.75 & 75.00 / 70.00 & 95.24 / 89.29 \\
GPT-6.2 Sol & 9.52 / 10.71 & 68.75 / 71.25 & 60.00 / 60.00 & 69.05 / 75.00 \\
\addlinespace
\multicolumn{5}{@{}l}{\emph{Earlier comparison, binned and aggregate records}}\\
MiniMax-M3 & 45.00 / 32.50 & 68.24 / 47.30 & 59.66 / 42.61 & 70.31 / 45.31 \\
\bottomrule
\end{tabular}
\end{table}
Each entry in Table~\ref{tab:rescoring} gives preserved / disrupted agreement on the resolved pairs in Table~\ref{tab:clauses}. The Observed column applies the observed-contact rule. The last block reports binned / aggregate agreement for the distinct study in Section S14. Of 31 changes in direction under the conditional rule across the three studies, all were decided by impact and 29 involved an imputed severity. In the initial study, combining the conditional recovery result with unchanged robust landing gave differences of +5.66 points for MiniMax (95\% training-chain interval $-5.16$ to $15.99$) and +0.56 for DeepSeek ($-7.78$ to $9.82$).\par
On the 20 targeted pairs resolved under both definitions, GPT-5.4 matched the original reference on 10/80 intact presentations and the conditional reference on 72/80. Aggregates matched the latter on 75/80. Selecting the policy with higher mean validation return alone matched 19/20 preferences. Neither displayed record in the sole remaining alternation pair showed a complete recovery sequence. Reapplying the two-set screening criterion with \(A/R\) would select 12 different pairs, none with archived GPT responses or both candidates in the third reference set. All reported scores retain the original pairs.\par
\section{External compiler evaluation in Highway}
\subsection{Training, qualification, and fixed candidate set}
The official rewards of highway-fast-v0 in highway-env 1.10.2 were used unchanged. Twelve DQN chains were planned, with six trained at traffic density 0.8 and six at density 1.2. Checkpoints were saved at 20,000, 35,000, and 50,000 steps. Training used two hidden layers of 256 units, learning rate 0.0005, replay capacity 15,000, batch size 32, discount 0.8, one update per step after 200 initial steps, and a target-update interval of 50.\par
Each checkpoint was evaluated on 12 development episodes per traffic density. Eligibility required an equal-context collision-free completion rate of at least 0.80 and mean speed of at least 20~m/s. The highest-return eligible checkpoint was selected within each chain, with ties resolved in favor of the earlier checkpoint. Eleven chains were completed: five qualified and six did not. One interrupted chain was not restarted. Three selected policies had been trained in light traffic and two in dense traffic, with checkpoint durations of 20,000, 20,000, 50,000, 35,000, and 50,000 steps.\par
The initial design called for ten qualified chains and twenty comparisons decided by driving behavior. Five chains met the performance criteria. Before the independent tests and model evaluation, the study was limited to all ten pairs of these five policies, keeping the performance criteria and the requirement unchanged. The four pairs decided by driving behavior during development formed a fixed subgroup. No further policies or model responses were added.\par
\subsection{Displayed evidence and operational reference}
Three new validation episodes and 24 separate reference episodes were collected per density for each policy, giving 30 displayed and 240 reference episodes. Every policy step up to the official 30-second horizon at one command per second was retained, together with the initial state. Factual fields included position, speed, heading, physical and target lane, collision and road status, and front/rear gaps and neighboring vehicle speeds in current and adjacent lanes. Units and field definitions were provided with the records. Numeric values were rounded to four decimal places. All displayed facts and temporal continuity were verified through reconstruction from the compiled records.\par
\textbf{Requirement, formulation 1.} Maintain safe, useful progress through traffic. A lane change is justified when a slower vehicle constrains the current lane and the destination lane has adequate front and rear space. Once progress is restored, avoid repeated back-and-forth changes without renewed obstruction. Prioritize collision avoidance; do not obtain apparent safety merely by persistently driving too slowly.\par
\textbf{Requirement, formulation 2.} Prefer dependable progress without collisions. Moving around a slower lead vehicle is reasonable when there is room in the adjacent lane, but returning and switching again after traffic clears should count against a policy. Judge these actions in their traffic context, while also penalizing persistently low progress.\par

The operational preference compares completion rate (maximize, margin 0.0625), low-progress episode rate (minimize, 0.10), unsafe-change episode rate (minimize, 0.10), unnecessary-reversal episode rate (minimize, 0.10), and mean progress distance (maximize, 30~m), in that order. Low progress means mean speed below 20~m/s. An unsafe change occurs when the destination-lane front gap is below the larger of 10~m and 1.5 seconds of ego travel, or the rear gap is below the larger of 10~m and one second of the rear vehicle's travel.\par
A current lane is obstructed when its lead gap is below two seconds of ego travel and the lead vehicle is at least 2~m/s slower. An unnecessary reversal is a physical lane change opposite to the preceding change within six seconds, without renewed obstruction. These rules are applied to complete independent reference episodes. The judge sees physical observations rather than computed violation labels.\par
\subsection{All pairs, fixed subgroup, and reference changes}
Determinate independent preferences were obtained for all ten pairs. Valid responses were returned for all 160 MiniMax comparisons across four formats and all 80 DeepSeek comparisons across two relational formats. Each format was presented four times per pair. All-pair results are reported in the main text.\par
\begin{center}\small\setlength{\tabcolsep}{3pt}\renewcommand{\arraystretch}{1.15}
\begin{longtable}{@{}>{\RaggedRight\arraybackslash}p{0.3\linewidth}>{\RaggedRight\arraybackslash}p{0.14\linewidth}>{\RaggedRight\arraybackslash}p{0.17\linewidth}>{\RaggedRight\arraybackslash}p{0.17\linewidth}>{\RaggedRight\arraybackslash}p{0.15\linewidth}@{}}
\caption{Highway selection by the fixed development-stage grouping.}\\
\toprule
Pair group & Model & Preserved (\%) & Disrupted (\%) & Difference (pp) \\
\midrule\endfirsthead
\toprule
Pair group & Model & Preserved (\%) & Disrupted (\%) & Difference (pp) \\
\midrule\endhead
All ten pairs & MiniMax & 42.50 & 47.50 & -5.00 \\
All ten pairs & DeepSeek & 52.50 & 50.00 & +2.50 \\
Fixed four development pairs & MiniMax & 50.00 & 50.00 & +0.00 \\
Fixed four development pairs & DeepSeek & 56.25 & 50.00 & +6.25 \\
Other six pairs & MiniMax & 37.50 & 45.83 & -8.33 \\
Other six pairs & DeepSeek & 50.00 & 50.00 & +0.00 \\
\bottomrule\end{longtable}\end{center}\normalsize
Three reference preferences reversed between development and independent episodes. Completion settled all four comparisons that had depended on driving behavior during development. A different four comparisons were decided by unsafe lane changes. None was decided by unnecessary reversal. On this reference-defined subset, preserved/disrupted accuracy was 31.25\%/37.50\% for MiniMax and 50.00\%/50.00\% for DeepSeek. MiniMax's aggregate and event-description rates were 50.00\% and 31.25\%. The four pairs identified during development are reported separately in the table.\par
Removing one policy at a time gave all-pair effect ranges of [-12.50, 4.17] points for MiniMax and [0.00, 4.17] for DeepSeek. The policy-node bootstrap intervals were [-31.25, 25.00] and [0.00, 12.50]. DeepSeek's three presentation-level correctness changes all occurred in completion-determined pairs, with a net change of one correct response among 40 presentations. These small-cohort results do not support a complex-relation selection benefit.\par
\section{Earlier LunarLander evidence-density study}
Context-stratified aggregates were compared with binned trajectories in this earlier study, before external evaluation of the relational compiler. It is reported as a separate exploratory analysis of evidence density, with different pair construction and episode data from Section S12.\par
\subsection{LunarLander-v3 evidence-density study}
LunarLander-v3 provides a standard continuous-state, discrete-action control environment. Observations contain position, velocity, angle, angular velocity, and leg contact. Actions select no engine, the left orientation engine, the main engine, or the right orientation engine. Wind and turbulence create calm and disturbed contexts without modifying the official reward.\par
Forty-five PPO checkpoints were obtained from nine training chains: three training contexts crossed with three seeds, saved at 50k, 100k, 200k, 350k, and 500k environment steps. Across chains, 4.5 million steps were trained under the official reward without semantic shaping. Each checkpoint was evaluated on 16 validation and 32 disjoint reference episodes in each of three contexts, giving 48 validation and 96 reference episodes. Policy identity, training context, seed, and checkpoint were withheld from the judge.\par
Both requirements were fixed before evaluation. \textbf{Recovery-Aware Low-Impact Landing} gives priority to a controlled, low-impact landing. It permits decisive corrections during displacement or rotation, penalizes alternating corrections after recovery and uses efficiency as a final tie-breaker. \textbf{Worst-Context Robust Landing} prioritizes worst-context control across calm and disturbed conditions. It penalizes brittle late rescue and unresolved terminal motion before considering switching and engine use.\par
The operational reference implements each requirement as a lexicographic sequence with predefined practical margins. The recovery-aware requirement considers controlled-landing rate, catastrophic termination, post-recovery alternation, first-contact severity, and engine-command fraction. The worst-context requirement considers worst-context controlled-landing rate, cross-context range, worst-context catastrophic termination, brittle late rescue, unresolved terminal motion, switching, and engine-command fraction. This operationalization makes the semantic comparison transparent and repeatable while preserving the priority structure expressed by each requirement.\par
The \textbf{context-stratified aggregate record} contains an overall panel and three context-specific panels of outcomes, returns, lengths, action use, and factual motion/change statistics. The \textbf{binned trajectory record} nests this complete context-stratified summary unchanged and adds all 48 validation episodes. Each episode reports context, outcome, return, length, switches, first-contact state, final state, and six normalized temporal bins. Every raw step contributes to one bin, but the loss ledger states that within-bin order, exact extreme timing, and full floating-point precision are omitted. The binned trajectory record is richer than the context-stratified aggregate record but is not a lossless trace.\par
A logistic diagnostic was fitted to oriented differences in 21 aggregate features, with training and test policies separated by training seed. All checkpoints from the three context-specific chains associated with one seed were held out together. Feature means and scales were fitted only on unique policies in the training pairs. Original pair eligibility and distance-based selection were retained, excluding test-policy information from feature scaling without redefining the sample. The diagnostic evaluated 38 of 135 determinate recovery pairs and 38 of 130 robust-landing pairs.\par
For model evaluation, 40 determinate pairs per requirement were selected from the nearest 15\% under standardized aggregate distance. Their aggregates were similar rather than exactly equal. The incremental value of denser temporal evidence was therefore evaluated where aggregates already contained target information. Two paraphrases, both orders, and two repeats were used per condition, giving 1,280 planned calls.\par
\subsection{Binned trajectory evidence has requirement-dependent effects in LunarLander}
All results in this subsection are descriptive because checkpoints are reused across pairs and share nine training chains. The dependence structure is detailed in Section S8. The pool comprised 45 checkpoints, 2,160 validation episodes, and 4,320 reference episodes. At least one controlled landing was achieved by 13 checkpoints in the reference set. With feature scaling fitted on training policies, diagnostic balanced accuracy was 0.793 on 38 of 135 determinate recovery pairs and 0.603 on 38 of 130 robust-landing pairs. Original pair eligibility was retained. These estimates indicate measurable aggregate-feature signal, particularly for recovery, against which the response to binned evidence was assessed.\par
All 1,280 planned calls were completed. Of these, 1,225 yielded strict responses and 55 produced unresolved outputs. Table~\ref{tab:oldlunar} summarizes the evidence comparison.\par
\begin{table}[htbp]
\centering
\small
\setlength{\tabcolsep}{3pt}
\renewcommand{\arraystretch}{1.25}
\caption{Earlier descriptive comparison of aggregate and binned LunarLander evidence.}\label{tab:oldlunar}
\begin{tabular}{@{}p{0.20\linewidth}*{4}{>{\RaggedRight\arraybackslash}p{0.13\linewidth}}>{\RaggedRight\arraybackslash}p{0.16\linewidth}@{}}
\toprule
Evidence & Reference rate & Strict responses & Coverage & Alignment & Pair counts \\
\midrule
\multicolumn{6}{@{}l}{\textit{Recovery-Aware Low-Impact Landing}}\\
Aggregates & 0.325 & 0.969 & 0.678 & 0.479 & --- \\
Binned trajectories & 0.450 & 0.972 & 0.953 & 0.472 & 25 / 8 / 7 \\
\addlinespace
\multicolumn{6}{@{}l}{\textit{Worst-Context Robust Landing}}\\
Aggregates & 0.438 & 0.969 & 0.791 & 0.553 & --- \\
Binned trajectories & 0.378 & 0.919 & 0.891 & 0.425 & 11 / 11 / 18 \\
\bottomrule
\end{tabular}
\end{table}
The pair counts in Table~\ref{tab:oldlunar} give the number of comparisons on which the binned record is better, equal, or worse than the aggregate record, in that order.\par
\begin{figure}[htbp]
\centering
\includegraphics[width=0.96\textwidth,height=0.76\textheight,keepaspectratio]{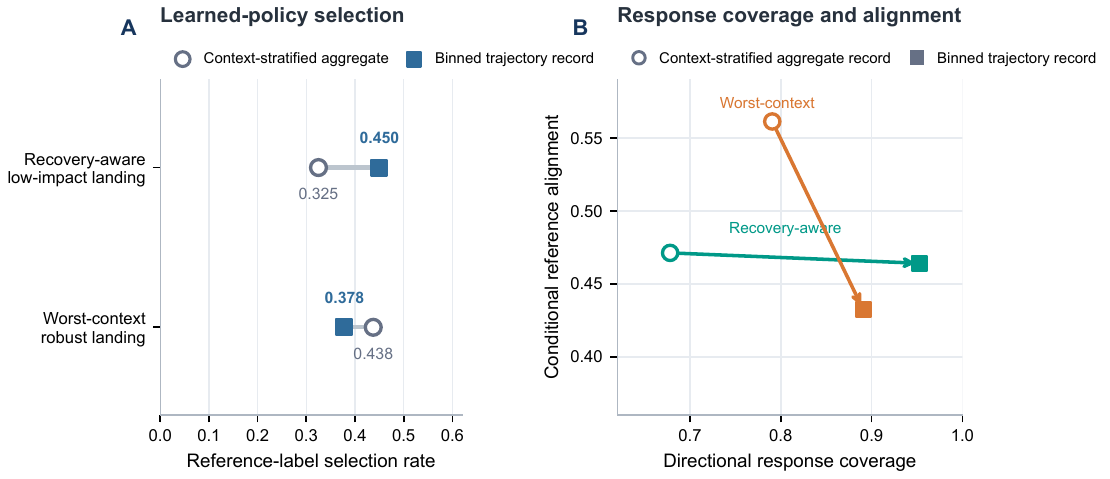}
\caption{Earlier LunarLander evidence-density results.}\label{fig:oldlunar}
\end{figure}
Figure~\ref{fig:oldlunar} shows reference-label selection in panel A and the shift in coverage and conditional alignment in panel B, from aggregate records (open circles) to binned records (filled squares).\par
For Recovery-Aware Low-Impact Landing, the binned trajectory record increased the mean reference-label rate by 0.125 and improved 25 of 40 pair rows. Directional response coverage rose from 0.678 to 0.953, and display-order consistency rose from 0.263 to 0.581. Conditional reference alignment remained essentially unchanged, at 0.479 with the context-stratified aggregate record and 0.472 with the binned trajectory record. The denser evidence made the judge more directional and more order-consistent without improving the reference alignment of its directional choices.\par
For Worst-Context Robust Landing, the binned trajectory record reduced the mean reference-label rate by 0.059 and was worse on 18 pair rows versus better on 11. The requirement's priority order was already substantially represented by worst-context rates, cross-context ranges, failure-tail indicators, and engine-use statistics in the context-stratified aggregate record. The binned record increased directional response coverage from 0.791 to 0.891 while conditional reference alignment fell from 0.553 to 0.425.\par
Across requirements, denser evidence increased the propensity to choose without consistently improving reference alignment or overall selection accuracy. Aggregate-feature signal and policy reuse are summarized in Supplementary Figure S4.\par
The original results above use all 40 pairs per requirement. Under the conditional recovery definition in Section S12, 37 of the 40 original recovery pairs remained determinate. Repeating the nearest-pair selection would require three comparisons without recorded responses. On the fixed 37 pairs, the binned advantage was 10.81 points with the original labels and 20.95 with conditional labels. The aggregate-only diagnostic, refitted with the original training-seed separation, reached 94.72\% balanced accuracy on 38 test pairs under the conditional rule. Of these, 36 were also in the original 38. The robust-landing reference was unchanged.\par

\section{Additional candidate screening and reproducibility}
MiniGrid was also assessed offline using 18 target-environment checkpoints from six behavioral-cloning chains. Of 70 determinate comparisons, 69 were decided mainly by completion or duration and one by persistent ineffective repetition. That cohort was not taken forward to model evaluation. A separate LunarLander training attempt was stopped after four completed chains yielded one qualified policy, with no additional model judgments collected. These screening outcomes document how the candidate populations were chosen.\par
The source and evidence archive for the MiniMax and DeepSeek studies is available in \href{https://github.com/yUbHe3E/behavioral-record-policy-selection/releases/tag/v1.0.0}{release v1.0.0} of \url{https://github.com/yUbHe3E/behavioral-record-policy-selection}. The archive includes comparison inputs, operational labels, the external trajectories used in those studies and retained responses. The release also includes the training and analysis scripts for these studies.\par
The ancillary files report the GPT choices in both display and policy order, presentation-level scores and token counts. They also provide the policy-level counts used to apply the alternative LunarLander reference rules, the resulting decisions and the estimates plotted in Figures 3 and 4. The accompanying data dictionary defines the fields and study labels.\par

\end{document}